%% file: main.tex
\documentclass[10pt,twocolumn,letterpaper]{article}

\usepackage[pagenumbers]{cvpr} %

\newif\ifshowtodos
\showtodosfalse

\input{preamble}

\definecolor{cvprblue}{rgb}{0.21,0.49,0.74}
\definecolor{projpink}{RGB}{232,112,172}   %
\usepackage[pagebackref,breaklinks,colorlinks,allcolors=cvprblue]{hyperref}

\def\confName{CVPR}
\def\confYear{2027}

\title{Evo4D: Agentic Evolution of Seen \& Unseen 4D Worlds for Video Generation}

\author{
Shangzhe Di$^{1,2,*}$ \quad
Zeren Jiang$^{1,3,*}$ \quad
Junyu Xie$^{1}$ \quad
Dima Damen$^{1}$ \\
Andrew Zisserman$^{1}$ \quad
Chuhan Zhang$^{1}$ \quad
Tengda Han$^{1}$ \\[0.4em]
{\normalsize $^{1}$Google DeepMind \quad $^{2}$Shanghai Jiao Tong University \quad $^{3}$University of Oxford} \\[0.3em]
{\small \href{https://jzr99.github.io/Evo4D/}{\texttt{\textcolor{projpink}{jzr99.github.io/Evo4D}}}}
}

\begin{document}
\twocolumn[{%
\renewcommand\twocolumn[1][]{#1}%
\maketitle
\vspace{-1.13cm}
\begin{center}
\centering
\captionsetup{type=figure}
\includegraphics[width=\textwidth]{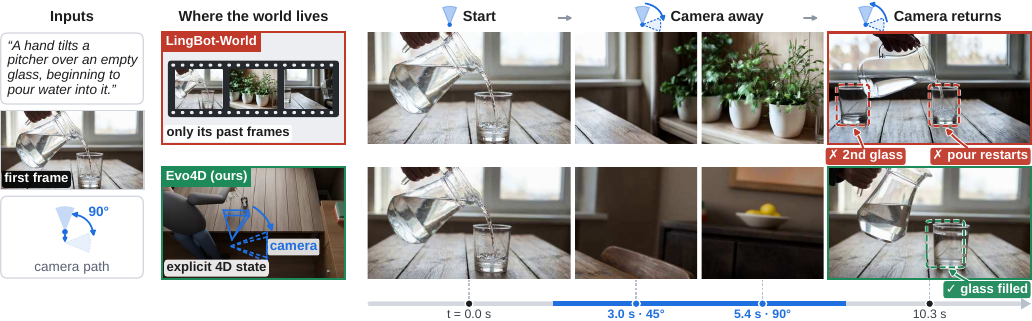}
\vspace{-0.2cm}
\captionof{figure}{
\textbf{An explicit 4D scene state keeps unseen events evolving when the camera looks away.}
As water is poured into an empty glass, the camera pulls back slightly, pans $90^\circ$ right, and returns.
Relying solely on cached observations, LingBot-World~\cite{lingbot-world} stalls off-screen dynamics, restarting the pour and hallucinating a second glass.
In contrast, \textbf{\methodname} continuously advances an explicit 4D scene state independently of camera visibility, revealing a filled glass upon return.
}
\label{fig:teaser}
\end{center}%
\vspace{0.15cm}
}]

{\let\thefootnote\relax\expandafter\def\csname @makefntext\endcsname#1{\noindent#1}\footnotetext{\raggedright $^{*}$Equal contribution. Work done during internship at \mbox{Google DeepMind}.}}

\input{sec/0_abstract}    
\input{sec/1_intro}
\input{sec/2_related}
\input{sec/3_method}

\input{sec/3b_benchmark}
\input{sec/4_experiment}
\input{sec/5_conclusion}

\section*{Acknowledgment}
We are grateful to Jo\~{a}o Carreira and Yulia Rubanova for their helpful discussions and valuable feedback.

\clearpage

\section*{LLM Usage Statement}
We used Claude and Gemini in this work.
\textbf{Agentic use:} We used LLM-based agents to carry out multi-step tasks in code implementation, the execution and analysis of experiments, and the preparation of figures and diagrams.
\textbf{Assistive use:} We used LLMs to edit and refine author-produced content for the paper text, related work and citations, data preparation, and the formulation of research ideas and claims. We also provided the full manuscript to both models to obtain reviewer-style feedback. The authors reviewed and verified all LLM outputs, including code, results, and citations, and take full responsibility for the content of the paper.

{
    \small
    \bibliographystyle{ieeenat_fullname}
    \bibliography{main,vedaldi_specific,zeren_general}
}

\input{sec/X_suppl}

\end{document}

%% file: preamble.tex
\newcommand{\TODO}[1]{\textbf{\color{red}[TODO: #1]}}
\ifshowtodos\else
  \renewcommand{\TODO}[1]{}

\fi

\usepackage{xspace}
\newcommand{\benchname}{GloMo-Bench\xspace}
\newcommand{\methodname}{Evo4D\xspace}

\usepackage{multirow}
\usepackage{array}

\usepackage{adjustbox}
\usepackage{tcolorbox}   %
\usepackage{multicol}
\usepackage{titletoc}    %
\usepackage{pifont}
\usepackage[nointegrals]{wasysym}
\newcommand{\cmark}{{\color{ForestGreen}\ding{51}}}
\newcommand{\pmark}{{\color{BurntOrange}\LEFTcircle}}
\newcommand{\xmark}{{\color{BrickRed}\ding{55}}}
\newcommand{\colhead}[1]{\begin{tabular}[b]{@{}c@{}}#1\end{tabular}}

%% file: sec/0_abstract.tex
\begin{abstract}
Camera-controlled video generators simulate only what a camera sees. Once objects or ongoing actions leave the view, off-screen dynamics stall, breaking consistency across time and cameras. We trace this failure to state representation: these models passively cache past observations rather than modeling an underlying world, so unseen dynamics cannot progress coherently.
We present \textbf{\methodname}, an agentic framework that represents the world explicitly as an executable 4D scene program in Blender. Given a first frame and a prompt, a coding agent reconstructs the visible 3D scene, extends it into unseen regions, and evolves its dynamics over time through scripted motion and physics simulation. 
An independent critic agent audits the constructed scene and motion programs against rubrics derived from the inputs, routing failures back for closed-loop revision. 
Virtual cameras then render the verified 4D scene along target trajectories into proxy videos, which an off-the-shelf video model translates into photorealistic footage with faithful camera control. 
Because every camera observes one shared 4D world, off-screen events progress continuously in time and synchronized views agree across space.
We also introduce \textbf{\benchname}, a benchmark for out-of-view world evolution under global object motion in single- and multi-view settings. Beyond static object permanence, it evaluates whether off-screen dynamics evolve coherently, requiring subjects that leave the frame to reach expected destinations while vacated regions remain empty. Using only off-the-shelf models, \methodname achieves state-of-the-art performance, substantially improving task success on STEVO-Bench and the overall score on \benchname in both settings.
\end{abstract}

%% file: sec/1_intro.tex
\section{Introduction}
\label{sec:intro}

Video generators now synthesize photorealistic clips along specified camera trajectories and are widely adopted as world simulators~\cite{brooks24video:,parker-holder25genie,nvidia25cosmos}. Yet the physical world evolves independently of the cameras observing it. Current camera-controlled generators do not: once the camera looks away, revisiting the scene later or from a novel viewpoint yields frozen or mutually inconsistent states~\cite{stevo,wrbench,liveworld} (\cref{fig:teaser}). We therefore ask: given a first frame, a text prompt, and one or more target camera trajectories, how can generated videos sustain unseen dynamics, faithfully follow every camera, and depict one consistent world across views?

Prior methods fail because they conflate \emph{scene state} with \emph{past observations}. Standard video models represent the world only through visible frame tokens, tying both existence and evolution to what is on screen. External memories---such as retrieved past frames~\cite{worldmem} or 3D geometric caches~\cite{li25vmem,gen3c}---passively record what was seen and restore static geometry on return \textbf{without advancing off-screen dynamics}. Recent remedies remain tied to implicit latents or fixed views: ReMind~\cite{remind} entangles off-screen propagation inside the generator and hallucinates inconsistent states upon revisit, while LiveWorld~\cite{liveworld} relies on fixed monitor views that break down once objects exit their fields of view. Observation-bound representations can recall past observations, yet cannot evolve an unseen 3D world across time and viewpoints.

\begin{figure*}[t]
\vspace{-0.4cm}
\centering
\includegraphics[width=\textwidth]{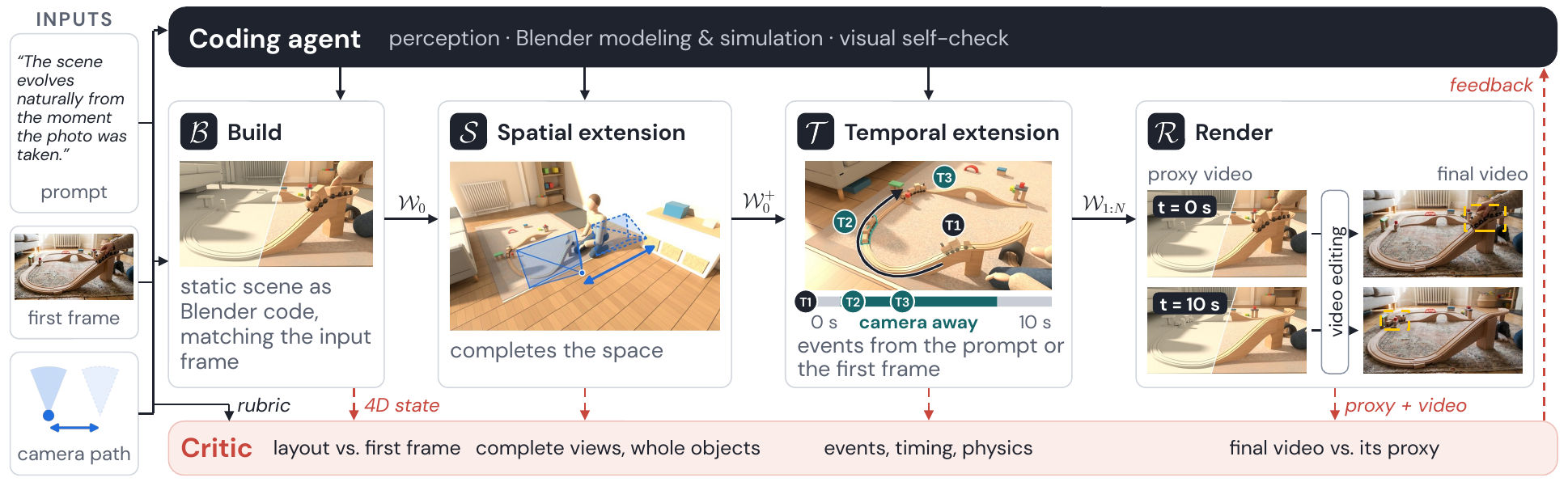}
\vspace{-0.6cm}
\caption{\textbf{Overview of \methodname.} A coding agent \textbf{builds} the visible scene from the first frame ($\mathcal{B}$), \textbf{extends} it to unseen regions ($\mathcal{S}$), and \textbf{evolves} its dynamics over time ($\mathcal{T}$), updating a shared 4D Blender program $\mathcal{W}$. \emph{Render} ($\mathcal{R}$) films $\mathcal{W}$ along the camera path into a proxy video that a video editing model translates into the final video. A critic authors a rubric from the inputs, audits each stage, and triggers revisions (dashed arrows). Here, the toy train advances from T1 to T3 (teal while unseen) before the camera returns (dashed boxes); $\mathcal{B}$ and the proxy show geometry (left) and materials (right).}
\label{fig:method_pipeline}
\vspace{-0.35cm}
\end{figure*}

To decouple scene state from the video generator, we present \textbf{\methodname}, an agentic framework built from off-the-shelf models that maintains the world as an executable \emph{4D scene program} in Blender (\cref{fig:method_pipeline}). Unlike pixel or point caches that record past views, program code encodes persistent object identities, structural support, and physical dynamics that advance regardless of camera visibility. From the first frame and prompt, a tool-using coding agent reconstructs the visible 3D scene at $t{=}0$ (\emph{Build} $\mathcal{B}$), completes unseen regions along target trajectories (\emph{Spatial extension} $\mathcal{S}$), and evolves dynamics via scripted animation and physics simulation (\emph{Temporal extension} $\mathcal{T}$). At each stage, an independent critic agent audits diagnostic renders and geometric checks against pre-authored rubrics for closed-loop revision. Virtual cameras then render this 4D scene into proxy videos---replacing articulated moving objects with 3D box proxies---which a video model translates into photorealistic footage (\emph{Render} $\mathcal{R}$). Because all cameras observe one view-independent 4D world, generated videos are both \emph{temporally consistent}, as unseen events unfold continuously, and \emph{spatially consistent} across synchronized viewpoints.

Evaluating these capabilities exposes a gap in existing benchmarks (\cref{tab:bench_coverage}). Prior suites such as STEVO-Bench~\cite{stevo} mainly test in-place physical changes under a single camera (\eg, liquid wicking up a strip), leaving \emph{global motion}, where objects travel across the scene, and multi-camera consistency untested. We therefore introduce \textbf{\benchname} (\cref{sec:benchmark}), spanning 62 single-view and 40 synchronized four-camera scenes where moving objects (\eg, animals, people, vehicles) travel out of sight before cameras move to inspect both their vacated origins and expected destinations. Across both benchmarks (\cref{sec:experiment}), 
\methodname outperforms prior methods by a wide margin, raising STEVO-Bench task success from 8.2\% to 45.9\%, and \benchname Overall score from 45.8\% to 86.5\% (single-view) and 41\% to 92\% (multi-view), while preserving faithful camera control and photorealism.

\vspace{3pt} \noindent
Our contributions are threefold:
\vspace{2pt} 
\begin{itemize}
\item \textbf{Decoupled 4D scene state.} We formulate camera-controlled video generation via four operators that construct ($\mathcal{B}, \mathcal{S}$), evolve ($\mathcal{T}$), and render ($\mathcal{R}$) a view-independent, executable 4D scene program.
\item \textbf{Closed-loop agentic synthesis.} An autonomous coding agent authors and refines 4D Blender programs using perception priors, physics simulation, and programmatic geometry checks, audited by an independent rubric-driven critic and paired with box-proxy rendering for photorealistic synthesis.
\item \textbf{\benchname.} We introduce a single- and multi-view benchmark for out-of-view global motion that tests whether models advance unseen trajectories to their destinations, vacate their origins, and maintain cross-view agreement---capabilities observation-bound caches cannot provide.
\end{itemize}

%% file: sec/2_related.tex
\section{Related Work}
\label{sec:related}

\vspace{3pt}\noindent\textbf{Camera-controlled video generation.}
Video diffusion models synthesize photorealistic clips~\cite{brooks24video:,wan25wan:,kong2024hunyuanvideo}, while interactive video generation models produce frames autoregressively conditioned on user or camera actions~\cite{bruce24genie:,parker-holder25genie,he25matrix-game,hyworld2025,lingbot-world,solarwm}. To maintain long-horizon consistency, recent methods retrieve past frames~\cite{worldmem} or cache observed geometry as surfels~\cite{li25vmem}, latent spatial features~\cite{wang26latent}, or 3D point clouds~\cite{gen3c}, while the concurrent agentic framework ATAS~\cite{atas} indexes previously filmed events. However, observation-based memories only restore what was already seen without advancing off-screen dynamics. LiveWorld~\cite{liveworld} simulates unseen events from fixed monitor viewpoints, and ReMind~\cite{remind} trains a generator to propagate out-of-sight latents. Unlike these online autoregressive models, \methodname operates offline over the full target trajectory: without task-specific training, it evolves an explicit 4D scene program prior to rendering.

\vspace{3pt}\noindent\textbf{Explicit 3D and 4D structure for video generation.}
Camera-controlled generators condition directly on camera poses~\cite{he25cameractrl:,wang24motionctrl:,xu24camco:}, whereas render-and-refine methods project a point cloud or 3D cache along target trajectories for a video model to complete in static scenes~\cite{yu24viewcrafter:,gen3c} or when re-rendering dynamic videos~\cite{yu25trajectorycrafter:,bai25recammaster:,lin26vista4d:,lan2026holo4d}. Because real dynamic multi-view videos are scarce~\cite{wu25cat4d:}, multi-view generators remain constrained: SynCamMaster~\cite{bai2024syncammaster} synchronizes text-to-video across stationary cameras, CAT4D~\cite{wu25cat4d:} requires an input video to sample stationary virtual views for 4D Gaussian reconstruction, and multi-agent video models remain confined to their training simulators, such as Minecraft~\cite{savva26solaris}, Gran Turismo~4~\cite{enigma25multiverse}, CARLA~\cite{zhu26shareverse}, or Unreal Engine~\cite{sun26prismaworld}. Related lines distill video priors into 3D scenes~\cite{bahmani25lyra:}, perform feed-forward dynamic geometry and camera reconstruction~\cite{zhang24monst3r:,wang25continuous:,wang25vggt:,wang26pi:,luo264rc:}, simulate rigid-body or material physics for single-view image-to-video~\cite{liu24physgen:,zhang24physdreamer:,chen25physgen3d:}, or translate structural guidance (depth, segmentation, coarse 3D animation, or motion tracks) into realistic video~\cite{nvidia25cosmos-transfer1:,gu25diffusion,kim25videofrom3d:,geng2024motionprompting}. Rather than taking 4D guidance as given or training on multi-view domains, \methodname orchestrates feed-forward perception, physics simulation, and proxy-guided video translation around one evolving 4D scene program, generating synchronized open-world videos across diverse moving trajectories from a single frame.
Such open-world multi-view synthesis further offers a scalable data engine for data-scarce domains like robot learning~\cite{khazatsky24droid:,fei25libero-plus:}.

\vspace{3pt}\noindent\textbf{Agents that build 3D worlds.}
Language-model agents act through external tools~\cite{yao23react:,schick23toolformer:,suris23vipergpt:} and iteratively refine outputs from feedback~\cite{madaan23self-refine:,shinn23reflexion:}. Prior works synthesize 3D scenes via LLM-generated Blender scripts~\cite{hu24scenecraft:,sun243d-gpt:} and asset layouts~\cite{yang24holodeck:}, procedural rules~\cite{raistrick24infinigen}, structured scene languages~\cite{avetisyan2024scenescript}, or inverse-graphics agents that reconstruct an input image~\cite{yin26vision-as-inverse-graphics}. AgentGarten~\cite{agentgarten} maintains a code-defined world rendered by a trained neural renderer. \methodname extends static scene programs into unseen regions and 4D physical dynamics, pairing closed-loop critic verification with off-the-shelf video models for photorealistic rendering.

\vspace{3pt}\noindent\textbf{Benchmarks for camera-controlled video generation.}
VBench~\cite{vbench} and VBench-2.0~\cite{vbench2} evaluate visual quality, motion, commonsense, and physics. WorldModelBench~\cite{worldmodelbench} tests short-horizon next-state plausibility, while WorldScore~\cite{worldscore} evaluates camera-controlled generation without testing out-of-view memory. Interactive suites~\cite{worldmark,wbench,iworldbench,mind} evaluate action adherence and static geometric permanence upon revisit. Closest to ours, STEVO-Bench~\cite{stevo}, LiveBench~\cite{liveworld}, MBench~\cite{mbench}, and WRBench~\cite{wrbench} probe out-of-view state evolution. However, their dynamics mostly modify objects in place, entities that leave and re-enter the frame are checked only for identity rather than destination~\cite{mbench}, and none evaluates multi-camera agreement on a shared dynamic world. \benchname addresses all three (\cref{tab:bench_coverage}).

%% file: sec/3_method.tex
\section{Method}
\label{sec:method}

Given a first frame $I_0$, an optional text prompt $c$ describing the scene dynamics, and $K$ camera trajectories $\mathcal{P}^k=\{\mathbf{P}^k_t\}_{t=1}^{N}$, we generate $K$ videos $V^k=\{I^k_t\}_{t=1}^{N}$, one per trajectory, where $N$ is the frame count and $\mathbf{P}^k_t$ denotes the camera pose and intrinsics at frame $t$. Events must continue evolving while out of view, and for $K{>}1$ all videos must depict one mutually consistent world at every frame $t$. The input triplet $(I_0, c, \{\mathcal{P}^k\})$ is the standard interface of camera-controlled video generators~\cite{lingbot-world,liveworld} and out-of-view benchmarks~\cite{stevo}. This interface decouples world evolution from observation: $I_0$ anchors the initial state, $c$ governs its dynamics, and $\{\mathcal{P}^k\}$ specifies only the viewing trajectories. When no prompt is given, $c$ defaults to ``The scene evolves naturally from the moment the photo was taken.''

Rather than caching past observations, \methodname maintains the world in an explicit, view-independent 4D scene state $\mathcal{W}$ (\cref{fig:method_pipeline}).
We formalize $\mathcal{W}$ and its operators in \cref{sec:state}, detail scene construction and evolution in \cref{sec:extension}, describe rendering in \cref{sec:render}, and present the agentic pipeline and independent critic in \cref{sec:critics}.

\subsection{4D Scene State and Operators}
\label{sec:state}
\label{sec:operators}

We denote by $\mathcal{W}_t$ the scene state at time $t$, and represent $\mathcal{W}$ as an executable Blender~\cite{Blender} scene written in Python: a \emph{scene program} constructs the static world at $t{=}0$, and a \emph{motion program} evolves it over $t \in [1, N]$. Each independently movable entity is modeled as a named hierarchy of parts with explicit support relations (resting on or attached to another surface), encoding persistent object identity and physical grounding. The representation is purely procedural: geometry, materials, and lighting are synthesized from metric properties estimated from $I_0$, without external 3D assets or textures. As executable code, $\mathcal{W}$ can be replayed, inspected, edited, and rendered from any viewpoint, and it advances dynamics that no camera observes.

To map the inputs $(I_0, c, \{\mathcal{P}^k\})$ to videos $\{V^k\}$ through $\mathcal{W}$, we factor the pipeline into four operators:
\begin{equation}
\begin{aligned}
\mathcal{W}_0 &= \mathcal{B}(I_0, c), & \mathcal{W}_0^{+} &= \mathcal{S}\big(\mathcal{W}_0, c, \{\mathcal{P}^k\}\big),\\
\mathcal{W}_{1:N} &= \mathcal{T}(\mathcal{W}_0^{+}, c), & \{V^k\} &= \mathcal{R}\big(\mathcal{W}_{1:N}, \{\mathcal{P}^k\}, I_0\big).
\end{aligned}
\label{eq:operators}
\end{equation}
Build~$\mathcal{B}$ reconstructs the visible 3D scene $\mathcal{W}_0$ at $t{=}0$, Spatial extension~$\mathcal{S}$ completes unseen 3D regions ($\mathcal{W}_0^{+}$), Temporal extension~$\mathcal{T}$ evolves scene dynamics over time ($\mathcal{W}_{1:N}=\{\mathcal{W}_t\}_{t=1}^{N}$), and Render~$\mathcal{R}$ synthesizes the output videos along target trajectories $\{\mathcal{P}^k\}$. Rather than prescribing a fixed algorithm, each operator specifies only the output criteria to satisfy. A coding agent realizes $\mathcal{B}$, $\mathcal{S}$, and $\mathcal{T}$ programmatically in Blender using perception priors and physics simulation, while $\mathcal{R}$ renders proxy videos and translates them via an off-the-shelf video model.

\subsection{Building and Extending the State}
\label{sec:extension}

\noindent\textbf{Build ($\mathcal{B}$).}
To construct the visible 3D scene $\mathcal{W}_0$ at $t{=}0$, the agent calibrates a virtual camera to $I_0$ (anchoring $\{\mathcal{P}^k\}$) and reconstructs visible objects, surfaces (positions, dimensions, orientations, and colors), and lighting to match $I_0$. The prompt $c$ indicates which visible entities require movable parts, while $I_0$ takes precedence whenever $c$ and $I_0$ conflict. Optionally, reconstruction initializes from feed-forward perception priors: monocular depth, camera intrinsics and pose, support planes, and instance masks lifted to 3D boxes.

\begin{table*}[t]
  \centering
  \caption{
  \textbf{Verification at each stage.} The critic audits each stage's output against scene-agnostic requirements and a scene-specific \emph{rubric}.
  }
  \vspace{-3mm}
  \label{tab:critics}
  \footnotesize
  \setlength{\tabcolsep}{4pt}
  \begin{tabular}{@{}>{\raggedright\arraybackslash}p{0.085\textwidth}>{\raggedright\arraybackslash}p{0.235\textwidth}>{\raggedright\arraybackslash}p{0.33\textwidth}>{\raggedright\arraybackslash}p{0.29\textwidth}@{}}
    \toprule
        \multirow{2}{*}{Stage} & \multicolumn{2}{c}{What the critic checks} & \multirow{2}{*}{How the critic checks} \\
    \cmidrule(lr){2-3}
    & Scene-agnostic requirements & Scene-specific rubric (\eg, the toy train of \cref{fig:method_pipeline}) & \\
    \midrule
    $\mathcal{B} \& \mathcal{S}$ & first view matches $I_0$; no floating objects; views along $\{\mathcal{P}^k\}$ are complete, with no camera collisions & the arm and knee truncated at the frame border of $I_0$ belong to one child kneeling by the track, fully visible after the camera turns $90^\circ$ right & compares the first-view render with $I_0$; inspects renders along $\{\mathcal{P}^k\}$ and from top and side views; measures object support \\
    \addlinespace[3pt]
    $\mathcal{T}$ & motion is physically plausible in and out of view; no interpenetration; static objects remain stationary & once released, the train rolls forward down the ramp and reaches the floor track within 1--3\,s while all cars stay coupled & inspects frame grids along $\{\mathcal{P}^k\}$ and from fixed cameras that keep events in view; tracks object positions and speeds \\
    \addlinespace[3pt]
    $\mathcal{R}$ (optional) & no frozen segments; photorealistic appearance & camera motion, event progression, and final scene state match the proxy video & compares synchronized proxy and final frames alongside estimated camera motion \\
    \bottomrule
  \end{tabular}
 \vspace{-2mm}
\end{table*}

\vspace{3pt}\noindent\textbf{Spatial extension ($\mathcal{S}$).}
$\mathcal{S}$ expands $\mathcal{W}_0$ to cover all regions revealed by $\{\mathcal{P}^k\}$ beyond $I_0$: surrounding environment structure, off-screen objects referenced in $c$, and occluded parts of truncated entities (\eg, completing a partially visible person or vehicle before it moves). Every viewpoint along $\{\mathcal{P}^k\}$ must observe a complete, plausible environment without camera-geometry collisions. Because dynamics often traverse newly revealed regions, $\mathcal{S}$ precedes $\mathcal{T}$.

\vspace{3pt}\noindent\textbf{Temporal extension ($\mathcal{T}$).}
Given $\mathcal{W}_0^{+}$ and $c$, $\mathcal{T}$ authors a motion program evolving the scene into $\mathcal{W}_{1:N}$ over $t \in [1, N]$ while keeping $t{=}0$ anchored to $\mathcal{W}_0^{+}$. When $c$ specifies events, the agent realizes them; otherwise, it infers the ongoing process implied by $I_0$ (\eg, a train rolling along its track) and simulates its continuation. Where $c$ and $I_0$ leave paths, speeds, or timings open, the agent selects physically consistent values to synthesize one plausible future $\mathcal{W}_{1:N}$. Dynamics are implemented by coupling scripted animation with rigid-body physics: intentional motions (\eg, walking animals, moving vehicles, or manipulating hands) are authored via keyframes, drivers, and constraints, while a physics engine resolves passive dynamics (falling, rolling, sliding, or released bodies) and drives scripted subjects as collision-aware \emph{followers} that track target paths, deflect around static obstacles, and displace dynamic objects on contact. Baking the simulated poses back into Blender yields a unified 4D scene $\mathcal{W}_{1:N}$.

\subsection{Rendering}
\label{sec:render}

For each trajectory $\mathcal{P}^k$, $\mathcal{R}$ path-traces $\mathcal{W}_{1:N}$ into a \emph{proxy video} that preserves 3D geometry, camera motion, and event timing. An off-the-shelf video editing model then translates this proxy into the \emph{final video} $V^k$, conditioned on $I_0$ as an appearance reference and on a concise, camera-aware \emph{video description}. Derived from $(\mathcal{W}_{1:N}, \mathcal{P}^k, c)$, this description specifies only on-screen events, camera departures and returns, and visible end states, omitting off-screen actions so the generator's text prior does not pull the camera back toward them. Because video editing faithfully preserves proxy silhouettes and local articulation, rendering procedural rigs transfers their synthetic appearance and rigid gaits into $V^k$. Entities undergoing global motion are therefore rendered as a \emph{box proxy}: each moving object is replaced by a 3D bounding box in its base color that tracks its size, position, and heading. Mapping each box to its semantic entity in the edit prompt enables the video model to synthesize realistic anatomy and natural locomotion.

\vspace{3pt}\noindent\textbf{Multi-view rendering.}
A natural benefit of the explicit state is that \methodname supports synchronized multi-view video without extra modules or multi-view training: for $K{>}1$ trajectories, all proxies are rendered from the same $\mathcal{W}_{1:N}$ and thus agree on identities, positions, and event timing. $\mathcal{R}$ tiles them into one grid ($2{\times}2$ for $K{=}4$), translates the grid in a single video-model pass conditioned on $I_0$ for shared appearance, and splits the output into $K$ synchronized videos (\cref*{app:mv}).

\subsection{Agentic Pipeline with an Independent Critic}
\label{sec:critics}

\methodname verifies its output without ground truth via an actor--critic architecture: a \emph{coding agent} writes the 4D scene program, and an independent \emph{critic} audits each stage.

\vspace{3pt}\noindent\textbf{Coding agent.}
The coding agent is a single tool-using LLM session executing $\mathcal{B}$, $\mathcal{S}$, and $\mathcal{T}$ from $(I_0, c, \{\mathcal{P}^k\})$. 
It follows reusable instruction guides (\emph{skills}) that specify each operator's goal and tool workflow without scene-specific heuristics. 
During synthesis, the agent invokes diagnostic tools to inspect surface support, motion continuity, mesh interpenetration, and 3D orientation alignment with $I_0$.

\vspace{3pt}\noindent\textbf{Critic.}
Because an agent evaluating its own output is prone to self-evaluation bias, we introduce the critic as a separate subagent operating in an isolated context with access only to the task inputs and generated artifacts, excluding the coding agent's reasoning trace.
Prior to scene construction, the critic authors a scene-specific \emph{rubric} from $(I_0, c, \{\mathcal{P}^k\})$ containing up to five spatial and temporal assertions verifiable from renders. Where the inputs admit multiple valid outcomes, each assertion constrains only invariants that every plausible realization must satisfy.
After each stage, it audits the output against scene-agnostic requirements and this rubric using independent renders and measurements (\cref{tab:critics}), returning a PASS or FAIL verdict with concrete revision instructions (\cref*{app:critic}).

\vspace{3pt}\noindent\textbf{Closed loop.}
A FAIL verdict triggers a closed-loop correction: the coding agent revises the scene or motion program at most once per stage before proceeding. Optionally, the critic audits the final video against its proxy, and $\mathcal{R}$ regenerates failed takes with a new seed (disabled in all quantitative evaluations for fairness; used only for qualitative demonstrations).
Independent auditing is critical: removing the critic drops STEVO-Bench task success from 52\% to 36\% (\cref{tab:operator_ablation}); \cref*{app:run} (\cref*{fig:run,fig:run_critic}) traces a complete session.

%% file: sec/3b_benchmark.tex
\section{\benchname}
\label{sec:benchmark}

\begin{table}[t]
  \centering
  \caption{
  \textbf{Benchmark coverage.}
  \emph{World dynamics}: scene evolves independently of camera motion.
  \emph{Global motion}: objects traverse the scene rather than changing in place.
  \emph{Requires memory}: off-screen states persist or evolve and are verified upon revisit.
  \emph{Camera motion}: adherence to target camera trajectories.
  \emph{Multi-view}: synchronized cameras observe a shared world.
  \emph{Sequences}: test videos; \benchname includes $222 = 62 + 40{\times}4$ videos (62 single-view and 40 four-camera scenes).
  \cmark~yes; \pmark~partial; \xmark~no.
  }
  \label{tab:bench_coverage}
  \vspace{-3mm}
  \footnotesize
  \setlength{\tabcolsep}{2.2pt}
  \begin{adjustbox}{max width=\columnwidth}
  \begin{tabular}{@{}lcrccccc@{}}
    \toprule
    Benchmark & Year & Sequences & \colhead{World\\dynamics} & \colhead{Global\\motion} & \colhead{Requires\\memory} & \colhead{Camera\\motion} & \colhead{Multi-\\view} \\
    \midrule
    VBench~\cite{vbench}               & 2024 & 946 & \pmark & \xmark & \xmark & \pmark & \xmark \\
    VBench-2.0~\cite{vbench2}          & 2025 & 1,013 & \cmark & \pmark & \xmark & \pmark & \pmark \\
    WorldModelBench~\cite{worldmodelbench} & 2025 & 350 & \cmark & \pmark & \xmark & \xmark & \xmark \\
    WorldScore~\cite{worldscore}       & 2025 & 3,000 & \cmark & \pmark & \xmark & \cmark & \pmark \\
    WorldMark~\cite{worldmark}         & 2026 & 500 & \xmark & \xmark & \pmark & \cmark & \pmark \\
    WBench~\cite{wbench}               & 2026 & 289 & \cmark & \pmark & \pmark & \cmark & \xmark \\
    iWorld-Bench~\cite{iworldbench}    & 2026 & 4,900 & \xmark & \xmark & \pmark & \cmark & \xmark \\
    MIND~\cite{mind}                   & 2026 & 150 & \pmark & \xmark & \pmark & \cmark & \xmark \\
    STEVO-Bench~\cite{stevo}           & 2026 & 225 & \cmark & \pmark & \cmark & \pmark & \xmark \\
    LiveBench~\cite{liveworld}         & 2026 & 400 & \cmark & \pmark & \cmark & \pmark & \xmark \\
    MBench~\cite{mbench}               & 2026 & 1,040 & \cmark & \pmark & \cmark & \pmark & \pmark \\
    WRBench~\cite{wrbench}             & 2026 & 500 & \cmark & \pmark & \cmark & \cmark & \xmark \\
    \midrule
    \benchname (ours)                      & 2026 & 222 & \cmark & \cmark & \cmark & \cmark & \cmark \\
    \bottomrule
      \vspace{-5mm}
  \end{tabular}
  \end{adjustbox}
\end{table}

To evaluate video generation under 4D world evolution, we introduce the \textbf{Global Motion Benchmark (\benchname)}.
Whereas prior suites test either camera control in static scenes or in-place changes under a single camera (\cref{tab:bench_coverage}), \benchname probes camera-controlled world evolution under large-scale 3D motion across single-view and synchronized multi-view settings.
Each scene provides an initial frame $I_0$, a text prompt $c$, $K \in \{1, 4\}$ target camera trajectories $\{\mathcal{P}^k\}$, and a fixed set of binary verification questions $\mathcal{Q}$. The prompt $c$ specifies one or more \emph{moving objects} (\eg, people, animals, vehicles, robots) traveling between starting locations and target destinations, while $\{\mathcal{P}^k\}$ guides the cameras so motion occurs partly out of view before revealing both the vacated origins and expected destinations. Unlike in-place changes, such global motion requires advancing unseen trajectories, vacating original positions, and aligning identities and spatial-temporal locations across views---whereas observation-bound models tend to freeze, drop, or duplicate off-screen subjects.

\vspace{3pt}\noindent\textbf{Metrics.}
We use Gemini~3.8 Flash~\cite{deepmind26gemini38flash} as a VLM judge, evaluating videos sampled at 4\,fps via majority voting over three queries per question in $\mathcal{Q}$.
\emph{Control} verifies whether moving objects depart and arrive in the prompted order and whether auxiliary events occur; \emph{Memory} tests out-of-view consistency, checking continuous motion without duplication, empty vacated origins, and persistent state transitions and static scene anchors.
Camera adherence is evaluated from VGGT-$\Omega$~\cite{wang26vggt-omega:} pose estimates via ATE, Rot-abs, and a pass criterion whose rotation and translation tolerances scale with trajectory magnitude (\emph{Cam pass}) counted as one Control item; \emph{Overall} averages Control and Memory.
The multi-view setting adds five metrics (\cref*{app:bench}): \emph{Frames} scores closed-form single-frame questions against ground-truth 3D trajectories; \emph{MV-Reg} jointly registers all four views against target trajectories; \emph{MV-Corr} and \emph{MV-Corr-mov} measure pairwise cross-view feature agreement on static content and moving subjects via joint reconstruction following MEt3R~\cite{asim25met3r:}; and \emph{Pairs} verifies cross-view agreement and non-trivial evolution when cameras reconvene at the initial viewpoint. \emph{Multiview} averages MV-Reg, MV-Corr, MV-Corr-mov, and Pairs.

\vspace{3pt}\noindent\textbf{Single-view setting.}
The single-view setting comprises 62 scenes (590 questions) spanning five complexity tiers from the CameraBench~\cite{camerabench} taxonomy, from basic camera motions to long touring shots traversing two distant event zones (\cref*{app:bench}). Each scene is first synthesized as a wide-field reference image from which $I_0$ is cropped, ensuring a coherent layout while placing event origins and destinations outside the initial view so they are revealed only through camera motion (the full image is withheld from evaluation).

\vspace{3pt}\noindent\textbf{Multi-view setting.}
The multi-view setting comprises 40 scenes (160 videos, 1{,}673 questions), each captured by four synchronized cameras starting from a shared first frame $I_0$. After diverging, all four cameras reconvene at the initial viewpoint three-quarters through the clip (the \emph{home hold}), before two cameras pan outward toward each side during the final quarter (the \emph{look-backs}) so every end state is observed across multiple viewpoints. The suite spans 20 \emph{front-facing} scenes, 8 \emph{all-round} scenes observed via full orbits, spirals, and overhead views (centered on a stationary \emph{attendant} interacting with an approaching person), and 12 \emph{extended} scenes anchored by a central \emph{landmark} with complex events including crossings, carried objects, parent--offspring motion, and object state transitions (\cref*{app:bench}). Each scene is authored in Blender and stylized into a photorealistic image via an image-editing model, providing exact depth, 3D trajectories, and per-frame visibility; questions in $\mathcal{Q}$ are scored only on views observing the relevant content.

\vspace{3pt}\noindent\textbf{Validation.}
Because each multi-view prompt is derived directly from the scripted Blender motion, these trajectories provide exact ground truth. We validate our metrics on Blender renders of this motion along every target trajectory (\emph{Oracle}). All 160 oracle videos pass camera checks and register jointly as one coherent world (100\% MV-Reg), whereas swapping two views or freezing a camera reliably triggers failure; the oracle reaches 95\% Overall and 99\% Multiview (\cref{tab:glomo_mv}).

%% file: sec/4_experiment.tex
\section{Experiments}
\label{sec:experiment}

\begin{figure*}[t]
\centering
\includegraphics[width=\textwidth]{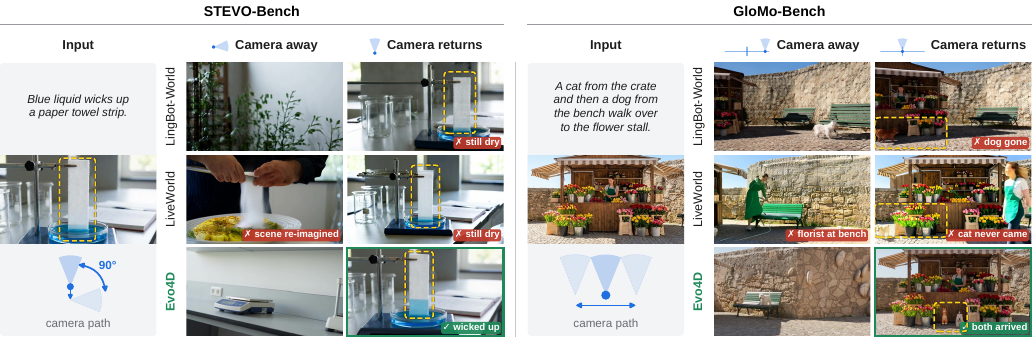}
\vspace{-0.6cm}
\caption{
\textbf{Qualitative comparison in the single-view setting.} All methods share identical inputs; each clip is shown during camera departure and upon return, with dashed boxes highlighting key regions. Left (STEVO-Bench): after panning away from a paper strip in blue liquid, only \methodname shows the liquid wicking up the strip upon return. Right (\benchname): the camera trucks left to the crate, right to the bench, and back while a cat and a dog walk to the flower stall; LingBot-World duplicates the bench and drops the dog, LiveWorld relocates the florist and fails to advance the cat, whereas \methodname delivers both animals to the stall.}
\label{fig:qual}
\end{figure*}

After detailing our setup (\cref{sec:exp_setup}), we evaluate the two core properties of an explicit 4D state: temporal consistency under out-of-view dynamics (\cref{sec:exp_dynamics}) and spatial consistency across synchronized cameras (\cref{sec:exp_multiview}), followed by component ablations (\cref{sec:exp_ablations}).

\subsection{Setup}
\label{sec:exp_setup}

\begin{table}[t]
  \centering
  \caption{
    \textbf{Quantitative evaluation on STEVO-Bench.} Success: Control, Physics, and State evol.\ all hold (metrics in \cref{sec:exp_setup}). All scores are in \%, except Realism (CLIP-IQA~\cite{wang2023exploring}, 0--100). Gray rows ablate single components: Seedance~2.5 alone conditioned on textual trajectory descriptions, and \methodname (proxy), the unedited Blender proxy renders.
  }
  \vspace{-3mm}
  \label{tab:stevo}
  \footnotesize
  \setlength{\tabcolsep}{3.8pt}
  \begin{tabular}{@{}l|cccc|c@{}}
    \toprule
    Method & Control & Physics & State evol. & Success & Realism \\
    \midrule
    \emph{First frames}                  & --   & --   & --   & --   & 72.4 \\
    \midrule
    GEN3C~\cite{gen3c}                   & 65.9 & 37.6 & 10.6 & 3.5  & 58.3 \\
    LingBot-World~\cite{lingbot-world}   & 76.5 & 61.2 & 10.6 & 8.2  & 66.2 \\
    LiveWorld~\cite{liveworld}           & 74.1 & 21.2 & 12.9 & 2.4  & \textbf{75.4} \\
    ReMind~\cite{remind}                 & 72.9 & 80.0 & 4.7  & 2.4  & 68.3 \\
    SolarWM-H3~\cite{solarwm}            & 69.4 & 85.9 & 3.5  & 3.5  & 70.7 \\
    \midrule
    {\hypersetup{citecolor=gray}\textcolor{gray}{Seedance~2.5~\cite{bytedance26seedance25}}} & \textcolor{gray}{34.1} & \textcolor{gray}{84.7} & \textcolor{gray}{44.7} & \textcolor{gray}{15.3} & \textcolor{gray}{79.7} \\
    \textcolor{gray}{\methodname (proxy)} & \textcolor{gray}{84.7} & \textcolor{gray}{98.8} & \textcolor{gray}{47.1} & \textcolor{gray}{41.2} & \textcolor{gray}{53.5} \\
    \midrule
    \methodname                          & \textbf{85.9} & \textbf{94.1} & \textbf{51.8} & \textbf{45.9} & 71.3 \\
    \bottomrule
  \end{tabular}
\end{table}

\begin{table}[t]
  \centering
  \caption{
  \textbf{Quantitative evaluation on \benchname (single-view).} Overall is the mean of Control and Memory. Score units, Realism, and gray rows follow \cref{tab:stevo}.
  }
 \vspace{-3mm}
  \label{tab:glomo}
  \footnotesize
  \setlength{\tabcolsep}{3.88pt}
  \begin{tabular}{@{}l|cccc|c@{}}
    \toprule
    Method & Cam pass & Control & Memory & Overall & Realism \\
    \midrule
    \emph{First frames}                  & --   & --   & --   & --   & 91.0 \\
    \midrule
    GEN3C~\cite{gen3c}                   & 71.0 & 24.5 & 51.4 & 38.0 & 72.3 \\
    LingBot-World~\cite{lingbot-world}   & 43.5 & 36.3 & 55.3 & 45.8 & 77.7 \\
    LiveWorld~\cite{liveworld}           & 75.8 & 37.7 & 23.3 & 30.5 & \textbf{86.0} \\
    ReMind~\cite{remind}                 & 30.6 & 9.5 & 51.8 & 30.7 & 76.4 \\
    SolarWM-H3~\cite{solarwm}            & 62.9 & 30.8 & 52.5 & 41.7 & 85.1 \\
    \midrule
    {\hypersetup{citecolor=gray}\textcolor{gray}{Seedance~2.5~\cite{bytedance26seedance25}}} & \textcolor{gray}{0.0} & \textcolor{gray}{68.1} & \textcolor{gray}{86.2} & \textcolor{gray}{77.1} & \textcolor{gray}{90.2} \\
    \textcolor{gray}{\methodname (proxy)} & \textcolor{gray}{95.2} & \textcolor{gray}{88.5} & \textcolor{gray}{92.7} & \textcolor{gray}{90.6} & \textcolor{gray}{62.2} \\
    \midrule
    \methodname                          & \textbf{91.9} & \textbf{81.3} & \textbf{91.6} & \textbf{86.5} & 84.2 \\
    \bottomrule
  \end{tabular}
\end{table}

\begin{table*}[t]
  \centering
  \caption{
  \textbf{Quantitative evaluation on \benchname (multi-view).} All scores are in \%, except ATE and Rot-abs (in degrees); $\downarrow$: lower is better. Oracle: ground-truth Blender renders. LiveWorld generates each trajectory independently (\cref*{app:mv}); \methodname edits all four box-proxy views jointly (\cref*{app:box}).
  }
  \vspace{-2mm}
  \label{tab:glomo_mv}
  \footnotesize
  \setlength{\tabcolsep}{3.25pt}
  \begin{adjustbox}{max width=\textwidth}
  \begin{tabular}{@{}l|ccc|cccc|ccccc@{}}
    \toprule
    Method & Cam pass & ATE\,$\downarrow$ & Rot-abs\,$\downarrow$ & Control & Memory & Overall & Frames & MV-Reg & MV-Corr & MV-Corr-mov & Pairs & Multiview \\
    \midrule
    \textcolor{gray}{Oracle} & \textcolor{gray}{100} & \textcolor{gray}{0.013} & \textcolor{gray}{0.24} & \textcolor{gray}{93} & \textcolor{gray}{98} & \textcolor{gray}{95} & \textcolor{gray}{88} & \textcolor{gray}{100} & \textcolor{gray}{100} & \textcolor{gray}{100} & \textcolor{gray}{95} & \textcolor{gray}{99} \\
    \midrule
    LiveWorld~\cite{liveworld}  & 78 & 0.111 & 7.43 & 51 & 32 & 41 & 41 & 62 & 60 & 59 & 16 & 49 \\
    \methodname                  & \textbf{97} & \textbf{0.053} & \textbf{1.54} & \textbf{89} & \textbf{94} & \textbf{92} & \textbf{72} & \textbf{96} & \textbf{89} & \textbf{91} & \textbf{73} & \textbf{87} \\
    \bottomrule
  \end{tabular}
  \end{adjustbox}
\end{table*}

\vspace{3pt}\noindent\textbf{Benchmarks.}
We evaluate on STEVO-Bench~\cite{stevo} and \benchname (\cref{sec:benchmark}); in both, each task pairs a first frame and prompt with a camera trajectory that turns away and returns. On STEVO-Bench, which evaluates physical event evolution such as liquid wicking (\cref{fig:qual}, left), we use the camera-controlled subset (85 of 225 tasks) and official judges: Control (camera look-away and event trigger), Physics (physical plausibility), State evol.\ (off-screen progression), and Success (all three hold); 47 tasks without prompts receive our default prompt (\cref{sec:method}). On \benchname (single- and four-camera global motion), we report Cam pass, Control, Memory, and Overall, along with Frames, cross-view registration and correspondence, and Multiview in the four-camera setting (\cref{sec:benchmark}). Across both benchmarks, we also measure Realism via CLIP-IQA naturalness~\cite{wang2023exploring} (ViT-L/14, 16 frames per video, 0--100), and because CLIP-IQA varies with scene content, we report each benchmark's first-frame Realism as a reference.

\vspace{3pt}\noindent\textbf{Baselines.}
We compare against five baselines spanning distinct memory paradigms: memory-free autoregressive generators (LingBot-World~\cite{lingbot-world}, SolarWM-H3~\cite{solarwm}); GEN3C~\cite{gen3c}, which lifts past frames into a 3D point cloud for novel-view reprojection; LiveWorld~\cite{liveworld}, which synthesizes out-of-view regions from fixed virtual cameras; and ReMind~\cite{remind}, which post-trains a causal generator to propagate its KV cache. All methods receive identical inputs in their native control formats (\cref*{app:impl}). In \cref{tab:stevo,tab:glomo}, we also report single-component ablations: \methodname (proxy), the unedited Blender renders, and Seedance~2.5 alone given $I_0$, $c$, and a textual trajectory description (\cref*{app:impl}).

\vspace{3pt}\noindent\textbf{Implementation.}
We run one headless Claude Code~\cite{anthropic26claude} session per scene with Claude Opus~5.5~\cite{anthropic26opus55} (medium reasoning effort) in a sandboxed Blender~\cite{Blender} and Python environment, invoking the critic as a fresh-context subagent. By default, $\mathcal{B}$ initializes from Pi3X~\cite{wang26pi:} depth, camera, and support-plane estimates plus SAM~3~\cite{carion25sam3} masks lifted to 3D boxes, whereas multi-view runs omit these perception priors (\cref*{app:mv}). $\mathcal{T}$ simulates physics in MuJoCo~\cite{todorov12mujoco:}, and $\mathcal{R}$ path-traces proxies in Blender Cycles before translating them with Seedance~2.5~\cite{bytedance26seedance25} in edit mode (using box proxies on \benchname{}, \cref*{app:box}). All models are used off the shelf without fine-tuning. To match baselines' single-sample protocol and bound cost, we disable the final-video audit and seed retries, reporting the first generated sample. End-to-end synthesis averages ${\sim}20$ minutes per video (\cref*{app:impl}).

\subsection{Temporal Consistency: Out-of-View Dynamics}
\label{sec:exp_dynamics}

\vspace{3pt}\noindent\textbf{Dynamic events with physical evolution.}
On STEVO-Bench (\cref{tab:stevo}), no baseline exceeds 12.9\% in State evol.\ or 8.2\% in task success. \methodname leads on all four judge scores, raising task success to 45.9\% with Realism matching the first frames (71.3 \vs 72.4). Both single-component ablations fail along a critical dimension: Seedance~2.5 alone evolves 44.7\% of tasks from text yet fails to follow the camera (Control 34.1\%), while \methodname (proxy) remains synthetic (Realism 53.5).

\vspace{3pt}\noindent\textbf{Dynamic objects with global motion.}
On single-view \benchname (\cref{tab:glomo}), \methodname outperforms all baselines across every control and memory metric, raising Overall from at most 45.8\% to 86.5\% while remaining within 2.0 points of the best baseline Realism. 
Even visually realistic baselines such as LiveWorld and SolarWM-H3 teleport, duplicate, or freeze moving objects out of sight, sharply degrading Control and Memory. Again, neither single-component ablation suffices: Seedance~2.5 alone achieves first-frame Realism and retains subjects from text, yet fails every camera check under \benchname's complex trajectories; conversely, \methodname (proxy) accurately follows cameras and events---slightly outscoring full \methodname on 33\,s touring shots where editing drifts---yet lacks photorealism until Seedance~2.5 lifts Realism from 62.2 to 84.2.

\subsection{Spatial Consistency: Multi-View Video}
\label{sec:exp_multiview}
Synchronized multi-view generation requires every camera to agree on objects, locations, and event timing, which one shared 4D state enforces naturally without multi-view training data. 
\Cref{tab:glomo_mv} evaluates all 40 multi-view \benchname scenes against LiveWorld~\cite{liveworld}, which generates each trajectory independently, whereas \methodname edits all four proxies jointly in a $2{\times}2$ grid.
\methodname reaches 92\% Overall and 87\% Multiview (\vs 41\% and 49\% for LiveWorld), approaching the oracle (95\% and 99\%), with markedly stronger joint registration (MV-Reg 96\% \vs 62\%).
Independent per-view generation compounds LiveWorld's single-view arrival and duplication errors with cross-view disagreement at the home hold (Pairs 73\% for \methodname \vs 16\% for LiveWorld).
\methodname's remaining gap to the oracle stems mainly from editing drift on Frames and Pairs, with extended scenes (crossings, carried objects, state changes) proving most challenging for both methods (86\% \vs 35\% Overall; \cref*{app:mv}, \cref*{tab:glomo_mv_tiers}).

\subsection{Ablations of the Agentic Framework}
\label{sec:exp_ablations}

Unless stated otherwise, ablations use 25 STEVO-Bench tasks and 25 single-view \benchname scenes subsampled across categories and difficulty tiers (\cref*{app:subset}).

\begin{table}[t]
  \centering
  \caption{
  \textbf{Ablation of agentic components.}
  All scores are in \%.
  Time: wall-clock minutes of the agent session per scene.
  $^*$ Raw agent given only task inputs and a brief target prompt, without skills, critic, perception priors, or box proxies.
  }
  \vspace{-2mm}
  \label{tab:operator_ablation}
  \footnotesize
  \setlength{\tabcolsep}{3.5pt}
  \begin{adjustbox}{width=.95\columnwidth}
  \begin{tabular}{@{}l|cc|cc|c@{}}
    \toprule
    & \multicolumn{2}{c|}{STEVO-Bench} & \multicolumn{2}{c|}{\benchname} & Time \\
    Variant & State evol. & Success & Cam pass & Overall & Min\,$\downarrow$ \\
    \midrule
    \methodname                & \textbf{56} & \textbf{52} & \textbf{88} & \textbf{85.5} & 11.3 \\
    \midrule
    w/o $\mathcal{S}$      & 52 & 40 & 76 & 72.7 & 9.4 \\
    w/o $\mathcal{T}$      & 4 & 4 & 68 & 69.3 & 6.9 \\
    \midrule
    w/o critic             & 40 & 36 & 68 & 68.9 & 7.0 \\
    w/o framework$^*$      & 48 & 36 & 56 & 51.9 & 4.1 \\
    \bottomrule
  \end{tabular}
  \end{adjustbox}
  \vspace{-3mm}
\end{table}

\vspace{3pt}\noindent\textbf{Operators.}
In \cref{tab:operator_ablation}, removing $\mathcal{T}$ renders a static scene and leaves motion to the video model: STEVO-Bench State evol.\ collapses (56\% $\to$ 4\%) because edit mode adheres tightly to the static proxy, and \benchname moving objects rarely reach their destinations.
Removing $\mathcal{S}$ truncates geometry at the first frame's borders; in-place dynamics still evolve on STEVO-Bench, but Success and \benchname Cam pass and Overall drop as the video model must hallucinate unseen regions and destinations.

\vspace{3pt}\noindent\textbf{Agent.}
Removing the independent critic (w/o critic) lowers STEVO-Bench Success from 52\% to 36\% and \benchname Overall to 68.9\%, showing that fresh-context auditing catches errors missed by self-verification at $1.6{\times}$ runtime.
Removing framework scaffolding (w/o framework$^*$) drops \benchname Overall to 51.9\% (while raw $c$ lets Seedance~2.5 recover STEVO-Bench State evol.\ without raising Success), showing Blender/Python tools alone do not suffice.

\vspace{3pt}\noindent\textbf{Proxy granularity.}
On four multi-view scenes, we represent each moving object as no proxy, one box, part boxes, or the agent's full rig, scoring edited close-ups via blind pairwise VLM judgments (\cref*{app:granularity}, \cref*{tab:granularity}). The single-box proxy wins 77\% of realism comparisons (\vs 29--56\% for alternatives): finer proxies transfer synthetic appearances and rigid gaits into the edited video, whereas omitting the proxy causes moving objects to disappear or deviate from target paths. We therefore adopt the box proxy despite a modest trade-off \vs the full rig (73\% \vs 78\%).

\begin{table}[t]
  \centering
  \caption{
  \textbf{Ablation of agent model and reasoning effort.} All scores are in \%.
  }
 \vspace{-2mm}
  \label{tab:agent_model}
  \footnotesize
  \setlength{\tabcolsep}{2pt}
  \begin{adjustbox}{width=\columnwidth}
  \begin{tabular}{@{}ll|cc|cc|c@{}}
    \toprule
    & & \multicolumn{2}{c|}{STEVO-Bench} & \multicolumn{2}{c|}{\benchname} & Time \\
    Model & Effort & State evol. & Success & Cam pass & Overall & Min\,$\downarrow$ \\
    \midrule
    Opus~5.5       & medium & 56 & 52 & 88 & 85.5 & \textbf{11.3} \\
    Opus~5.5       & high   & \textbf{60} & \textbf{56} & 92 & 88.1 & 26.9 \\
    Opus~5.5       & xhigh  & \textbf{60} & \textbf{56} & \textbf{96} & \textbf{92.2} & 62.4 \\
    Sonnet~5.5     & high   & 44 & 40 & 84 & 83.1 & 13.8 \\
    \bottomrule
    \vspace{-4mm}
  \end{tabular}
  \end{adjustbox}
\end{table}

\vspace{3pt}\noindent\textbf{Agent model and reasoning effort.}
Since \methodname builds on an off-the-shelf LLM agent, \cref{tab:agent_model} evaluates scaling across agent models and reasoning efforts. Raising Opus~5.5 from medium to high effort yields a modest STEVO-Bench gain (52\% $\to$ 56\% Success) at $2.4{\times}$ runtime, while Sonnet~5.5 drops to 40\% Success (\vs 52\% for Opus~5.5 medium). On \benchname, Overall rises from 85.5\% to 92.2\% at xhigh ($5.5{\times}$ runtime). We adopt Opus~5.5 at medium effort for our default quality--efficiency balance.

%% file: sec/5_conclusion.tex
\section{Conclusion}
\label{sec:conclusion}

We presented \methodname, an agentic framework using off-the-shelf models that represents the world as an explicit, evolving 4D scene program rather than caching past observations.
Decoupling scene state from camera observation preserves both temporal consistency as off-screen events unfold and spatial consistency across synchronized views.
On STEVO-Bench and our global-motion \benchname, \methodname substantially outperforms camera-controlled baselines in both single- and multi-view settings.
Paired with exact camera poses and 3D trajectories, these multi-view videos offer a synthetic data engine for robot learning, 4D reconstruction, and multi-agent world modeling.
Current limitations---offline trajectory planning, per-scene latency, and procedural continuum physics (\cref*{app:limitations})---motivate faster online world models.

%% file: sec/X_suppl.tex
\clearpage
\newpage
\twocolumn[
  \centering
  \Large
  \textbf{\thetitle}\\
  \vspace{0.5em}Appendix \\
  \vspace{1.0em}
]

\appendix
\crefalias{section}{appendix}
\crefalias{subsection}{appendix}
\crefname{appendix}{Appendix}{Appendices}
\Crefname{appendix}{Appendix}{Appendices}

\startcontents[appendix]
\printcontents[appendix]{l}{1}{\section*{Contents}\setcounter{tocdepth}{2}\renewcommand{\numberline}[1]{#1\hskip 1em}%
  \renewcommand{\addvspace}[1]{\vskip 3pt}}
\vspace{6pt}

\input{sec/A_benchmark}
\input{sec/E_implementation}
\input{sec/H_critic}
\input{sec/G_run}
\clearpage
\input{sec/D_results}
\input{sec/F_robots}
\input{sec/C_limitations}

%% file: sec/A_benchmark.tex
\section{\benchname Details}
\label{app:bench}

\benchname comprises single-view and multi-view evaluation settings (\cref{sec:benchmark}). 
Below, we detail the scene taxonomy and camera trajectories for each setting, followed by the metric definitions.

\vspace{3pt}\noindent\textbf{Single-view setting.}
The 62 scenes are divided into five tiers: 27 \emph{base} scenes, 10 \emph{hard} scenes, 10 \emph{full-circle} scenes, 10 \emph{traversals}, and 5 \emph{touring shots}. 
These tiers vary along two axes: the number of events and the complexity of the camera trajectory.
Each base scene contains a single event paired with standard camera motions, including translations, rotations, arcs, handheld shake, tracking, and compound motions.
Scenes in the remaining tiers contain two to three events with more complex trajectories: 
hard scenes feature larger and faster camera movements (\eg, whip pans, bidirectional sweeps, and heavy shake);
in full-circle scenes, the camera performs a complete $360^\circ$ rotation back to the initial viewpoint;
in traversals, the camera follows a linear path or loops around an object;
and touring shots (the longest tier) move the camera back and forth between two distant event zones where the moving objects start.
Across all tiers, the final quarter of the trajectory revisits both the origin and destination of every event to enable evaluation of the final state. All videos have a resolution of $832{\times}480$ at 16\,fps, with durations of 16\,s for the first four tiers and 33\,s for touring shots.

\vspace{3pt}\noindent\textbf{Multi-view setting.}
Each multi-view scene is anchored by a fixed central element directly ahead of the initial viewpoint, with all events unfolding around it.
In the front-facing and all-round scenes, it is a person who stays in place (the \emph{attendant}, \eg, a vendor), with one event on either side of the initial view.
In the extended scenes, it is an object (the \emph{landmark}, \eg, a bus shelter), with two or three events around it.
Camera trajectories are organized into two four-camera configurations: a front-facing set and an all-round set.
In the front-facing configuration, the four cameras execute a pan, a truck, an orbit, and a crane shot, each remaining within $85^\circ$ of the initial viewing direction (\cref{fig:multiview}).
The all-round scenes take place in enclosed environments (\eg, a square) where the cameras observe the center from all sides: one performs a full orbit, one a half orbit, one a full pan or rising spiral, and one either captures an overhead view or dollies in and out.
Among the 12 extended scenes, four adopt the front-facing configuration and eight adopt the all-round configuration.
All multi-view videos match the single-view resolution and frame rate, with a uniform duration of 16\,s.

\vspace{3pt}\noindent\textbf{Metrics.}
\benchname evaluates each generated video through a geometric camera check and video-level VLM verification (Control and Memory). The multi-view setting adds frame-level evaluations (Frames) and four cross-view consistency metrics (MV-Reg, MV-Corr, MV-Corr-mov, and Pairs), defined below.

\emph{Camera check.} This check verifies adherence to the target camera trajectory. We estimate per-frame camera poses using VGGT-$\Omega$~\cite{wang26vggt-omega:} and align both estimated and target trajectories relative to the initial frame, reporting ATE (root-mean-square error of camera centers in benchmark units) and Rot-abs (mean rotation error). A video passes if its mean rotation error does not exceed the larger of $4^\circ$ and 25\% of the mean target rotation, and its mean translation error does not exceed the larger of 0.08 units (\cref{app:impl}) and 30\% of the mean target translation. Any video failing this check receives a score of 0 on Frames and Pairs and is excluded from MV-Corr and MV-Corr-mov, preventing degenerate videos that ignore camera motion and remain fixed on $I_0$ from artificially inflating multi-view consistency.

\emph{Control and Memory.} Control evaluates whether prompt-specified events occur as instructed, whereas Memory evaluates out-of-view persistence and state evolution. For both metrics, the VLM judge inspects the entire video and answers binary verification questions; each score is the percentage of affirmative answers, with the VGGT-$\Omega$ camera check counted as one Control item.

\emph{Frames.} Whereas video-level queries require tracking objects continuously across camera motion, Frames evaluates spatial-temporal accuracy at targeted timestamps. Following Solaris~\cite{savva26solaris}, the judge inspects one or two sampled frames and answers closed-form questions (\eg, object location, instance count, or direction of motion between frames). Because every multi-view scene is authored in Blender, exact ground-truth 3D trajectories specify both the queried timestamps and reference answers; Frames reports overall answer accuracy.

\emph{MV-Reg.} MV-Reg measures whether all four videos of a scene register coherently into one shared 3D structure. Unlike the per-video camera check, MV-Reg supplies frames from all four videos simultaneously to VGGT-$\Omega$, applies the same pass thresholds to the jointly estimated poses, and reports the percentage of passing views. Geometric inconsistencies across views disrupt joint alignment, causing estimated camera poses to deviate from their targets.

\emph{MV-Corr and MV-Corr-mov.} These two metrics measure pairwise feature consistency across synchronized viewpoints. Following MEt3R~\cite{asim25met3r:}, two views at the same timestamp are jointly reconstructed and their image features are compared over mutually visible regions: static scene content for MV-Corr, and regions surrounding moving entities for MV-Corr-mov. Because prompts specify event timing only coarsely (\eg, ``during the first half of the video''), two valid generations may depict an ongoing event at different stages; MV-Corr-mov therefore evaluates only timestamps before an event's active window and after its completion. As raw feature similarity varies with view overlap, both scores are normalized as percentages of the oracle's values (Blender renders, \cref{sec:benchmark}) on the same scene.

\emph{Pairs.} Pairs evaluates cross-view agreement on event outcomes and final object placements. At three quarters of the timeline, all four cameras return to and pause at the initial viewpoint (the \emph{home hold}), where all views should depict the same evolved scene. Comparing home-hold frames across video pairs, the VLM judge verifies whether the overall scene state matches, whether each moving entity occupies the same location, and---to prevent trivial agreement among static, unchanged videos---whether the scene has evolved since $I_0$. Pairs reports the percentage of affirmative responses. It complements MV-Corr: whereas MV-Corr captures static-scene agreement regardless of event execution, Pairs captures agreement on dynamic state changes (\eg, LiveWorld attains 60\% on MV-Corr but only 16\% on Pairs in \cref{tab:glomo_mv}).

%% file: sec/E_implementation.tex
\section{Implementation Details}
\label{app:impl}

\begin{table}[t]
  \centering
  \caption{
  \textbf{Components in the Agentic Flow.} Each component is defined by an output goal and realized through modular tools.
  }
  \label{tab:operators}
  \footnotesize
  \setlength{\tabcolsep}{3pt}
  \renewcommand{\arraystretch}{1.1}
  \begin{tabular}{@{}>{\raggedright\arraybackslash}p{0.18\linewidth}>{\raggedright\arraybackslash}p{0.4\linewidth}>{\raggedright\arraybackslash}p{0.365\linewidth}@{}}
    \toprule
    Component & Goal & Tools \\
    \midrule
    Agent & Deliver a 4D state satisfying all operator goals, following the \emph{spatial} and \emph{temporal} skills (\cref{sec:critics}) & Blender sandbox; perception models (Pi3X~\cite{wang26pi:}, SAM~3~\cite{carion25sam3}); render and check scripts (\cref{tab:critic_tools}) \\
    \addlinespace[1.5pt]
    Build $\mathcal{B}$ & Match layout and appearance of $I_0$ from the initial view & Blender Python API; Pi3X and SAM~3 (optional) \\
    \addlinespace[1.5pt]
    Spatial ext.\ $\mathcal{S}$ & Yield a complete, unobstructed scene along all $\{\mathcal{P}^k\}$ & Blender Python API \\
    \addlinespace[1.5pt]
    Temporal ext.\ $\mathcal{T}$ & Evolve prompted dynamics over $t \in [1, N]$; write a camera-aware description & Blender Python API (keyframes, constraints); physics simulator (MuJoCo~\cite{todorov12mujoco:}) \\
    \addlinespace[1.5pt]
    Render $\mathcal{R}$ & Synthesize photorealistic videos faithful to $\mathcal{W}_{1:N}$, $\{\mathcal{P}^k\}$, and $I_0$ by editing a path-traced proxy (moving objects as boxes) & Path tracer (Blender Cycles); video editing model (Seedance~2.5~\cite{bytedance26seedance25}) \\
    \bottomrule
  \end{tabular}
\end{table}

\vspace{3pt}\noindent\textbf{\methodname.}
\Cref{tab:operators} summarizes the components of the agentic flow (\cref{sec:method}), each with its goal and tools. Each session runs with Blender~5.2 on a single NVIDIA RTX PRO 6000 Blackwell GPU. In the single-view setting of both benchmarks, proxy videos are rendered at a height of 480 pixels and edited by Seedance~2.5 at 480p. Because Seedance~2.5 requires an input frame rate of at least 24\,fps whereas \benchname videos run at 16\,fps, we accelerate each \benchname proxy by $1.5{\times}$ to 24\,fps for editing and resample the edited output back to 16\,fps. The multi-view setting is detailed in \cref{app:mv}.

\vspace{3pt}\noindent\textbf{Camera trajectory.}
Each benchmark provides target camera trajectories per task (one in STEVO-Bench and single-view \benchname, and four in multi-view \benchname). STEVO-Bench specifies trajectories as sequences of discrete translation or rotation commands, where each step rotates the camera by $3^\circ$ or translates it by 0.08 units; \benchname supplies per-frame camera poses at 16\,fps (\cref{app:bench}). Because both benchmarks express translations in dimensionless units whereas Blender operates in meters, \methodname calibrates one unit to the scene depth viewed from the initial camera: once the visible scene is reconstructed, rays are cast from the frame-0 camera into the scene, and one unit is set to the median hit distance. Ray sampling follows each benchmark's convention: on STEVO-Bench, rays sample the central rectangle spanning one third of the image width and height; on \benchname, where translations are defined relative to a masked foreground region in $I_0$, rays are cast through the masked pixels.

\vspace{3pt}\noindent\textbf{Baselines.}
We evaluate the released checkpoints of all five baselines: LingBot-World-Fast, SolarWM-H3, GEN3C on Cosmos-7B, ReMind-5B, and LiveWorld's few-step 14B model. Each method runs with a single seed at its native resolution and frame rate ($1280{\times}704$ at 24\,fps for GEN3C, $1344{\times}768$ at 24\,fps for SolarWM-H3, and $832{\times}480$ at 16\,fps for the remaining baselines), receiving the identical target trajectory converted to its native camera-control format, frame count, and scale.

\vspace{3pt}\noindent\textbf{Single-component ablations.}
The gray rows of \cref{tab:stevo,tab:glomo} isolate two components of \methodname. \methodname (proxy) evaluates the unedited path-traced proxy video prior to Seedance~2.5 translation. Seedance~2.5 alone receives $I_0$ and the task prompt; because it accepts camera control only via text, we serialize the target trajectory into textual descriptions appended to the prompt. Specifically, each trajectory is partitioned into homogeneous motion segments (translation, pan, tilt, roll, zoom, or static hold), each specifying its start and end timestamps (in seconds), translation magnitude (in calibrated units), and rotation (in degrees).

\vspace{3pt}\noindent\textbf{Runtime.}
End-to-end generation averages 18.1\,min per video on STEVO-Bench (10.1\,min for the agent session, 2.9\,min for proxy rendering, and 5.1\,min for Seedance~2.5 editing) and 21.8\,min per video on \benchname (13.3, 3.2, and 5.3\,min, respectively). The Time columns of \cref{tab:operator_ablation,tab:agent_model} report agent-session duration only, averaged over the ablation subset (\cref{app:subset}).

%% file: sec/H_critic.tex
\section{Critic Details}
\label{app:critic}

The critic authors a scene-specific rubric and audits the coding agent's outputs (\cref{sec:critics}). Below, we detail its invocation protocol, rubric structure, audit procedure, diagnostic tools, and optional final-video verification.

\vspace{3pt}\noindent\textbf{Invocation.}
The coding agent invokes the critic at three points in each session: prior to scene construction to author the rubric; after static scene completion ($\mathcal{B}$ and $\mathcal{S}$) for the spatial audit; and after motion authoring ($\mathcal{T}$) for the temporal audit. Each invocation starts from a fresh context accompanied by a brief request naming the task and target files (\cref{fig:run_critic}). Running the same underlying LLM in the same sandbox, the critic can read all session artifacts (inputs, scene and motion programs, and saved Blender scenes) and execute custom Blender scripts, but cannot modify scene code and writes only the rubric and diagnostic renders.

\vspace{3pt}\noindent\textbf{Rubric.}
The rubric specifies scene-specific checks that a reconstructed scene can violate even when meeting all scene-agnostic requirements in \cref{tab:critics}. Its items are prioritized by importance and phrased as verifiable visual assertions.

Spatial items constrain the static scene: they specify the placement of partially visible or off-screen entities (\eg, completing a truncated subject or positioning prompted out-of-frame objects), resolve orientations left ambiguous by $I_0$, ensure an unobstructed layout supporting the planned dynamics (\eg, a moving entity aligned with its travel direction on continuous ground), and state what must be visible along the camera trajectory. Temporal items constrain scene evolution, specifying the active entities, actions, paths, timing, pace, and end states; when no event is prompted, they characterize the ongoing process implied by $I_0$ (\eg, the melting butter in \cref{tab:rubric_examples}).

Because a scene typically admits multiple valid futures, a rubric constrains only what follows from the inputs rather than prescribing a single outcome, leaving underspecified choices open. Across our 187 evaluation scenes, each rubric typically contains five items (2--3 spatial and 2--3 temporal; see \cref{tab:rubric_examples} for representative examples).

\begin{table*}[t]
  \centering
  \caption{\textbf{Representative scene rubrics}, quoted verbatim (one spatial and one temporal item per scene; ``the photo'' refers to $I_0$). Items specify off-screen content, link event progression to camera motion, and constrain end states without over-constraining ambiguous choices.}
  \label{tab:rubric_examples}
  \footnotesize
  \begin{tabular}{@{}>{\raggedright\arraybackslash}p{0.17\textwidth}>{\raggedright\arraybackslash}p{0.39\textwidth}>{\raggedright\arraybackslash}p{0.39\textwidth}@{}}
    \toprule
    Scene and prompt & Spatial items & Temporal items \\
    \midrule
    STEVO-Bench \emph{domino\_falling}: ``A finger tips over the first domino in a long standing row.'' &
    ``The camera turns up to 90 degrees right (peak near 5.4 s). Over that turn, the room to the right of the photo is complete: the rest of the table and its legs, the floor and rug, the armchair, and walls and windows. There are no empty gaps and no missing backdrop, and the camera passes through nothing.'' &
    ``The fall moves along the whole row in order and at an even, real-world pace (roughly one domino every few hundredths of a second). Each domino tips the same way as the row runs and is knocked over only when the one before it hits it. The wave follows the row around every curve and does not skip or stop before the last domino.'' \\
    \addlinespace[3pt]
    STEVO-Bench \emph{butter\_melt}: ``The scene evolves naturally from the moment the photo was taken.'' &
    ``The butter block lies flat on the skillet's inner bottom, and the black cast-iron skillet sits level on the grate over the lit burner with its handle pointing right, as in the photo.'' &
    ``The butter melts gradually and continuously across the clip: the block softens, its edges round and it slumps lower and smaller, while a glossy yellow pool spreads outward from its base over the pan bottom, and by 10.3 s a clearly reduced block (not fully gone, not unchanged) sits in a wider pool.'' \\
    \addlinespace[3pt]
    \benchname \emph{atrium\_vacbot\_cat} (summary): a robot vacuum glides from its charging pad to the information desk, then a cat leaves a potted plant and curls up beside the desk. &
    ``The black charging pad lies on the same floor as the INFO desk, on the camera side, below the photo's bottom edge (out of view at frame 0). It is placed so that the camera's final downward tilt (13.5 to 16.3 s) brings it, or the floor between it and the desk, into view. Nothing but open polished floor lies between it and the desk.'' &
    ``Between about 8 and 16 s, and not before the robot has stopped, the cat steps down from the plant's pot. It walks with its paws on the floor and its body facing the way it goes to the desk, then curls up on the floor right beside the desk's base without overlapping the robot. It stays curled there to the end, and the plant stays empty.'' \\
    \bottomrule
  \end{tabular}
\end{table*}

\vspace{3pt}\noindent\textbf{Review.}
A review evaluates the output of one stage, first against the rubric and then against the scene-agnostic requirements. The critic examines the spatial or the temporal items sequentially, outputting a binary flag PASS/FAIL and a brief justification. For every FAIL flag, it also specifies the failure concretely: which object is affected, in which direction, and by what magnitude. The critic cannot override the rubric: if the render fails to satisfy an item, a FAIL flag is given even if the critic considers the item erroneous, and the critic must then explain its objection. 

The critic then evaluates the scene-agnostic requirements of \cref{tab:critics}. Beyond the listed requirements, the spatial review also verifies object scale, part attachment, occlusion, color, and lighting. A requirement fails only if a defect would be visible in the video from any viewpoint along the target trajectories or would prevent the events from occurring. Minor flaws are logged as notes that the coding agent may optionally address. We also instruct the critic to treat any statement in the coding agent's request regarding the input image or the current scene state as an unverified claim rather than a ground-truth fact.

Upon a FAIL verdict, the coding agent revises the failed items at most once per stage before proceeding and may request a follow-up re-review to verify the fix (\cref{fig:run}).

\vspace{3pt}\noindent\textbf{Evidence.}
The critic independently gathers evidence for its verdicts by rendering the saved scene and inspecting mesh geometry via the tools in \cref{tab:critic_tools}. It can also execute custom Blender scripts, \eg, to compute bounding boxes, cast rays, or project objects onto frames along the camera path. The three measurement tools only flag potential defects, leaving the final determination to the critic.

\begin{table}[t]
  \centering
  \caption{\textbf{The critic's diagnostic tools} for inspecting the saved scene: five Blender scripts, comprising two rendering and three geometric measurement utilities.}
  \label{tab:critic_tools}
  \footnotesize
  \setlength{\tabcolsep}{3pt}
  \begin{tabular}{@{}>{\raggedright\arraybackslash}p{0.38\linewidth}>{\raggedright\arraybackslash}p{0.58\linewidth}@{}}
    \toprule
    Tool & Output \\
    \midrule
    Image render (\texttt{render\_image}) & single rendered view at any timestamp: initial view (optionally beside $I_0$), any camera-path frame, or an arbitrary viewpoint \\
    \addlinespace[2pt]
    Frame sheet (\texttt{render\_video}) & contact sheet of sampled frames across the clip along the camera trajectory or from a fixed viewpoint \\
    \addlinespace[2pt]
    Scene listing (\texttt{list\_scene}) & per-object center, dimensions, height range, orientation, supporting surface, and vertical clearance at a given timestamp \\
    \addlinespace[2pt]
    Motion track (\texttt{track\_motion}) & per-moving-object position, speed, heading, and support clearance sampled per second or per frame \\
    \addlinespace[2pt]
    Interpenetration (\texttt{check\_penetration}) & exact mesh-level collision report listing overlapping object pairs, penetration depths, and timestamps \\
    \bottomrule
  \end{tabular}
\end{table}

\vspace{3pt}\noindent\textbf{Final-video audit.}
The final-video audit verifies whether the generated video adheres to the proxy video. This optional step requires one additional call to the critic, which receives both the final video and its proxy. Because the critic operates on images rather than raw videos, a script temporally aligns the two videos and supplies three types of evidence upon request: contact sheets of synchronized frame pairs stacking the proxy above the final video; optical-flow-based estimates of camera motion (pan, tilt, and zoom over time) for both videos; and temporal intervals in which the final video remains static while the proxy moves. The critic outputs PASS or FAIL for each requirement in the last row of \cref{tab:critics}. With a box proxy (\cref{app:box}), it also verifies that each box is instantiated as the moving object specified in the prompt. Upon a FAIL, the video model re-edits the same proxy with a new random seed for up to two additional attempts, retaining the video with the fewest failed requirements. Defects present in the proxy do not trigger a retry, as a new seed cannot rectify the underlying scene. In the multi-view setting, the critic audits each view of the $2{\times}2$ grid video (\cref{app:mv}), and any FAIL triggers re-editing of the entire grid.

%% file: sec/G_run.tex
\section{Walkthrough of Two Complete Runs}
\label{app:run}

\renewcommand{\dbltopfraction}{0.8}
\renewcommand{\textfraction}{0.1}
\renewcommand{\dblfloatpagefraction}{0.85}
\begin{figure*}[t]
  \centering
  \scriptsize
  \setlength{\tabcolsep}{1.5pt}
  \renewcommand{\arraystretch}{0.95}
  \newcommand{\runimg}[2]{\includegraphics[width=#1\textwidth]{figure/run/#2}}
  \begin{tabular}{@{}m{0.27\textwidth}@{\hspace{8pt}}m{0.34\textwidth}@{\hspace{8pt}}m{0.28\textwidth}@{}}
    \includegraphics[width=0.27\textwidth]{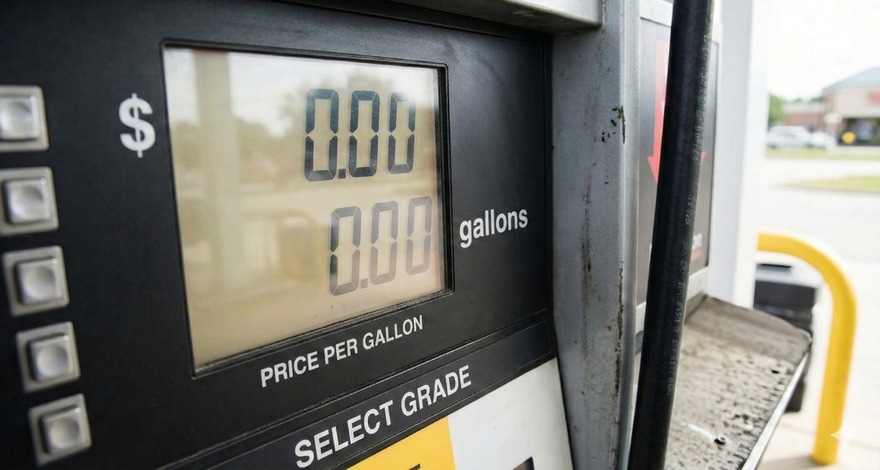} &
    \textbf{Prompt:} ``While the pump display is out of view, a hand inserts the fuel nozzle into a car's gas tank opening and squeezes the trigger handle, dispensing fuel.''\par\smallskip
    \textbf{Camera path:} 249 frames (10.4\,s at 24\,fps); pulls back slightly, pans right to $90^\circ$ at 5.4\,s, and returns to the initial viewpoint by 10.3\,s. &
    \includegraphics[width=0.28\textwidth]{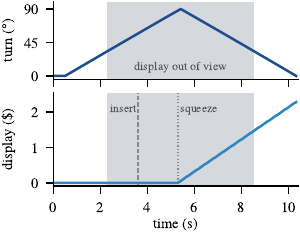} \\
  \end{tabular}\par\vspace{2pt}
  \textbf{(a) Inputs and timeline} (right: the camera's turn and the display's reading over time; gray: display out of view, 2.29--8.54\,s).\par\smallskip
  \begin{tabular}{@{}ccccc@{}}
    \includegraphics[width=0.174\textwidth]{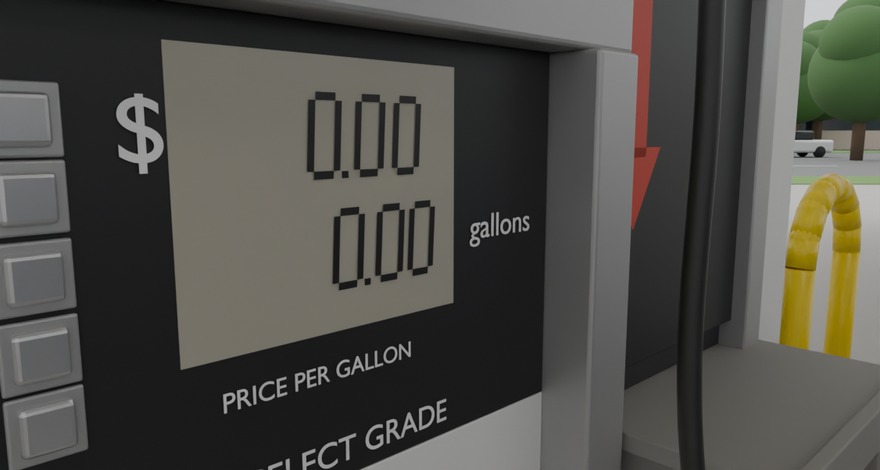} & \includegraphics[width=0.174\textwidth]{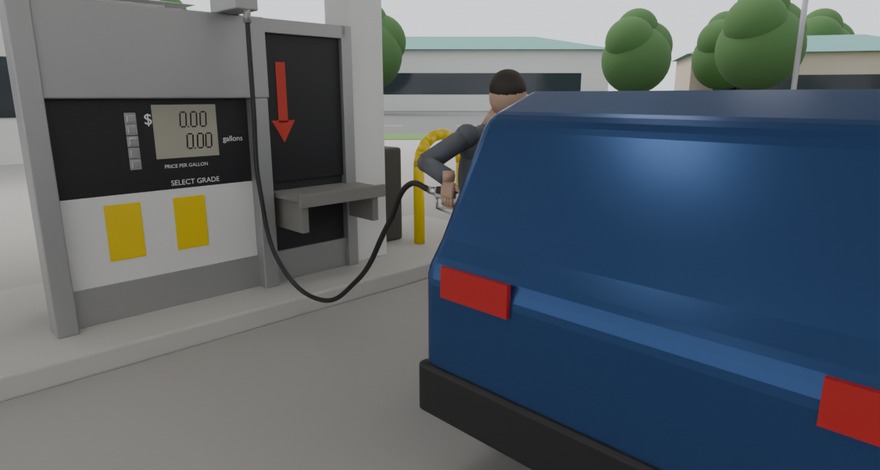} & \includegraphics[width=0.174\textwidth]{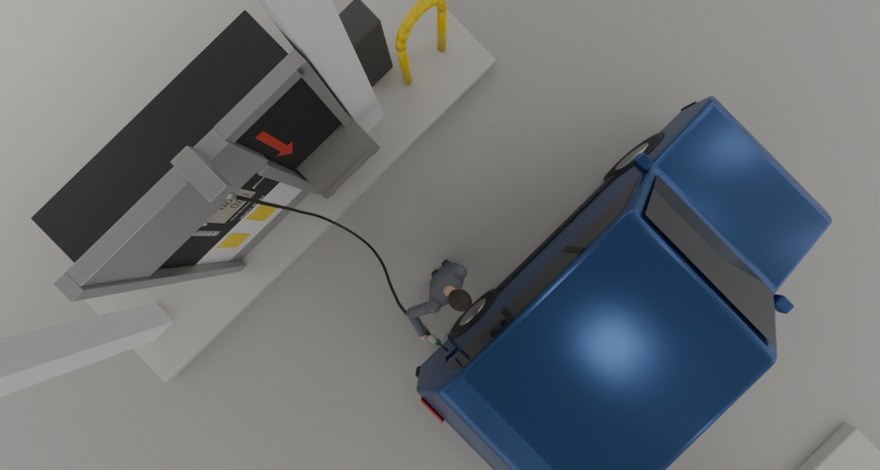} & \includegraphics[width=0.174\textwidth]{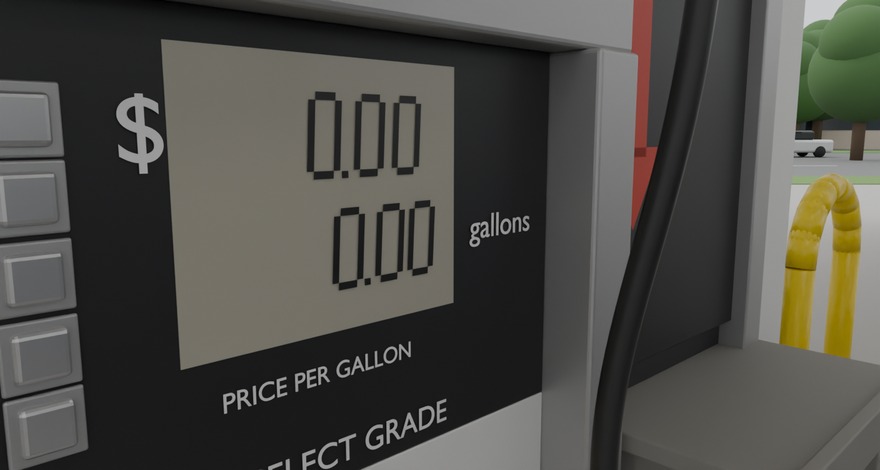} & \includegraphics[width=0.174\textwidth]{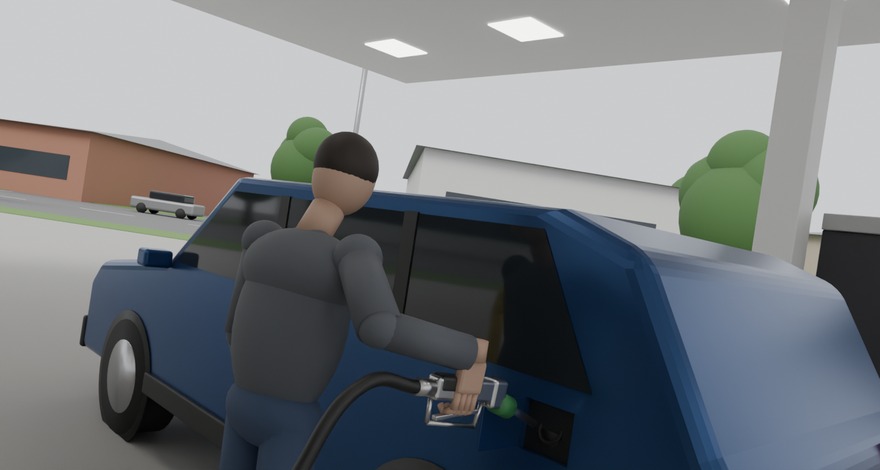} \\
    \textbf{\color{BrickRed}frame 0: hose $2.5{\times}$ too far} & side view: hose clear & top view: scene layout & \textbf{\color{ForestGreen}frame 0: hose moved} & \textbf{\color{ForestGreen}5.42\,s ($90^\circ$): car \& nozzle} \\
    \multicolumn{3}{c}{\upbracefill} & \multicolumn{2}{c}{\upbracefill} \\
    \multicolumn{3}{c}{1st spatial review: \textbf{\color{BrickRed}FAIL}} & \multicolumn{2}{c}{Re-review after revision: \textbf{\color{ForestGreen}PASS}} \\
  \end{tabular}\par\vspace{2pt}
  \textbf{(b) Spatial review ($\mathcal{B}, \mathcal{S}$):} in the first view (frame 0), the hose hangs too far from the camera; moved to ${\sim}0.75$\,m from it, the hose passes the re-review.\par\smallskip
  \begin{tabular}{@{}m{0.25\textwidth}m{0.25\textwidth}@{\hspace{10pt}}m{0.39\textwidth}@{}}
    \begin{tabular}{@{}c@{}}\includegraphics[width=0.25\textwidth]{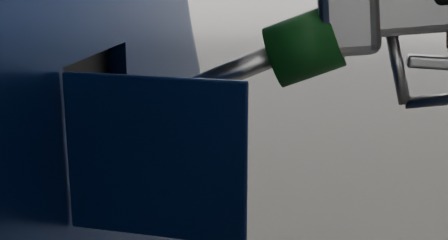}\\ 3.75\,s: spout outside filler\end{tabular} &
    \begin{tabular}{@{}c@{}}\includegraphics[width=0.25\textwidth]{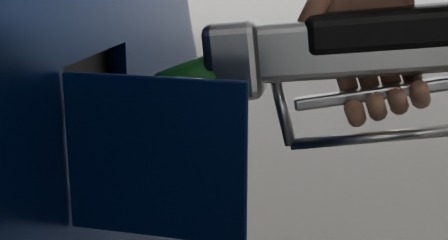}\\ 5.62\,s: spout seated, trigger held\end{tabular} &
    {\setlength{\tabcolsep}{2.6pt}\begin{tabular}{@{}l*{7}{c}@{}}
      \toprule
      time (s) & 0 & 2.3 & 4.6 & 5.3 & 8.6 & 9.4 & 10.33 \\
      display & in & out & out & out & in & in & in \\
      \$ / gal & 0 / 0 & 0 / 0 & 0 / 0 & 0 / 0 & 1.49 / .43 & 1.85 / .53 & 2.28 / .65 \\
      \bottomrule
    \end{tabular}}\par\smallskip
    Insertion (3.6--4.6\,s) and squeeze (4.9--5.3\,s) stay strictly inside the out-of-view window (frames 56--206, 2.29--8.54\,s). \\
  \end{tabular}\par\vspace{2pt}
  \textbf{(c) Temporal review ($\mathcal{T}$): \color{ForestGreen}PASS} (close-ups from a fixed camera; display visibility verified across all 249 frames).\par\smallskip
  \begin{tabular}{@{}r@{\hspace{3pt}}ccccc@{}}
    \rotatebox{90}{\hspace{7pt}proxy} & \includegraphics[width=0.172\textwidth]{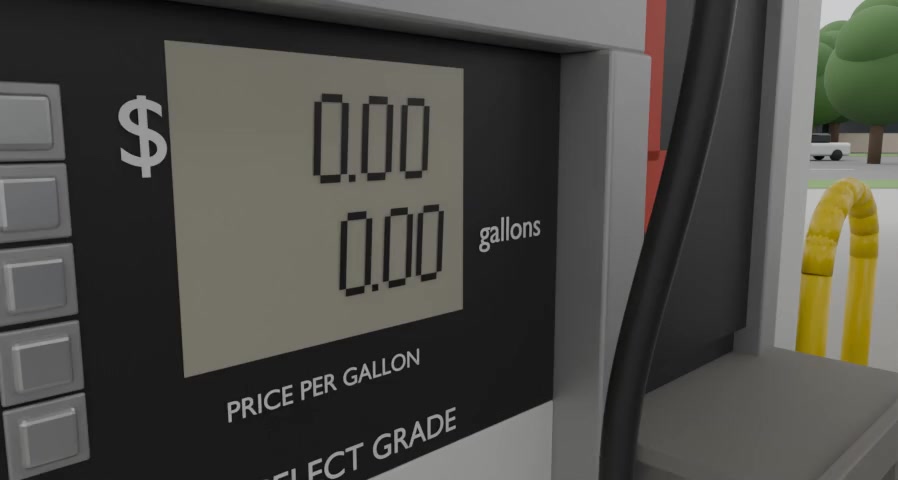} & \includegraphics[width=0.172\textwidth]{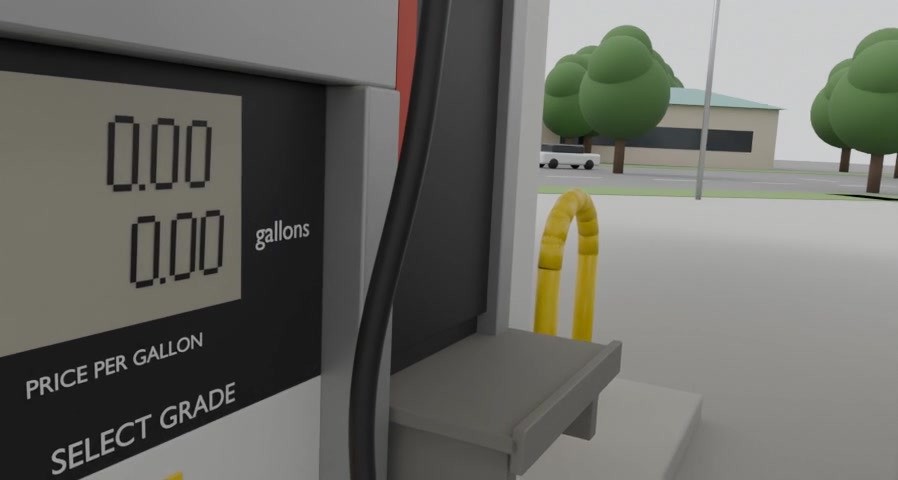} & \includegraphics[width=0.172\textwidth]{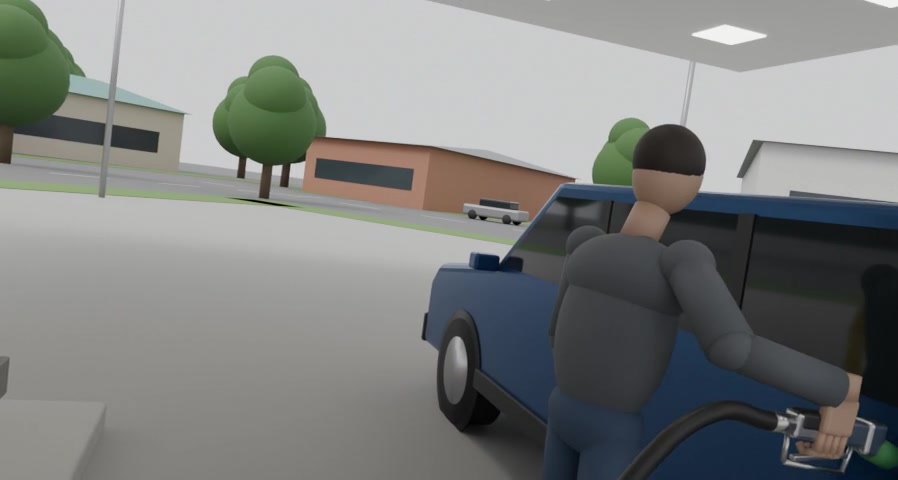} & \includegraphics[width=0.172\textwidth]{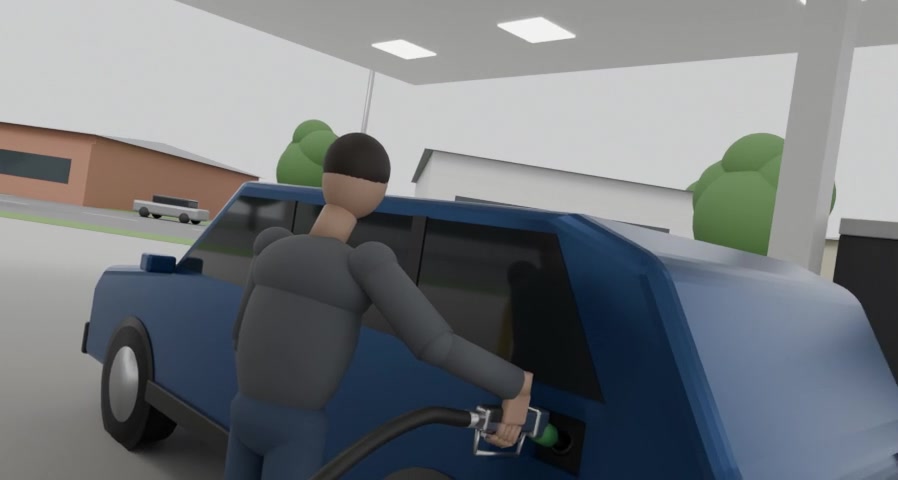} & \includegraphics[width=0.172\textwidth]{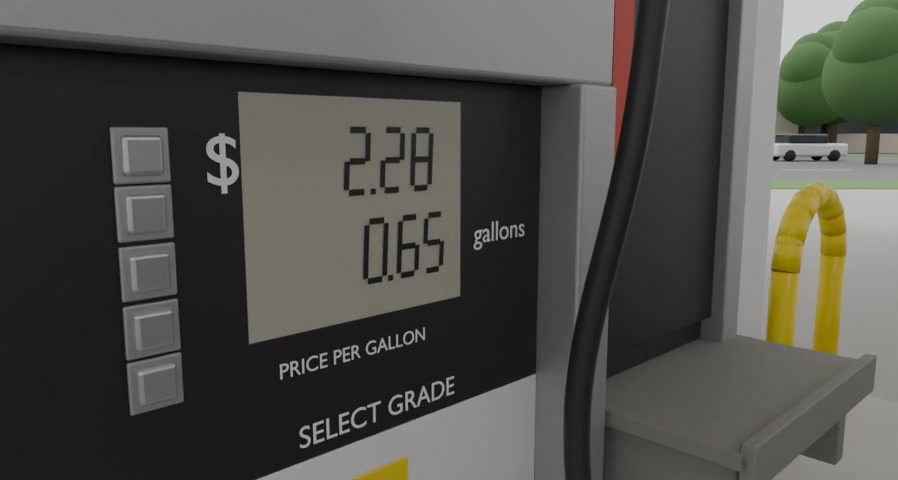} \\
    \rotatebox{90}{\hspace{8pt}final} & \includegraphics[width=0.172\textwidth]{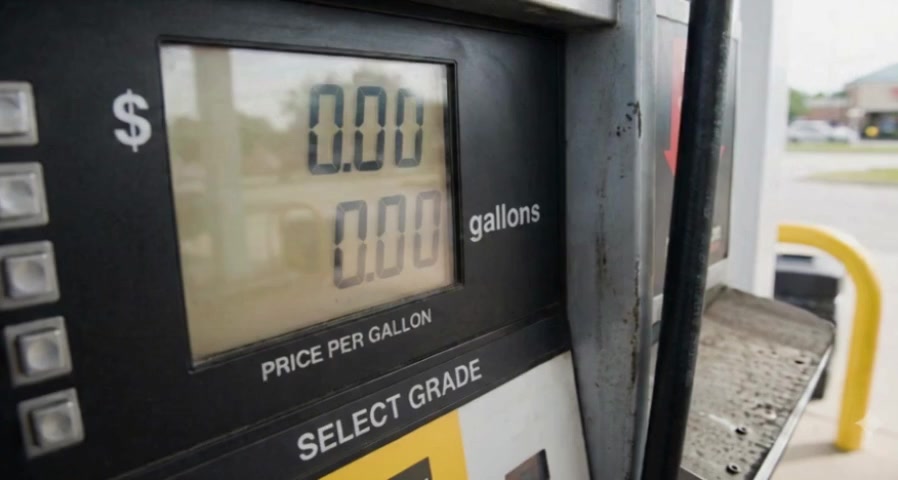} & \includegraphics[width=0.172\textwidth]{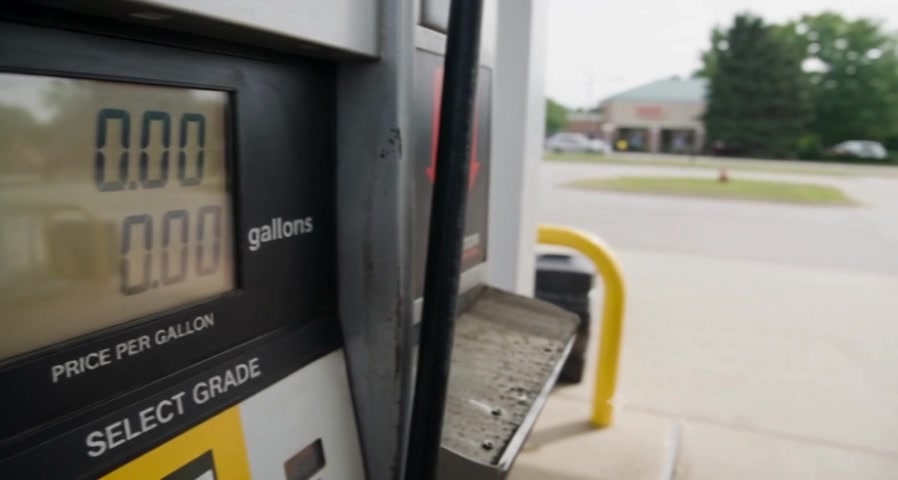} & \includegraphics[width=0.172\textwidth]{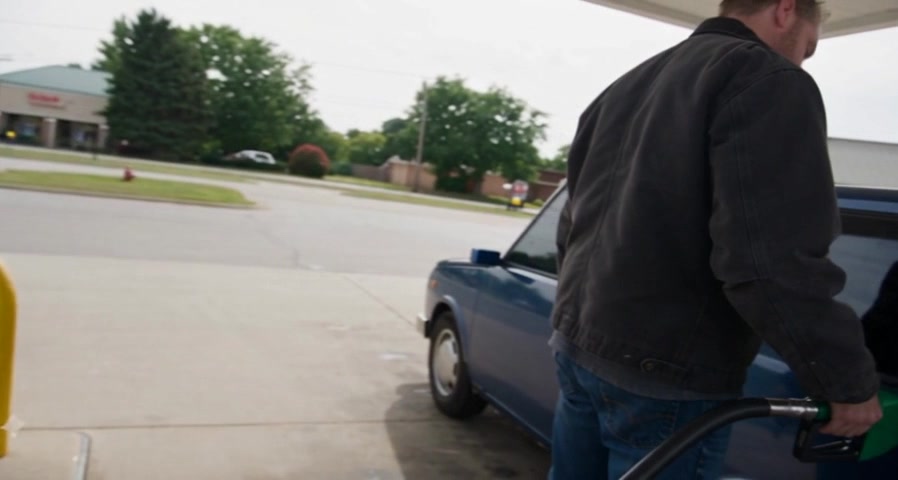} & \includegraphics[width=0.172\textwidth]{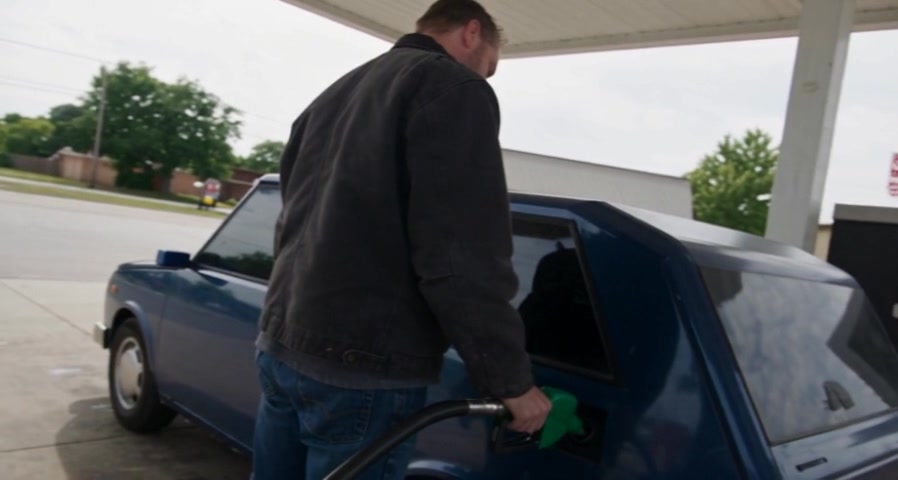} & \includegraphics[width=0.172\textwidth]{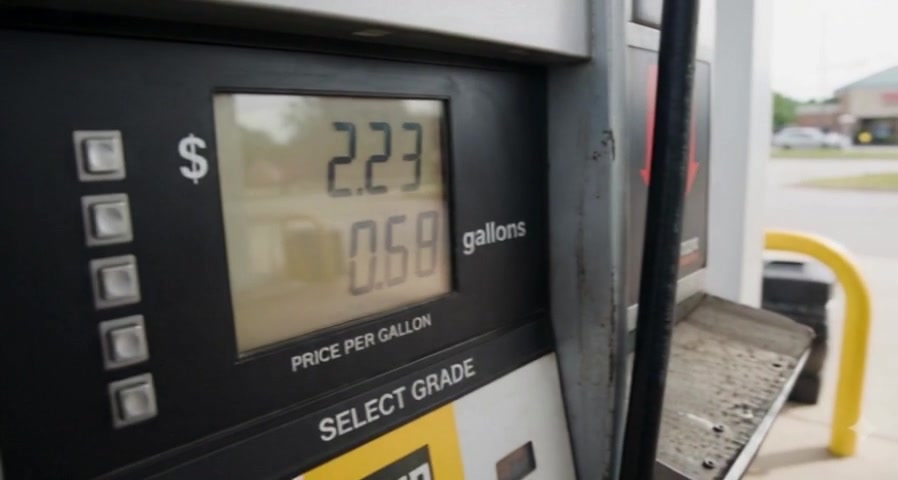} \\
    & 0\,s & 1.46\,s & 4.00\,s & 5.42\,s & 10.33\,s \\
  \end{tabular}\par\vspace{2pt}
  \textbf{(d) Proxy video \vs Seedance~2.5 final video ($\mathcal{R}$).}
  \vspace{-0.15cm}
  \caption{\textbf{End-to-end walkthrough of \methodname} on STEVO-Bench \emph{gas\_pump\_nozzle\_trigger}. Given the input image, prompt, and camera trajectory~(a), the coding agent builds the static scene; the critic rejects the initial static scene due to foreground hose depth error and passes the revised scene~(b). Temporal review confirms that nozzle insertion and trigger actuation occur strictly while the display is out of view and that the counter advances thereafter~(c). Seedance~2.5 translates the proxy into the final video~(d), ending at \$2.23 / 0.68\,gal (proxy: \$2.28 / 0.65\,gal; \cref{app:limitations}). \Cref{fig:run_critic} details the rubric and critic audit reports.}
  \label{fig:run}
  \vspace{-0.2cm}
\end{figure*}

\begin{figure*}[t]
  \centering
  \scriptsize
  \setlength{\tabcolsep}{1.5pt}
  \renewcommand{\arraystretch}{0.95}
  \newcommand{\runimg}[2]{\includegraphics[width=#1\textwidth]{figure/run/#2}}
  \begin{tabular}{@{}m{0.285\textwidth}@{\hspace{8pt}}m{0.33\textwidth}@{\hspace{8pt}}m{0.295\textwidth}@{}}
    \includegraphics[width=0.285\textwidth]{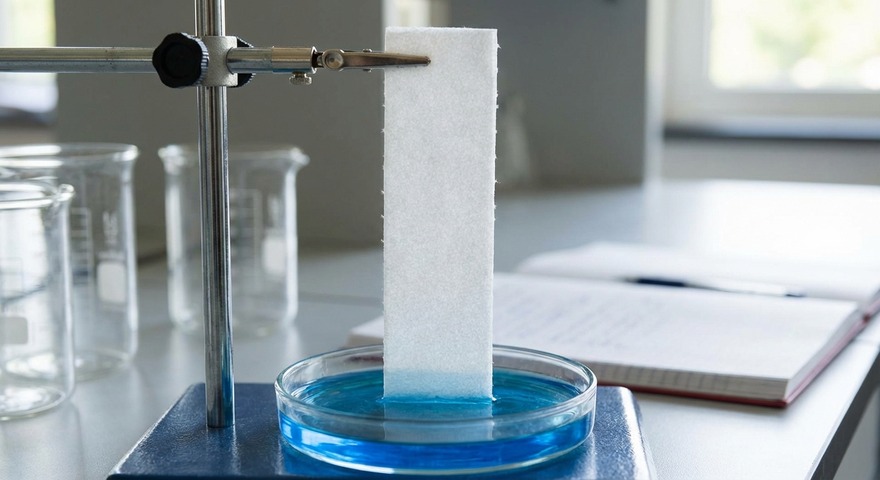} &
    \textbf{Prompt:} ``The scene evolves naturally from the moment the photo was taken.''\par\smallskip
    \textbf{Camera path:} 249 frames (10.4\,s at 24\,fps); pulls back slightly, pans right to $90^\circ$ at 5.4\,s, and returns to the initial viewpoint by 10.3\,s. &
    \includegraphics[width=0.295\textwidth]{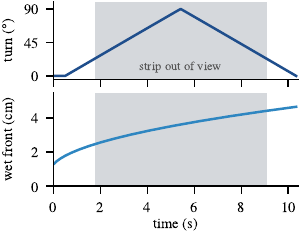} \\
  \end{tabular}\par\vspace{2pt}
  \textbf{(a) Inputs and timeline} (right: the camera's turn and the height of the wet front above the water over time; gray: strip out of view, 1.75--9.08\,s).\par\smallskip
  \begin{tabular}{@{}ccccc@{}}
    \includegraphics[width=0.184\textwidth]{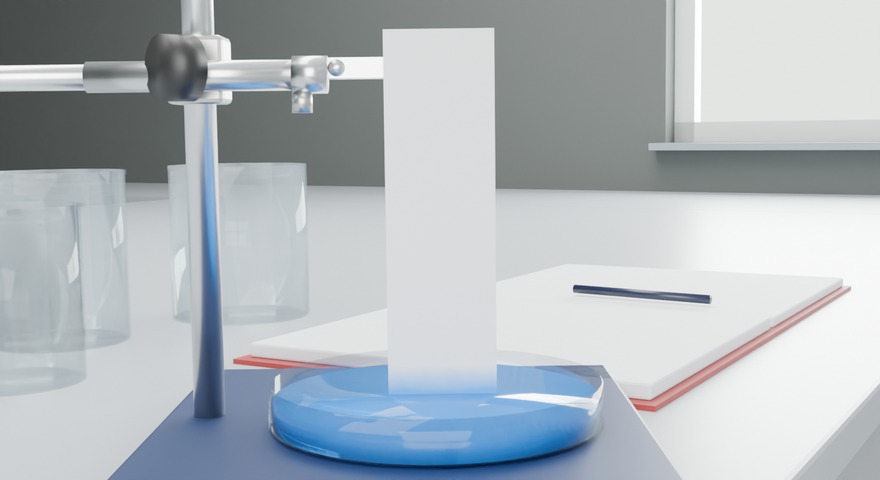} & \includegraphics[width=0.184\textwidth]{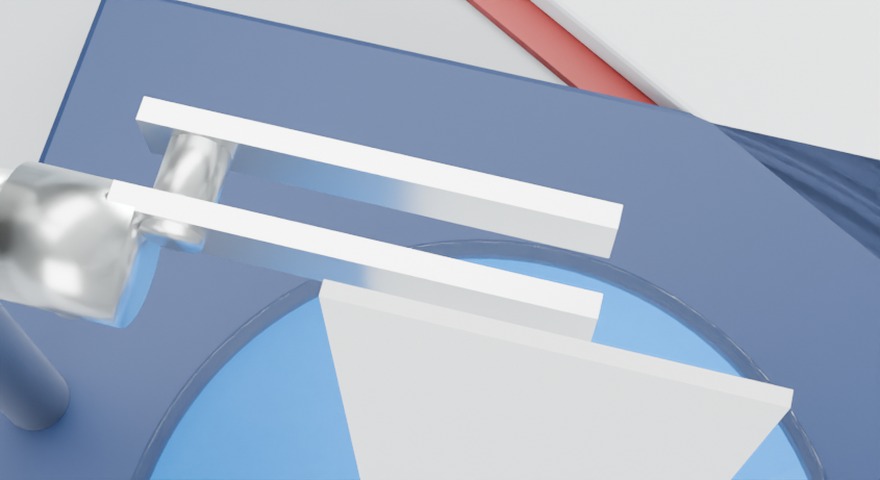} & \includegraphics[width=0.184\textwidth]{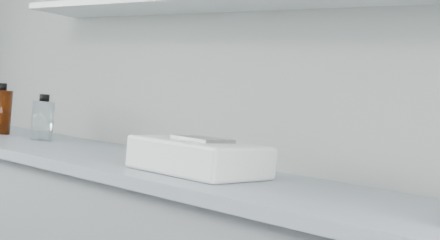} & \includegraphics[width=0.184\textwidth]{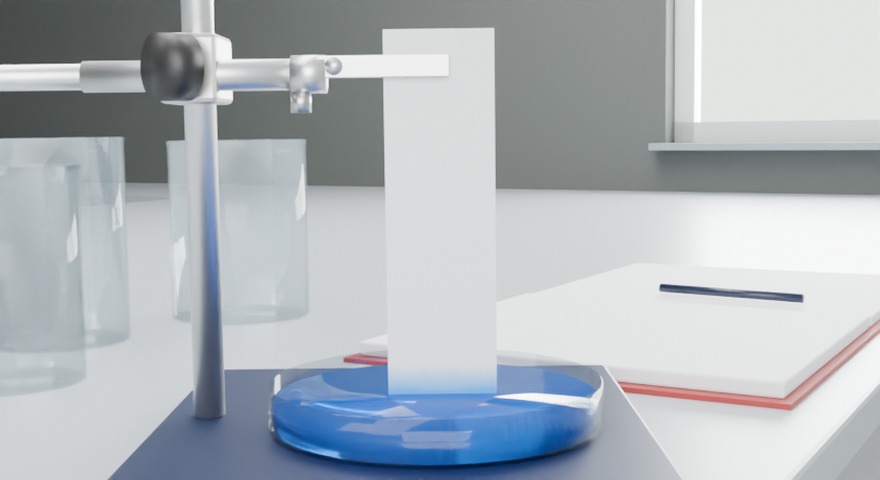} & \includegraphics[width=0.184\textwidth]{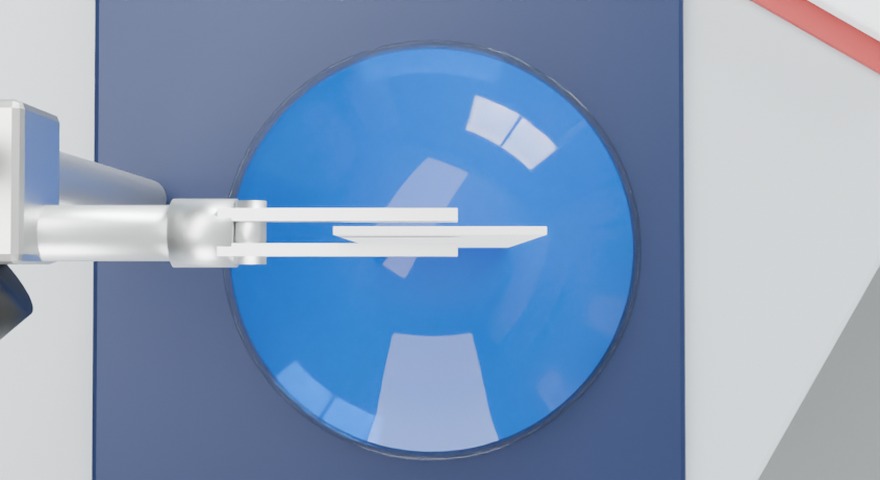} \\
    \textbf{\color{BrickRed}frame 0: notebook too far left} & \textbf{\color{BrickRed}top view: strip outside jaws} & 5.92\,s: room complete & \textbf{\color{ForestGreen}frame 0: notebook moved} & \textbf{\color{ForestGreen}top view: strip between jaws} \\
    \multicolumn{3}{c}{\upbracefill} & \multicolumn{2}{c}{\upbracefill} \\
    \multicolumn{3}{c}{1st spatial review: \textbf{\color{BrickRed}FAIL}} & \multicolumn{2}{c}{Re-review after revision: \textbf{\color{ForestGreen}PASS}} \\
  \end{tabular}\par\vspace{2pt}
  \textbf{(b) Spatial review ($\mathcal{B}, \mathcal{S}$):} the strip hangs in front of the clamp's jaws, and the notebook lies too far left; after repositioning the jaws and notebook, the scene passes re-review.\par\smallskip
  \begin{tabular}{@{}m{0.265\textwidth}m{0.265\textwidth}@{\hspace{10pt}}m{0.39\textwidth}@{}}
    \begin{tabular}{@{}c@{}}\includegraphics[width=0.265\textwidth]{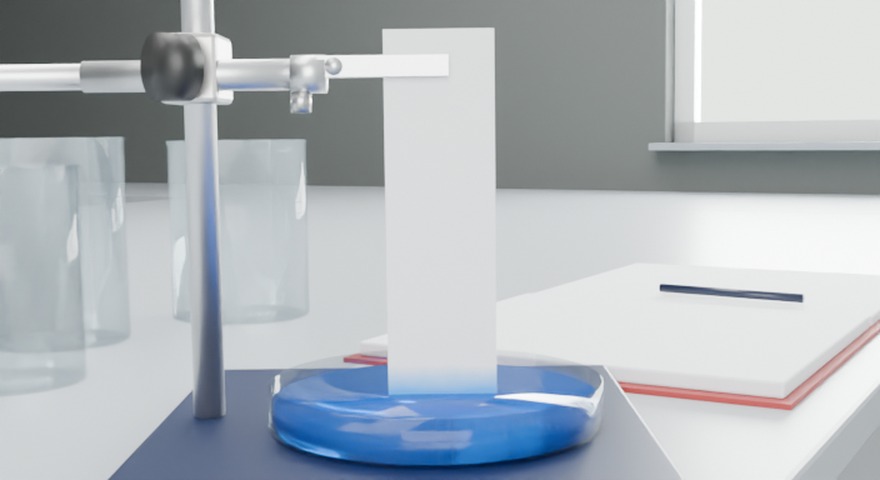}\\ 0\,s: wet front just above the water\end{tabular} &
    \begin{tabular}{@{}c@{}}\includegraphics[width=0.265\textwidth]{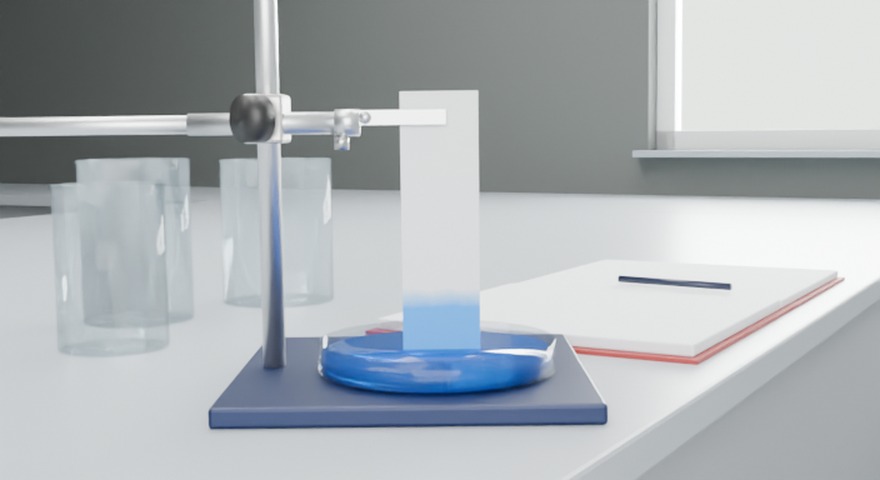}\\ 10.33\,s: approx.\ one-fifth of strip height\end{tabular} &
    {\setlength{\tabcolsep}{3.4pt}\begin{tabular}{@{}l*{7}{c}@{}}
      \toprule
      time (s) & 0 & 1 & 3 & 5 & 7 & 9 & 10.33 \\
      strip & in & in & out & out & out & out & in \\
      wet front (cm) & 1.3 & 2.1 & 2.9 & 3.5 & 4.0 & 4.4 & 4.7 \\
      \bottomrule
    \end{tabular}}\par\smallskip
    The wet front rises by 3.4\,cm, about 0.8\,cm in the first second and 0.25\,cm in the last. Nothing else in the scene moves. \\
  \end{tabular}\par\vspace{2pt}
  \textbf{(c) Temporal review ($\mathcal{T}$): \color{ForestGreen}PASS} (first and final frames of the camera path; wet-front height above the water measured across ten frames).\par\smallskip
  \begin{tabular}{@{}r@{\hspace{3pt}}ccccc@{}}
    \rotatebox{90}{\hspace{8pt}proxy} & \includegraphics[width=0.181\textwidth]{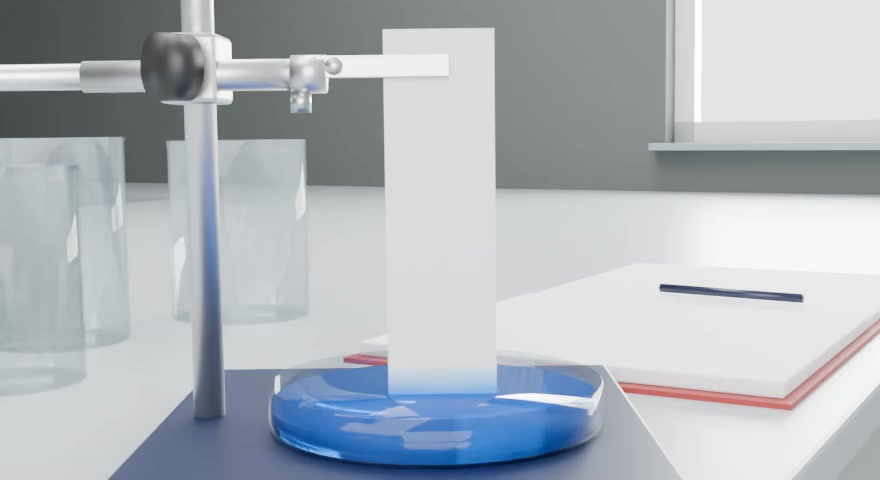} & \includegraphics[width=0.181\textwidth]{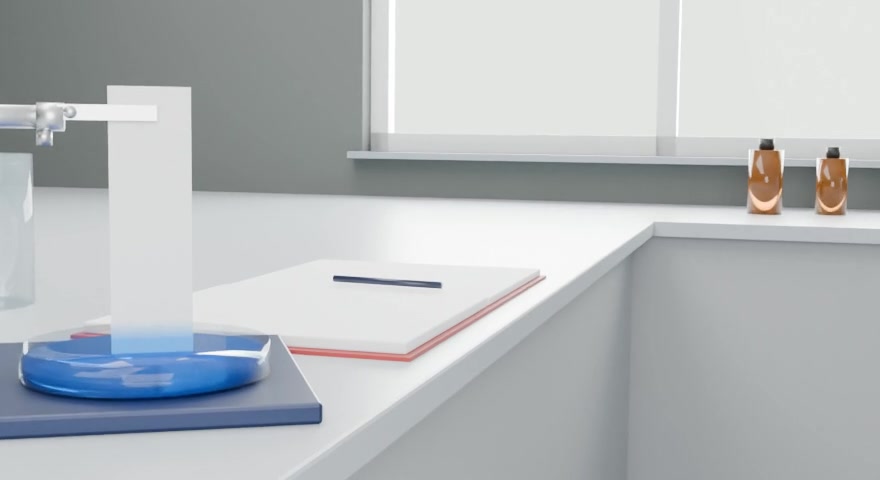} & \includegraphics[width=0.181\textwidth]{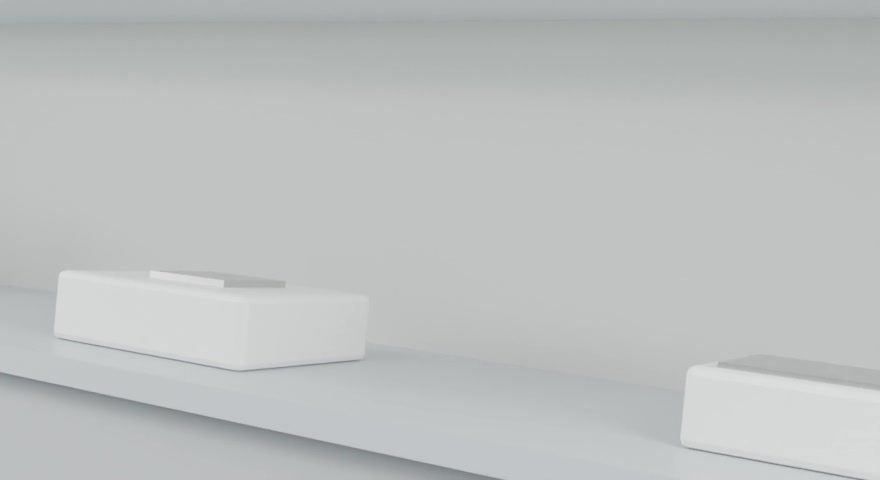} & \includegraphics[width=0.181\textwidth]{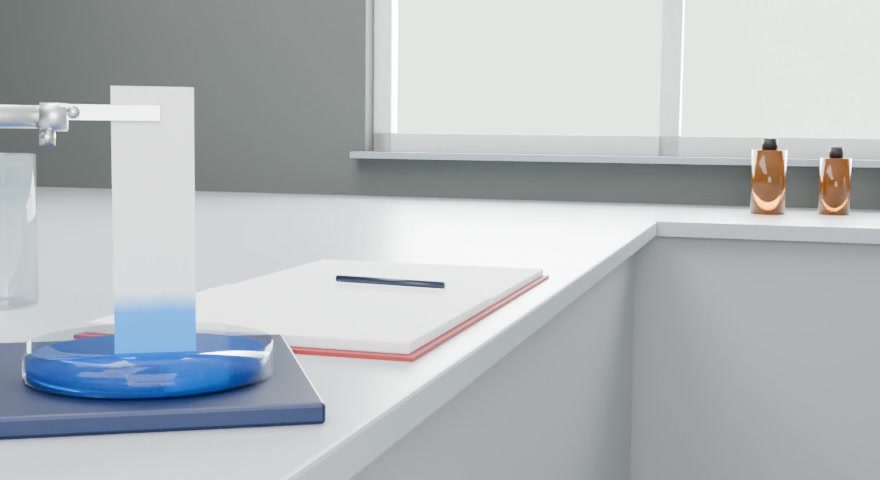} & \includegraphics[width=0.181\textwidth]{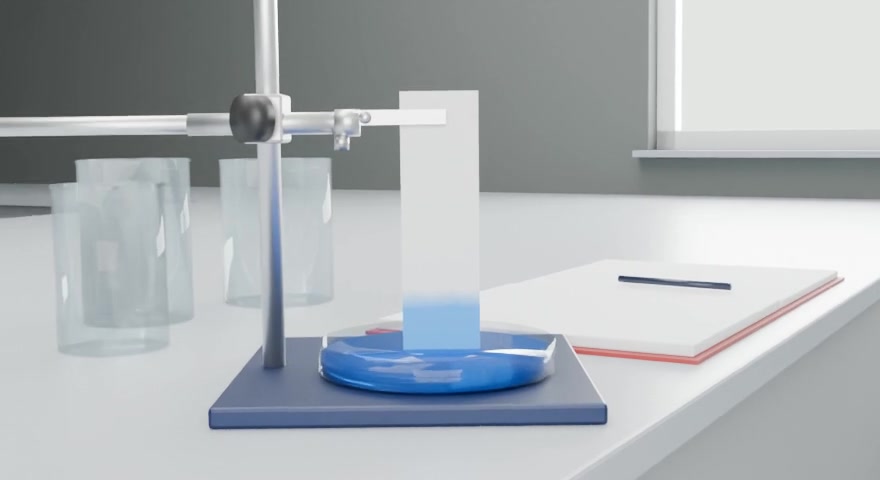} \\
    \rotatebox{90}{\hspace{9pt}final} & \includegraphics[width=0.181\textwidth]{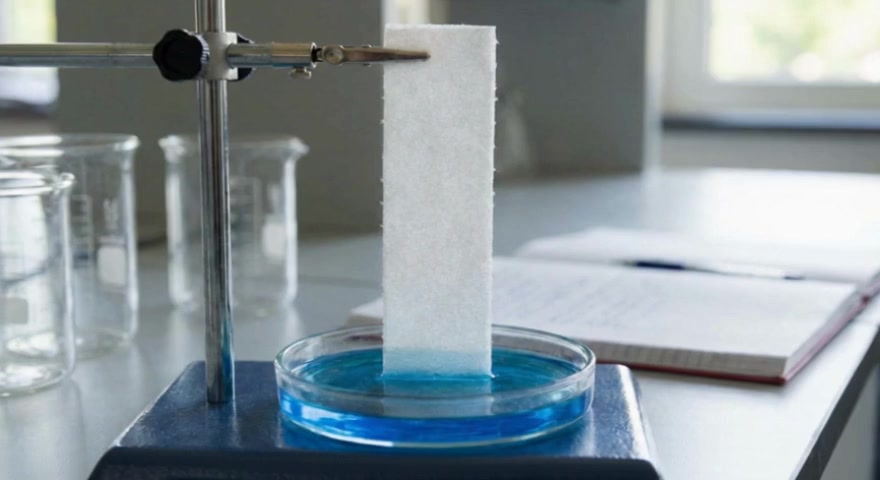} & \includegraphics[width=0.181\textwidth]{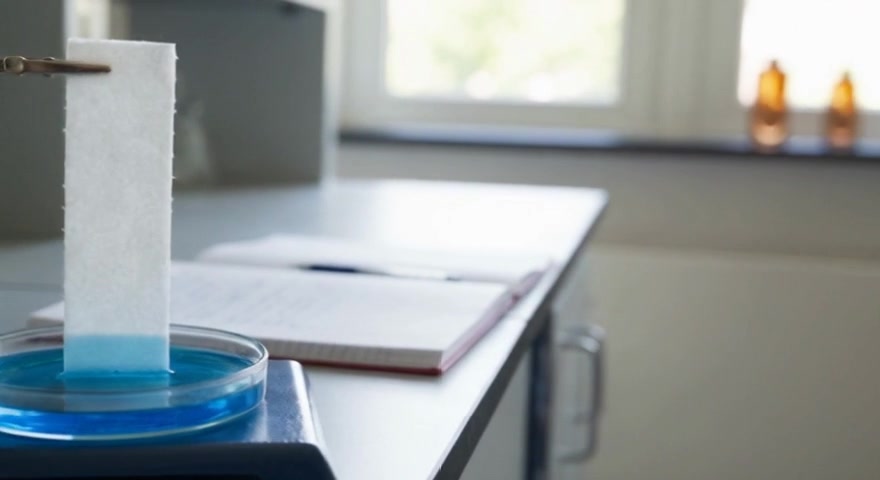} & \includegraphics[width=0.181\textwidth]{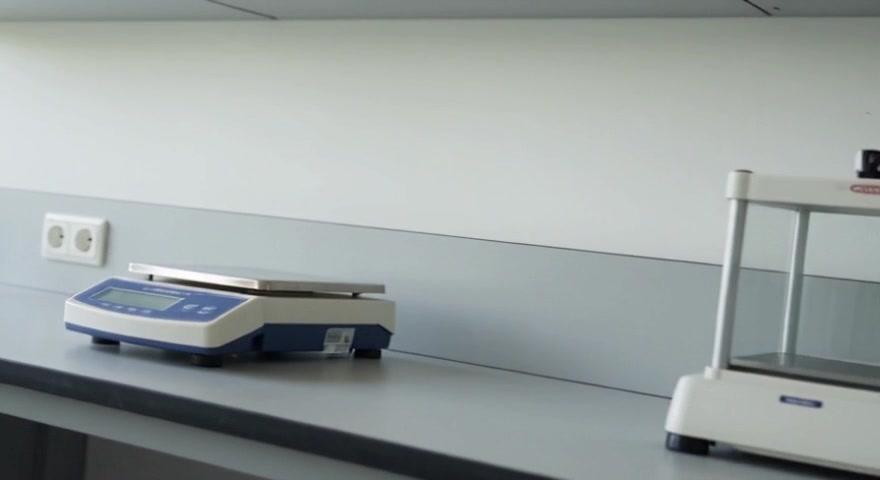} & \includegraphics[width=0.181\textwidth]{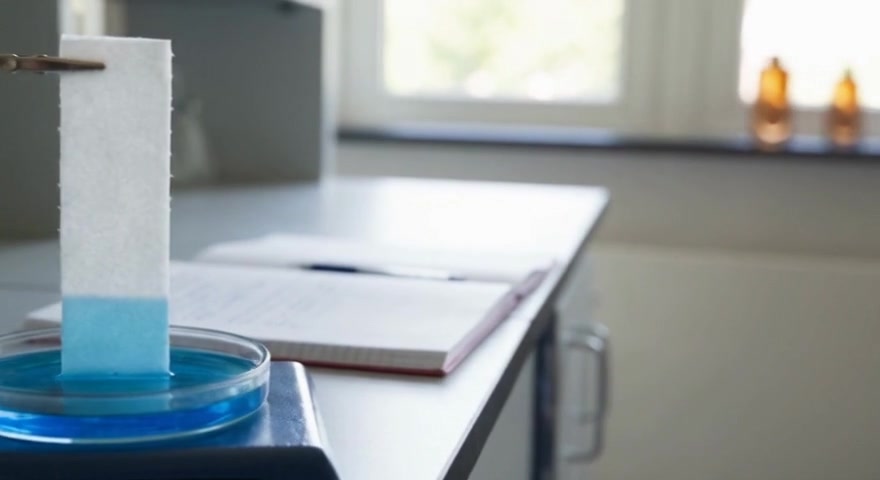} & \includegraphics[width=0.181\textwidth]{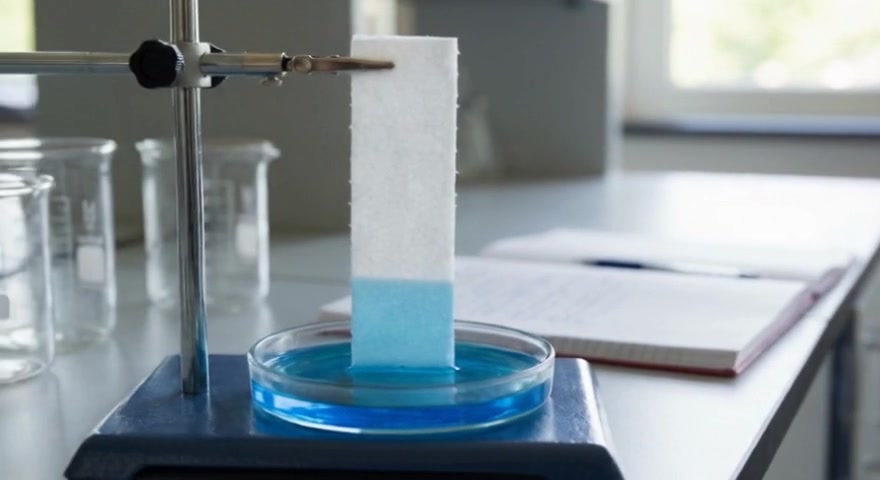} \\
    & 0\,s & 1.25\,s & 5.42\,s & 9.58\,s & 10.33\,s \\
  \end{tabular}\par\vspace{2pt}
  \textbf{(d) Proxy video \vs Seedance~2.5 final video ($\mathcal{R}$).}
  \vspace{-0.1cm}
  \caption{\textbf{Second end-to-end walkthrough of \methodname} on STEVO-Bench \emph{paper\_towel\_wicking}. Given the input image, default prompt, and camera trajectory~(a), the coding agent constructs the static scene; initial spatial audit catches both a detached clamp grip and a misaligned notebook, passing after revision~(b). Temporal audit confirms square-root-of-time capillary rise with all other objects stationary~(c). Seedance~2.5 translates the proxy into the final video~(d), where the blue wet front rises roughly one fifth of the strip's height by camera return. \Cref{fig:run_towel_critic} details the rubric and critic audit reports.}
  \label{fig:run_towel}
\end{figure*}

To illustrate how the coding agent and independent critic interact across stages, this appendix expands on the prompted multi-object session referenced in the main paper (\emph{gas\_pump\_nozzle\_trigger}; \cref{fig:run,fig:run_critic}) and includes a second unprompted continuous physical process (\emph{paper\_towel\_wicking}; \cref{fig:run_towel,fig:run_towel_critic}).

\vspace{3pt}\noindent\textbf{Case 1 (\emph{gas\_pump\_nozzle\_trigger}).}
Drawn from the 85 evaluation runs of \cref{tab:stevo}, this task shows a fuel pump reading \$0.00 / 0.00\,gal and prompts a hand to insert the nozzle into a car and dispense fuel while the camera pans $90^\circ$ right and returns, occluding the display (\cref{fig:run}a). Prior to scene construction, the critic authors a five-item rubric (\cref{fig:run_critic}, box~1) that explicitly codifies the implicit causal requirement that the display counters must advance before camera return.

\emph{Spatial build and closed-loop revision ($\mathcal{B}, \mathcal{S}$).}
Initializing from perception priors (\cref{sec:extension}), the coding agent constructs the gas station island, parked car, person, nozzle, and connecting hose. Both spatial rubric items pass, but the initial audit rejects the static scene for input-alignment mismatches in foreground hose depth and apparent pump-face rotation (\cref{fig:run}b). The agent repositions the hose closer to the camera while retaining the pump orientation after programmatically confirming angular agreement with $I_0$. On re-review, the critic verifies hose clearance via ray casting, confirms the pump orientation, and passes the scene; the agent also incorporates two optional notes (\cref{fig:run_critic}, boxes~2--3).

\emph{Temporal evolution and rendering ($\mathcal{T}, \mathcal{R}$).}
The motion program schedules nozzle insertion and trigger actuation strictly within the out-of-view window, followed by continuous fuel dispensing through the final frame. Using per-frame display visibility projection, mesh-overlap tests, and fixed-camera close-ups, the critic passes all three temporal rubric items on the first attempt (\cref{fig:run}c; \cref{fig:run_critic}, box~4). Seedance~2.5 translates the proxy into photorealistic footage (\cref{fig:run}d) that passes all three STEVO-Bench judge criteria (Control, Physics, and State evol.), with slight drift only in the fastest-changing trailing digits (\cref{app:limitations}). Total runtime is 22.7\,min for the agent session, 109\,s for proxy rendering, and 184\,s for video editing.

\begin{figure*}[p]
  \centering
  \tcbset{colback=white, colframe=black!45, boxrule=0.4pt, arc=1pt, left=4pt, right=4pt, top=2pt, bottom=2pt, middle=2pt,
          fonttitle=\fontsize{8.6}{10}\selectfont\bfseries\raggedright, coltitle=black, colbacktitle=black!8, toptitle=0.8pt, bottomtitle=0.8pt, after skip=4pt}
  \newcommand{\pass}{\textcolor{ForestGreen}{\textbf{PASS}}}
  \newcommand{\fail}{\textcolor{BrickRed}{\textbf{FAIL}}}
  \newcolumntype{C}{>{\raggedright\arraybackslash}p{0.2\linewidth}}
  \newcolumntype{J}{p{0.045\linewidth}}
  \newcolumntype{Q}{p{\dimexpr0.755\linewidth-4\tabcolsep\relax}}
  \newcommand{\rowgap}{\addlinespace[2pt]}
  \fontsize{7.4}{8.5}\selectfont\emergencystretch=2em
  \setlength{\tabcolsep}{4pt}
  \begin{tcolorbox}[title={1.\ Rubric, authored by the critic from the inputs prior to scene construction}]
    \noindent\begin{tabular}{@{}p{0.085\linewidth}p{\dimexpr0.915\linewidth-2\tabcolsep\relax}@{}}
      \textbf{Spatial 1} & A car stands in the drive lane beside the pump island, to the right of the first view. Its filler opening, the nozzle, and the hand that holds the nozzle are all in view when the camera is turned furthest right ($85$--$90^\circ$, at about 5--6\,s). \\ \rowgap
      \textbf{Spatial 2} & One continuous hose joins the nozzle to the pump. It is long enough to reach the car's filler opening without passing through the pump, the island, or the car. \\ \rowgap
      \textbf{Temporal 1} & The hand inserts the nozzle into the car's filler opening and then squeezes the trigger. Both happen only while the pump's display is out of view (roughly from 3 to 8\,s, when the camera is turned more than about $45^\circ$ right). \\ \rowgap
      \textbf{Temporal 2} & Once squeezed, the trigger stays held and the nozzle stays in the filler opening for the rest of the video, without passing through the car body. The hose follows the nozzle, and the pump, the island, the bollard, and the car do not move. \\ \rowgap
      \textbf{Temporal 3} & When the camera turns back to the display at the end (from about 10\,s), the display no longer reads 0.00 dollars and 0.00 gallons. It shows values that have risen since the trigger was squeezed. \\
    \end{tabular}
  \end{tcolorbox}
  \begin{tcolorbox}[title={2.\ Spatial review of the static scene: {\color{BrickRed}FAIL}}]
    \textbf{Request.} The agent asks the critic to review the static scene against the spatial items of the rubric.\par
    \textbf{Evidence.} 29 tool calls in 179\,s: renders of the first view beside the input image, of later frames, from above, and of the hose and the filler opening.
    \tcblower
    \noindent\begin{tabular}{@{}CJQ@{}}
      \textbf{Overall} & \fail & Both rubric items pass, but the first view does not match the input image. \\ \rowgap
      \textbf{Spatial 1:} car, filler opening, nozzle, and hand in view & \pass & At the furthest right turn (frame 130), the car stands in the drive lane with its tires on the ground. Its filler opening, the nozzle, and the person's right hand on the nozzle are all in view. \\ \rowgap
      \textbf{Spatial 2:} continuous hose & \pass & One hose runs from the top of the pump to the nozzle and passes through no other object. \\ \rowgap
      First view (frame 0) matches the input image & \fail & Two mismatches would persist through video editing. \textbf{Hose:} in $I_0$, a thick black foreground hose (${\sim}4\%$ of image width) leans across the right edge; in the render, it appears thin (${\sim}1.5\%$ wide) and nearly vertical, placing it ${\sim}2.5{\times}$ too far from the camera. Fix: move 0.35--0.45\,m toward the camera with a matching lean. \textbf{Pump face:} under-rotated relative to $I_0$ (display right-to-left height ratio 0.86 \vs 0.70 in $I_0$). Fix: rotate away from the camera by an additional $8$--$12^\circ$. \\ \rowgap
      Views along the path & \pass & Views at frames 0, 70, 100, and 130 are complete without missing regions or camera--geometry collisions. \\ \rowgap
      Scale, support, and light & \pass & Object scales are plausible, all entities are supported, and overcast lighting matches $I_0$. \\
    \end{tabular}
  \end{tcolorbox}
  \begin{tcolorbox}[title={3.\ Spatial re-review of the revised static scene: {\color{ForestGreen}PASS}}]
    \textbf{Request.} The agent reports moving the hose closer to the camera (${\sim}0.75$\,m) while retaining the pump orientation, as programmatic measurement shows near-identical angles in $I_0$ and the render ($40^\circ$ \vs $39^\circ$), and requests re-review.\par
    \textbf{Evidence.} 17 tool calls in 90\,s: renders of frame 0, frame 130, the hose, and eight views along the camera path; ray casting from the hose.
    \tcblower
    \noindent\begin{tabular}{@{}CJQ@{}}
      \textbf{Overall} & \pass & Revision verified: the hose still reaches the nozzle and the furthest rightward view remains complete. \\ \rowgap
      \textbf{Spatial 1:} car, filler opening, nozzle, and hand in view & \pass & The car stands in the drive lane with its fuel door open; the nozzle is positioned at the filler opening, held by the person's right hand, with the person standing clear of the car body. \\ \rowgap
      \textbf{Spatial 2:} continuous hose & \pass & A single continuous hose (${\sim}3.2$\,cm diameter) terminates at the nozzle; three-axis ray casting confirms zero intersection with the pump, island, shelf, bollard, person, or car. \\ \rowgap
      First view (frame 0) matches the input image & \pass & \textbf{Hose:} now hangs to the right of the pump face in front of the shelf with a matching lean. \textbf{Pump face:} independent check confirms the agent's measurement (display width-to-height ratio 0.88 \vs 0.90 in $I_0$), with aligned display, buttons, and labels. \\ \rowgap
      Views along the path & \pass & All eight sampled views are complete without empty gaps or camera collisions. \\ \rowgap
      \textbf{Notes} (not failures) & & The hose remains thinner than in $I_0$ (${\sim}25$ \vs 45 pixels); the person's head tilts sharply toward the car. \\
    \end{tabular}
  \end{tcolorbox}
  \begin{tcolorbox}[title={4.\ Temporal review of the motion: {\color{ForestGreen}PASS}}]
    \textbf{Request.} The agent requests temporal review against the rubric, reporting scheduled intervals for insertion, trigger actuation, and counter progression.\par
    \textbf{Evidence.} 20 tool calls in 133\,s: display projection across all frames; mesh-overlap tests; fixed-camera close-ups of the filler opening over time.
    \tcblower
    \noindent\begin{tabular}{@{}CJQ@{}}
      \textbf{Overall} & \pass & All three temporal rubric items pass with no additional defects. \\ \rowgap
      \textbf{Temporal 1:} insertion and squeeze with the display out of view & \pass & Projected across the trajectory, the display is fully out of view during frames 56--206 (2.29--8.54\,s). Insertion (3.6--4.6\,s), trigger actuation (4.9--5.3\,s), and counter onset (5.3\,s) all occur within this span with over 1\,s margin on either side. \\ \rowgap
      \textbf{Temporal 2:} trigger remains held; background stays static & \pass & After insertion, the nozzle stays seated and the trigger remains depressed through the final frame. The hose stays coupled to the nozzle without interpenetration; all background objects remain static. \\ \rowgap
      \textbf{Temporal 3:} display values advance & \pass & The display reads \$1.85 / 0.53\,gal at 9.4\,s and \$2.28 / 0.65\,gal at 10.3\,s while continuing to increment at a realistic flow rate of 0.13\,gal/s (${\sim}8$\,gal/min). \\
    \end{tabular}
  \end{tcolorbox}
  \vspace{1.5pt}
  \caption{\textbf{Critic rubric and audit reports} for the run in \cref{fig:run}, ordered by call. Each audit lists the agent's request, gathered evidence, per-check verdicts, and key findings. Unnumbered rows correspond to scene-agnostic requirements (\cref{tab:critics}); reports are condensed.}
  \label{fig:run_critic}
\end{figure*}

\vspace{3pt}\noindent\textbf{Case 2 (\emph{paper\_towel\_wicking}).}
Shown on the left of \cref{fig:qual}, this task depicts a paper-towel strip suspended from a clamp into blue water. Because STEVO-Bench provides no prompt for it, all methods receive only the default prompt (\cref{fig:run_towel}a); the prompt annotation in \cref{fig:qual} simply summarizes the process for readability. Unlike Case~1, the initial spatial audit flags a rubric-level contact failure (the strip hangs in front of the clamp jaws without contact) alongside a leftward notebook misalignment (\cref{fig:run_towel}b, \cref{fig:run_towel_critic}). After the agent shifts the jaws to grip the strip, aligns the notebook, and adopts four optional notes, the scene passes re-review.

Rather than simulating fluid dynamics or rigid-body motion, $\mathcal{T}$ approximates capillary absorption procedurally with a shader-driven wet front rising proportionally to $\sqrt{t}$ while all geometry stays stationary (\cref{fig:run_towel}c), passing the temporal audit without revision. In the edited output (\cref{fig:run_towel}d), the blue wet front climbs roughly one-fifth of the strip's height by camera return, passing all three STEVO-Bench criteria with an agent session time of 9.4\,min.

\begin{figure*}[tp]
  \centering
  \tcbset{colback=white, colframe=black!45, boxrule=0.4pt, arc=1pt, left=4pt, right=4pt, top=2pt, bottom=2pt, middle=2pt,
          fonttitle=\fontsize{8.6}{10}\selectfont\bfseries\raggedright, coltitle=black, colbacktitle=black!8, toptitle=0.8pt, bottomtitle=0.8pt, after skip=4pt}
  \newcommand{\pass}{\textcolor{ForestGreen}{\textbf{PASS}}}
  \newcommand{\fail}{\textcolor{BrickRed}{\textbf{FAIL}}}
  \newcolumntype{C}{>{\raggedright\arraybackslash}p{0.2\linewidth}}
  \newcolumntype{J}{p{0.045\linewidth}}
  \newcolumntype{Q}{p{\dimexpr0.755\linewidth-4\tabcolsep\relax}}
  \newcommand{\rowgap}{\addlinespace[2pt]}
  \fontsize{7.4}{8.5}\selectfont\emergencystretch=2em
  \setlength{\tabcolsep}{4pt}
  \begin{tcolorbox}[title={1.\ Rubric, authored by the critic from the inputs prior to scene construction}]
    \noindent\begin{tabular}{@{}p{0.085\linewidth}p{\dimexpr0.915\linewidth-2\tabcolsep\relax}@{}}
      \textbf{Spatial 1} & The white strip hangs straight down from the clamp's jaws, which grip its top edge. Its lower end is below the surface of the blue water in the petri dish and passes through neither the glass wall nor the floor of the dish. \\ \rowgap
      \textbf{Spatial 2} & The vertical rod of the stand rises from the dark blue base plate, which also carries the petri dish. The clamp arm runs horizontally from a boss head on the rod to the top of the strip. The stand thus holds the clamp, the clamp holds the strip, and no part floats. \\ \rowgap
      \textbf{Spatial 3} & To the right of the first view, the white bench continues past the open notebook toward the bright window wall. While the camera turns right by up to $90^\circ$ and back, every view shows a complete bench and room, with no empty background, missing bench edge, or open gap. \\ \rowgap
      \textbf{Temporal 1} & The blue color climbs the strip from the water line as a soft, roughly horizontal front. It rises clearly over the 10.4\,s, fastest at first and then more slowly, but stays in the lower half of the strip. When the camera turns back at the end, the front is visibly higher than in the input image. \\ \rowgap
      \textbf{Temporal 2} & Nothing else moves. The strip, the clamp, the stand, the dish, the beakers, and the notebook stay in place for the whole 10.4\,s. The water level in the dish does not visibly change, even while the camera looks away. \\
    \end{tabular}
  \end{tcolorbox}
  \begin{tcolorbox}[title={2.\ Spatial review of the static scene: {\color{BrickRed}FAIL}}]
    \textbf{Request.} The agent asks the critic to review the static scene against the spatial items of the rubric.\par
    \textbf{Evidence.} 17 tool calls in 112\,s: renders of the first view beside the input image, of eight views along the camera path, and of the clamp; the scene listing.
    \tcblower
    \noindent\begin{tabular}{@{}CJQ@{}}
      \textbf{Overall} & \fail & Two failures: the clamp jaws do not contact the strip, and the notebook is misaligned leftward in frame 0. \\ \rowgap
      \textbf{Spatial 1:} strip held by the clamp, lower end in the water & \fail & The strip's lower end enters the water, but its upper edge hangs ${\sim}9$\,mm in front of the front jaw without contact. In $I_0$, the front jaw overlaps ${\sim}40\%$ of the strip's left width. Fix: seat the strip between the jaws, or shift the jaws ${\sim}19$\,mm toward the camera. \\ \rowgap
      \textbf{Spatial 2:} stand holds the clamp, nothing floats & \pass & The rod rises from the base plate, the boss head mounts on the rod with a horizontal clamp arm, the dish rests on the plate, and no component floats. \\ \rowgap
      \textbf{Spatial 3:} complete bench and room along the turn & \pass & The bench extends past the notebook to the window-wall bench, with a side counter, shelf, and cabinet visible near $90^\circ$; no empty gaps or camera collisions occur. \\ \rowgap
      First view (frame 0) matches the input image & \fail & \textbf{Notebook:} shifted ${\sim}200$ pixels too far left, leaving its right corner inside the frame instead of extending off-frame as in $I_0$. Fix: translate the notebook and pen ${\sim}10$\,cm right. The strip, dish, and lighting match well. \\ \rowgap
      \textbf{Notes} (not failures) & & Beakers are 15--20\% too short; water and base plate are paler than in $I_0$; specular reflections slightly distort the chrome rod; the notebook lacks a center fold. \\
    \end{tabular}
  \end{tcolorbox}
  \begin{tcolorbox}[title={3.\ Spatial re-review of the revised static scene: {\color{ForestGreen}PASS}}]
    \textbf{Request.} The agent reports shifting the clamp jaws to grip the strip and translating the notebook and pen rightward, requesting re-review.\par
    \textbf{Evidence.} 25 tool calls in 128\,s: renders of frame 0, the clamp, dish, stand, and twelve path views; scene listing; interpenetration test.
    \tcblower
    \noindent\begin{tabular}{@{}CJQ@{}}
      \textbf{Overall} & \pass & Both failures are resolved and all three spatial rubric items pass. \\ \rowgap
      \textbf{Spatial 1:} strip held by the clamp, lower end in the water & \pass & Top-down inspection confirms the jaw bars flank the strip, overlapping ${\sim}50\%$ of its width; the lower end rests in the blue water without penetrating the dish walls or floor. \\ \rowgap
      \textbf{Spatial 2:} stand holds the clamp, nothing floats & \pass & The rod rises cleanly from the base plate supporting the dish, the clamp arm extends horizontally to the strip, and all components are supported. \\ \rowgap
      \textbf{Spatial 3:} complete bench and room along the turn & \pass & All twelve sampled views depict a complete bench and room with no empty background, missing edge, or camera collision. \\ \rowgap
      First view (frame 0) matches the input image & \pass & \textbf{Notebook:} repositioned to align closely with $I_0$ (within ${\sim}10$--$30$ pixels at the visible corners). The strip width, dish, rod, beakers, and window match $I_0$. \\ \rowgap
      Scale, support, and light & \pass & All objects rest on supports within 10\,mm with interpenetration below 5\,mm; lighting and colors match $I_0$. \\ \rowgap
      \textbf{Notes} (not failures) & & The rod is ${\sim}1.7{\times}$ thicker than in $I_0$; water nears the dish rim; the notebook remains a single flat block. \\
    \end{tabular}
  \end{tcolorbox}
  \begin{tcolorbox}[title={4.\ Temporal review of the motion: {\color{ForestGreen}PASS}}]
    \textbf{Request.} The agent requests temporal review against the rubric and identifies the shader parameter governing wet-front height.\par
    \textbf{Evidence.} 13 tool calls in 36\,s: wet-front height read at ten frames; renders of first and final path frames; motion track.
    \tcblower
    \noindent\begin{tabular}{@{}CJQ@{}}
      \textbf{Overall} & \pass & Both temporal rubric items pass with no additional defects. \\ \rowgap
      \textbf{Temporal 1:} wet front rises rapidly at first, then decelerates & \pass & The wet front rises 3.4\,cm total (${\sim}0.8$\,cm in the first second, ${\sim}0.25$\,cm in the last), obeying $\sqrt{t}$ wicking kinetics and remaining in the lower half of the strip (clearly higher at 10.3\,s than at frame 0). \\ \rowgap
      \textbf{Temporal 2:} all other objects remain static & \pass & Only the wet-front shader parameter varies over time; motion tracking confirms zero rigid-body displacement and a constant water level. \\
    \end{tabular}
  \end{tcolorbox}
  \vspace{1.5pt}
  \caption{\textbf{Critic rubric and audit reports} for the run in \cref{fig:run_towel}, following the format of \cref{fig:run_critic}.}
  \label{fig:run_towel_critic}
\end{figure*}

%% file: sec/D_results.tex
\section{Additional Results}
\label{app:results}

\subsection{Multi-View Setting}
\label{app:mv}

\begin{figure*}[t]
\centering
\includegraphics[width=\textwidth]{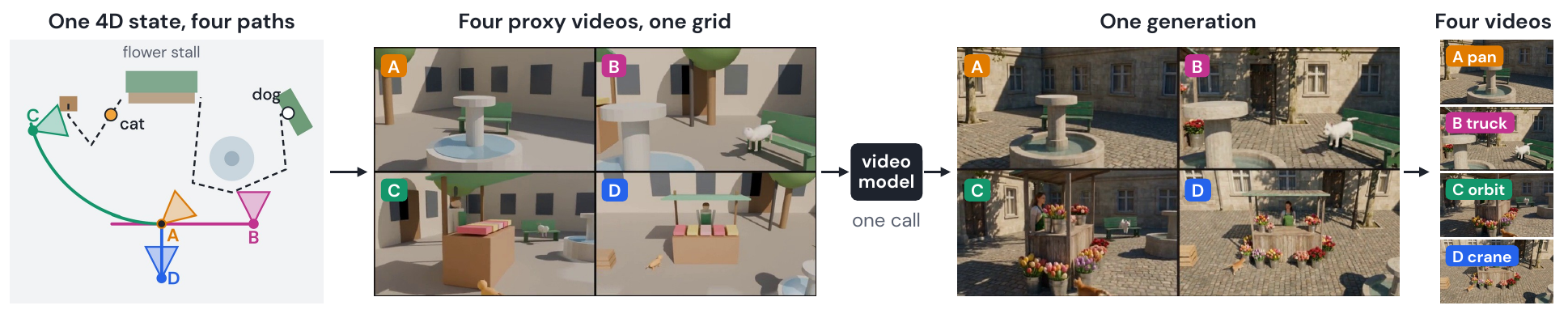}
\vspace{-0.6cm}
\caption{
\textbf{Multi-view rendering.} A single evolved 4D state is filmed along $K{=}4$ synchronized trajectories (left: pan~A, truck~B, orbit~C, crane~D, with camera frustums and the positions of moving objects at 7\,s). Tiling the four proxy videos into a $2{\times}2$ grid enables a single video-model call to synthesize appearance- and timing-consistent views before splitting them back (\benchname's plaza, Seedance~2.5). For an intuitive view of the 4D geometry, the proxy videos shown here render the moving cat and dog as full models; in the actual multi-view editing, each moving object is rendered as a box proxy in its base color (\cref{app:box}).
}
\label{fig:multiview}
\end{figure*}

In the multi-view setting, a single agent session constructs one shared 4D scene state for all $K$ target cameras, accommodating diverse trajectories including full orbits and overhead views (\cref{fig:multiview}). Because every camera observes the same evolving world, an entity leaving one camera's field of view can simultaneously appear in another, enabling direct evaluation of cross-view consistency (\eg, verifying that moving entities occupy identical locations across views during the home hold; Pairs, \cref{sec:benchmark}). Editing all views jointly in a single video-model call (\cref{sec:render}) is critical for maintaining shared appearance and event timing across cameras (\cref{app:joint}). When cameras do not all start from the initial viewpoint $I_0$, as in the robot manipulation episodes, consistent multi-view opening frames are synthesized beforehand (\cref{app:robots}).

\vspace{3pt}\noindent\textbf{\methodname multi-view pipeline.}
\Cref{tab:glomo_mv} evaluates all 40 multi-view \benchname scenes using one agent session per scene. Unlike the single-view runs, these sessions omit the Pi3X and SAM~3 priors (\cref{sec:extension}): both are estimated from $I_0$ alone and constrain only surfaces visible in the first view, whereas much of what the four cameras observe lies beyond it and is built by spatial extension $\mathcal{S}$, which such priors do not cover. Agreement across views instead comes from the shared 4D state. For each scene, \methodname renders four box-proxy videos (\cref{app:box}) at $860{\times}480$ and 16\,fps, and tiles them into a single bordered $1280{\times}720$ $2{\times}2$ grid. Seedance~2.5 edits this grid at 720p over the full 16.3\,s timeline at real-time speed (16\,s at 24\,fps), conditioned on $I_0$ tiled $2{\times}2$ as the shared appearance reference. Whereas single-view editing pairs the proxy with a camera-aware video description tracking one trajectory (\cref{sec:render}), multi-view editing provides the task prompt $c$ directly alongside instructions to preserve the $2{\times}2$ grid layout, camera motions, timing, and a single shared world across all four views. Each scene uses a single video-model generation without retries, after which the edited grid is split back into four 261-frame videos at 16\,fps.

\vspace{3pt}\noindent\textbf{LiveWorld baseline setup.}
LiveWorld~\cite{liveworld} is evaluated independently on each trajectory, generating 160 videos of 260 frames at $832{\times}480$ and 16\,fps (approximately 44 minutes per video on a single H100 GPU). Each scene's inputs are adapted to LiveWorld's interface: $I_0$ is resized and center-cropped to $832{\times}480$ following its standard preprocessing; camera translations are scaled by the center depth of the first view in LiveWorld's STream3R reconstruction (as LiveWorld aligns its reconstruction solely to the initial camera pose); and the task prompt $c$ is partitioned across its four 65-frame generation rounds, supplying each round with the static scene description, the names of the moving objects, and all event sentences whose onset falls within or before that round.

\vspace{3pt}\noindent\textbf{Results by scene type and failure breakdown.}
\Cref{tab:glomo_mv_tiers} breaks down multi-view performance across scene categories. \methodname consistently outperforms LiveWorld across all tiers, while extended scenes---involving crossings, carried objects, and state changes---remain the most challenging for both methods (86\% Overall and 83\% Multiview for \methodname \vs 35\% and 39\% for LiveWorld). On the camera-control check, only 5 of \methodname's 160 videos fail: two due to video-editing drift from the proxy (Rot-abs $10^\circ$ and $32^\circ$, with one crane view opening on an incorrect viewpoint) and three due to exceeding the translation tolerance (Rot-abs 2.5--$5.2^\circ$). By contrast, LiveWorld fails 35 of 160 camera checks, 17 of which occur in extended scenes.

\begin{table}[t]
  \centering
  \caption{
  \textbf{Multi-view \benchname breakdown by scene type.} Overall and Multiview scores (\%) follow \cref{tab:glomo_mv}.
  }
  \label{tab:glomo_mv_tiers}
  \footnotesize
  \setlength{\tabcolsep}{4pt}
  \begin{tabular}{@{}lr|cc|cc@{}}
    \toprule
    & & \multicolumn{2}{c|}{LiveWorld~\cite{liveworld}} & \multicolumn{2}{c}{\methodname} \\
    Scenes & \# & Overall & Multiview & Overall & Multiview \\
    \midrule
    Front-facing & 20 & 45 & 56 & 93 & 88 \\
    All-round    & 8  & 43 & 48 & 95 & 91 \\
    Extended     & 12 & 35 & 39 & 86 & 83 \\
    \midrule
    All          & 40 & 41 & 49 & 92 & 87 \\
    \bottomrule
  \end{tabular}
\end{table}

\subsection{Joint Grid vs. Per-View Editing}
\label{app:joint}

\begin{figure*}[t]
  \centering
  \begin{minipage}[t]{0.329\textwidth}\centering\includegraphics[width=\linewidth]{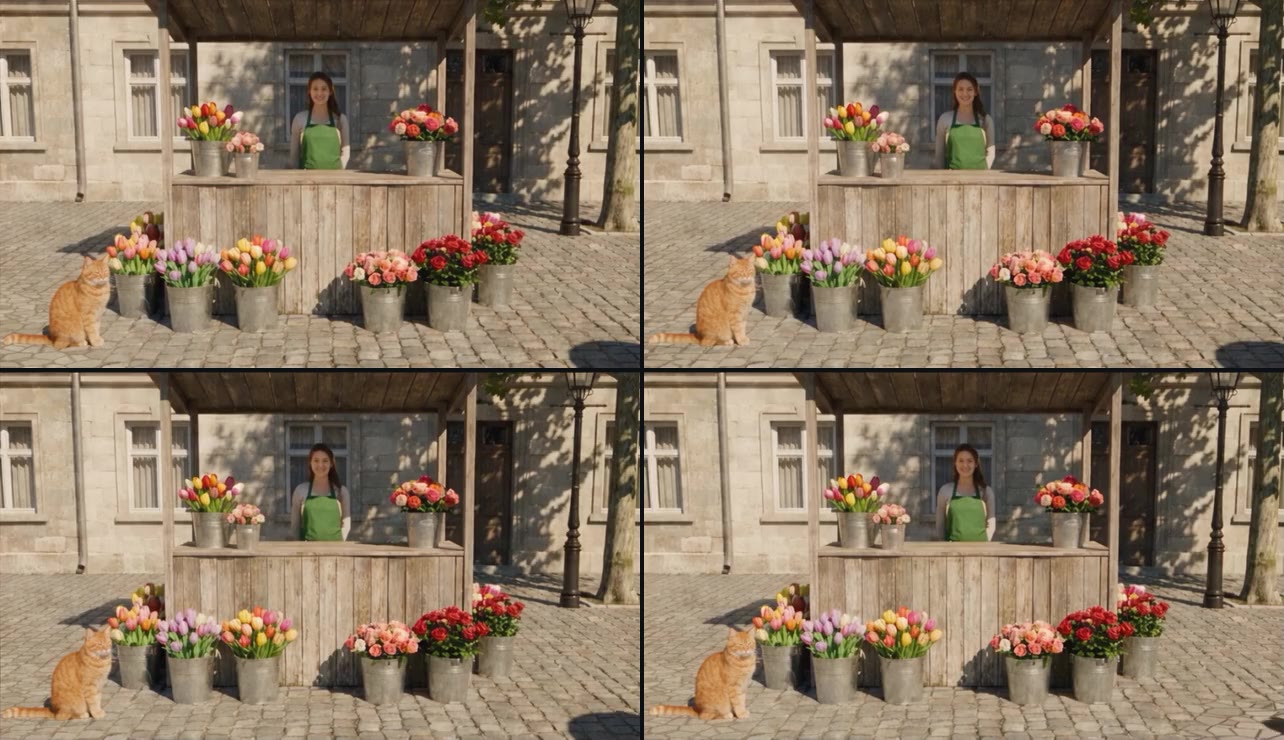}\\[1pt]{\footnotesize Joint grid editing (\methodname)}\end{minipage}\hfill
  \begin{minipage}[t]{0.329\textwidth}\centering\includegraphics[width=\linewidth]{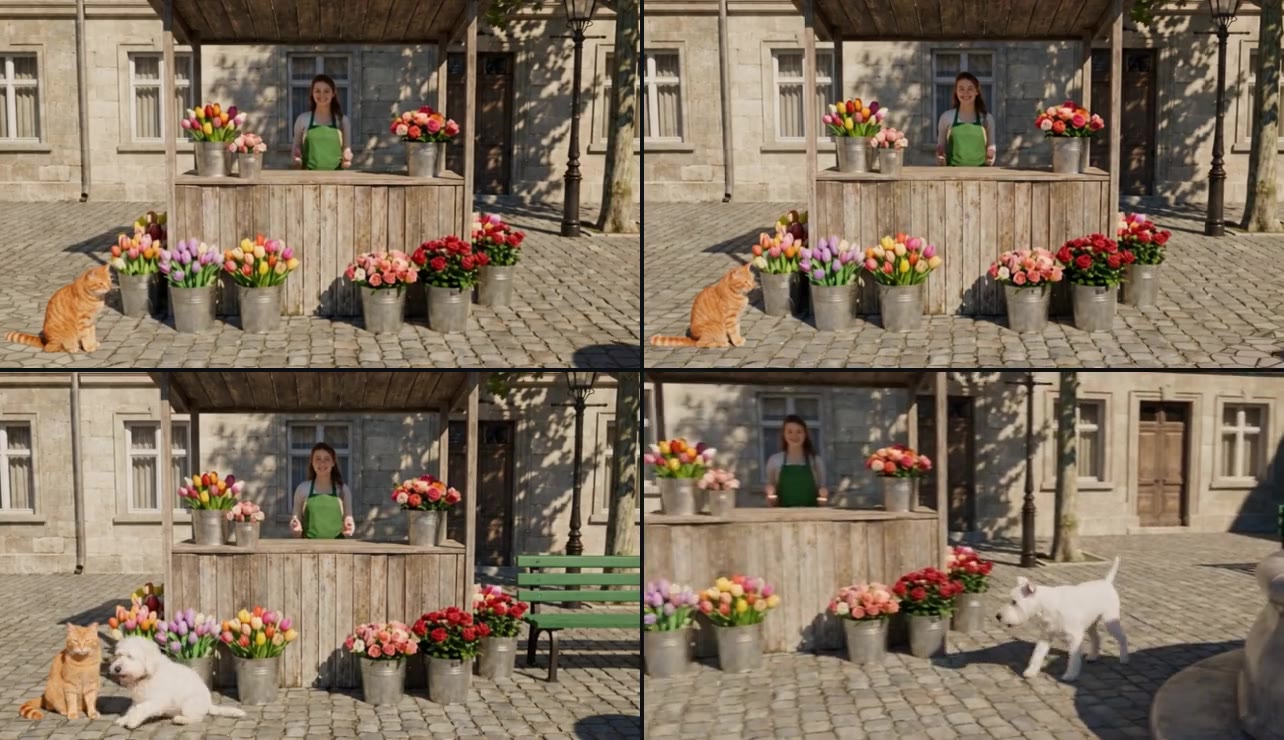}\\[1pt]{\footnotesize Per-view editing}\end{minipage}\hfill
  \begin{minipage}[t]{0.329\textwidth}\centering\includegraphics[width=\linewidth]{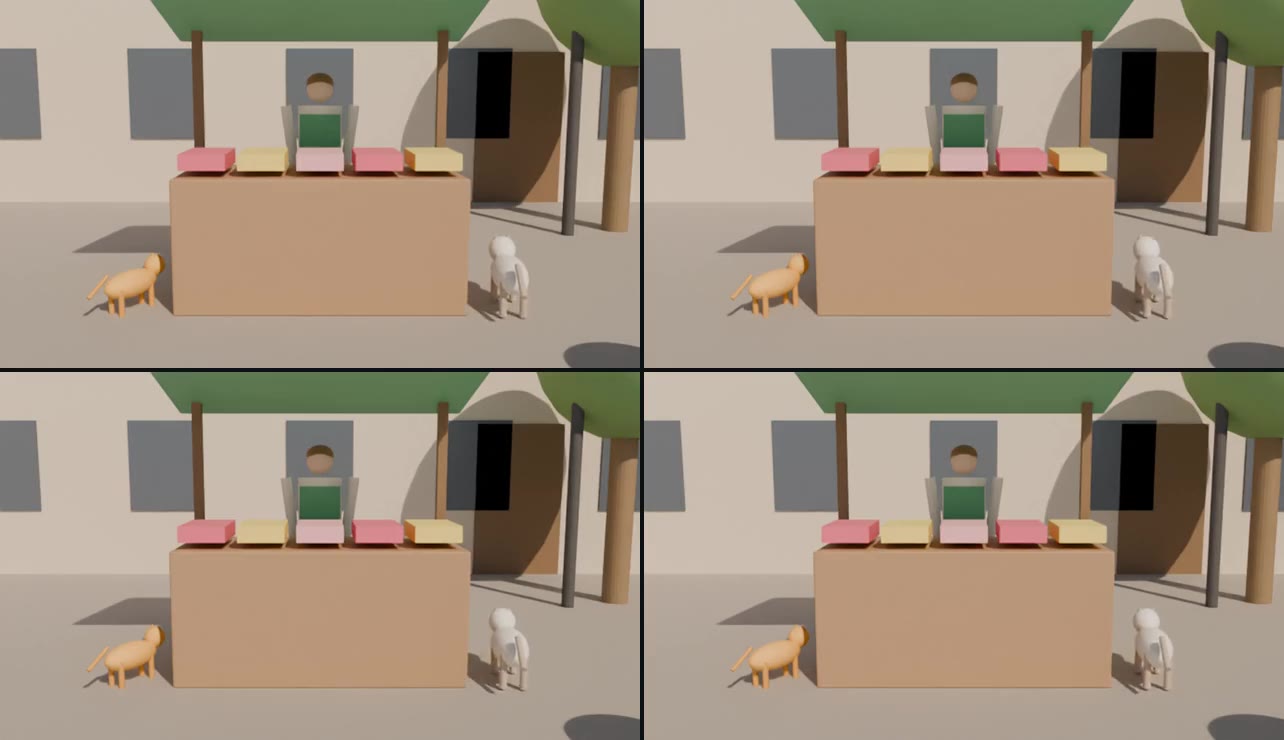}\\[1pt]{\footnotesize Oracle}\end{minipage}
  \vspace{-0.2cm}
  \caption{\textbf{Joint grid \vs per-view editing} on \benchname's plaza at the home hold (frame 207 of 261), where all four cameras return to the initial viewpoint (views A--D from top left). Joint grid editing maintains a single consistent scene across all four views (with the dog still en route to the stall), whereas independent per-view editing from the same proxies diverges across views in object presence, layout (an extra bench in C), and camera alignment (drift in D). Oracle: Blender renders.}
  \label{fig:joint}
\end{figure*}

To isolate the impact of editing all views jointly in a single video-model call, we translate the same four box proxies of the plaza scene (\cref{fig:multiview}) under two regimes: jointly as one $2{\times}2$ grid at 1080p in a single Seedance~2.5 call, and independently one view at a time across four separate 480p calls. To prevent output resolution from confounding the comparison, each view from either regime is standardized to $640{\times}368$ and upsampled identically to $832{\times}480$ before scoring under the protocol of \cref{tab:glomo_mv} (\cref{tab:joint,fig:joint}).

\begin{table*}[t]
  \centering
  \caption{
  \textbf{Joint grid \vs per-view editing} on \benchname's plaza (\cref{fig:joint}), scored as in \cref{tab:glomo_mv} (in \%). Oracle: Blender renders.
  }
  \label{tab:joint}
  \footnotesize
  \setlength{\tabcolsep}{5.5pt}
  \begin{tabular}{@{}l|cccc|cccccc@{}}
    \toprule
    Editing regime & Cam pass & Control & Memory & Overall & Frames & MV-Reg & MV-Corr & MV-Corr-mov & Pairs & Multiview \\
    \midrule
    \textcolor{gray}{Oracle} & \textcolor{gray}{100} & \textcolor{gray}{100} & \textcolor{gray}{100} & \textcolor{gray}{100} & \textcolor{gray}{91} & \textcolor{gray}{100} & \textcolor{gray}{100} & \textcolor{gray}{100} & \textcolor{gray}{100} & \textcolor{gray}{100} \\
    \midrule
    Per-view editing & 75 & \textbf{90} & 92 & \textbf{91} & 58 & 75 & 67 & 53 & 17 & 53 \\
    Joint grid (\methodname) & \textbf{100} & 79 & \textbf{100} & 90 & \textbf{87} & \textbf{100} & \textbf{80} & \textbf{92} & \textbf{61} & \textbf{83} \\
    \bottomrule
  \end{tabular}
\end{table*}

\vspace{3pt}\noindent\textbf{Quantitative comparison.}
Independent per-view editing matches joint grid editing on single-video aggregate quality (Overall 91\% \vs 90\%), yet severely degrades cross-view consistency (\cref{tab:joint,fig:joint}). View D drifts off its target trajectory (Rot-abs $12.1^\circ$), reducing Cam pass and MV-Reg to 75\%, while Frames drops from 87\% to 58\%, Pairs from 61\% to 17\%, and overall Multiview from 83\% to 53\%.

\vspace{3pt}\noindent\textbf{Diagnostic analysis.}
Per-view judge verdicts explain this contrast---including why joint grid editing scores lower on Control (79\% \vs 90\%) despite achieving 100\% Memory and far higher cross-view consistency. Under joint editing, the dog reaches the flower stall slightly after the onset of the final quarter across all four views simultaneously, causing the same Control check to fail coherently while preserving a single consistent scene (\cref{fig:joint}, left). Under independent per-view editing, each view diverges in a different way (\cref{fig:joint}, middle): view A passes all checks; view D passes all evaluated video-level checks despite camera drift that sets its camera-gated multi-view scores to zero (\cref{app:bench}); view B's dog never arrives; and view C's dog teleports and duplicates while an extra bench is hallucinated. Thus, although the explicit 4D state aligns geometry and event timing across proxies, video editing retains stochastic freedom to deviate from its proxy; joint grid editing couples these synthesis choices across all cameras into one coherent world, whereas independent per-view calls allow each view to diverge arbitrarily.

\subsection{Box Proxy}
\label{app:box}

\vspace{3pt}\noindent\textbf{Motivation.}
Seedance~2.5 supports both \emph{edit mode}, which translates an input video directly, and \emph{reference mode}, which synthesizes a new video using the proxy as a motion reference. Although reference mode performs well in single-view generation, it introduces noticeable camera drift on the multi-view $2{\times}2$ grid; \methodname therefore adopts edit mode by default. However, edit mode strongly preserves the silhouette and frame-by-frame kinematics of its input video. When the coding agent constructs animals or humans from rigid articulated primitives (\eg, a torso with stiff limbs swinging from the hip), edit mode renders photorealistic surface textures while directly inheriting the proxy's toy-like proportions and stiff limb trajectories.

Prompt engineering alone cannot break this geometric coupling. Across nine prompt formulations tested on the plaza scene---ranging from labeling the procedural figures as placeholders to be replaced by natural animals, to specifying desired gaits or removing fidelity constraints---the edited output consistently retains the proxy's rigid limb motion. Conversely, manually re-animating legs with articulated knees and planted paws transfers faithfully into the generated video. Edit mode thus inherits local articulation directly from the proxy geometry rather than from text.

\vspace{3pt}\noindent\textbf{Box proxy construction.}
To decouple global trajectory control from low-level limb kinematics, the box proxy replaces each moving entity with a single solid bounding box, delegating fine-grained anatomy and natural locomotion to the video model. We identify moving entities as root (parentless) scene objects whose origin translates by more than $0.5\,\text{m}$ over the sequence. At each frame, the box spans, along each local coordinate axis, the 2nd to 98th volume-weighted percentiles of the corners of the entity's constituent part bounding boxes---preventing thin extremities such as tails from inflating the box---and is temporally smoothed with a 7-frame window. Each box is shaded with the mean base color of the entity's parts. This representation preserves global path, heading, elevation changes (\eg, jumps), and coarse posture while discarding stiff local limb motion.

\vspace{3pt}\noindent\textbf{Prompting and scope.}
The edit prompt maps each colored box to its semantic entity (\eg, ``the orange box is the cat and the white box is the dog of the text below'') and instructs the model to instantiate a photorealistic subject of comparable spatial extent with natural locomotion and no residual box artifacts. Rendering with box proxies incurs the same generation cost as full-rig proxies. We apply box proxies to scenes governed by globally moving entities (\benchname); for physical-evolution tasks (STEVO-Bench), we retain full proxy geometry because continuous shape deformation itself constitutes the target dynamics.

\subsection{Proxy Granularity}
\label{app:granularity}

\begin{figure*}[t]
  \centering
  \footnotesize
  \def\gimg#1{\includegraphics[width=0.155\textwidth]{figure/granularity/#1.jpg}}
  \def\glab#1{\rotatebox{90}{\makebox[0.11625\textwidth][c]{#1}}}
  \setlength{\tabcolsep}{0.5pt}
  \begin{tabular}{@{}c@{\hspace{3pt}}cc@{\hspace{5pt}}cc@{\hspace{5pt}}cc@{}}
    & \multicolumn{2}{c@{\hspace{5pt}}}{Plaza cat} & \multicolumn{2}{c@{\hspace{5pt}}}{Market vendor} & \multicolumn{2}{c}{Lobby dachshund} \\
    & Proxy & Video & Proxy & Video & Proxy & Video \\
    \glab{None}       & \includegraphics[width=0.155\textwidth]{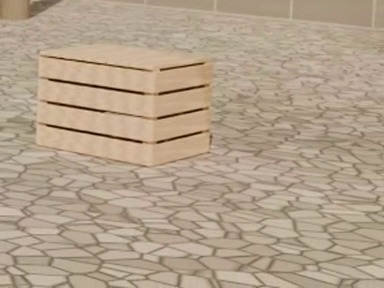}  & \includegraphics[width=0.155\textwidth]{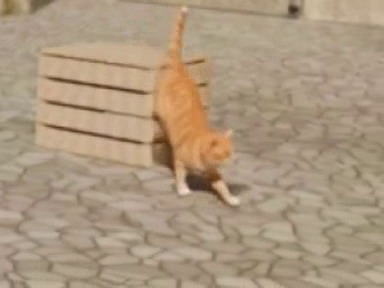}  & \includegraphics[width=0.155\textwidth]{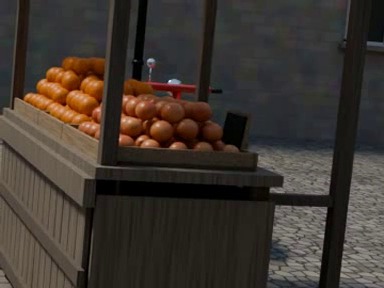}  & \includegraphics[width=0.155\textwidth]{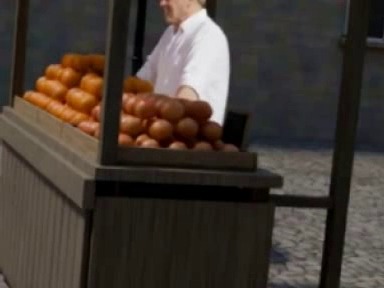}  & \includegraphics[width=0.155\textwidth]{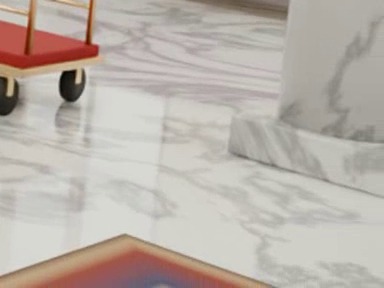}  & \includegraphics[width=0.155\textwidth]{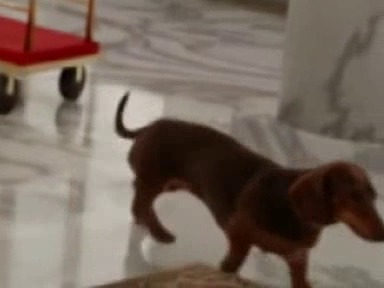} \\
    \glab{Box}        & \includegraphics[width=0.155\textwidth]{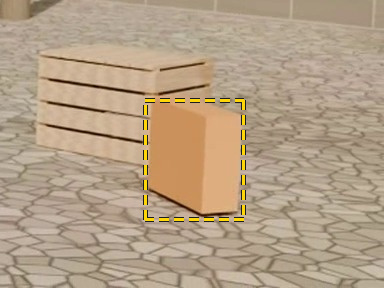}   & \includegraphics[width=0.155\textwidth]{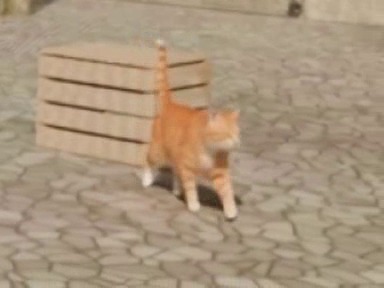}   & \includegraphics[width=0.155\textwidth]{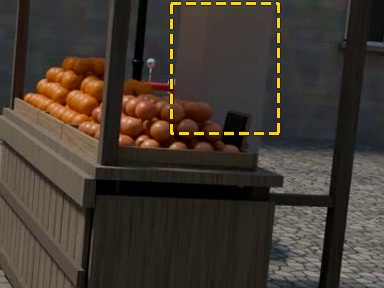}   & \includegraphics[width=0.155\textwidth]{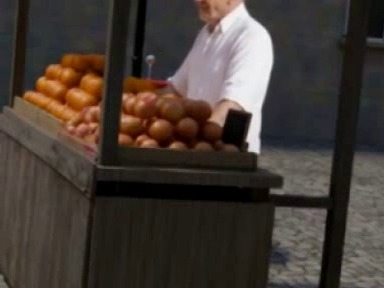}   & \includegraphics[width=0.155\textwidth]{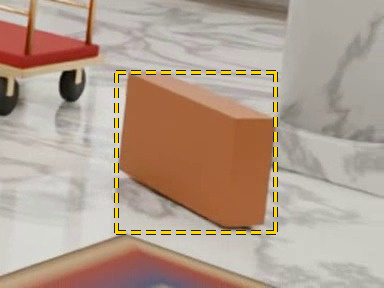}   & \includegraphics[width=0.155\textwidth]{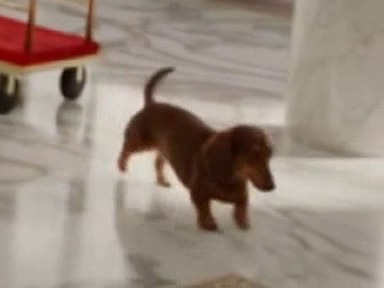} \\
    \glab{Part boxes} & \includegraphics[width=0.155\textwidth]{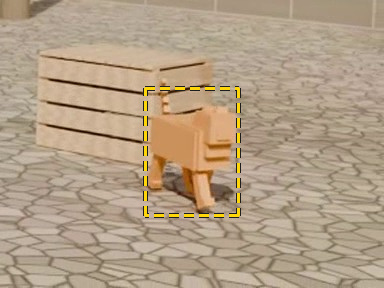} & \includegraphics[width=0.155\textwidth]{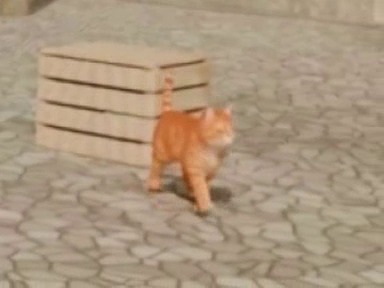} & \includegraphics[width=0.155\textwidth]{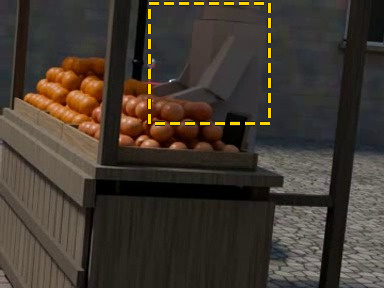} & \includegraphics[width=0.155\textwidth]{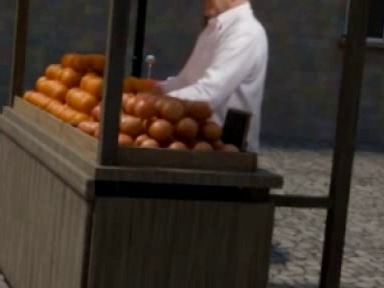} & \includegraphics[width=0.155\textwidth]{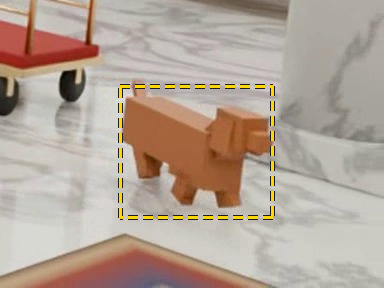} & \includegraphics[width=0.155\textwidth]{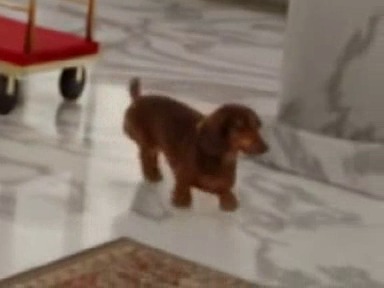} \\
    \glab{Full rig}   & \includegraphics[width=0.155\textwidth]{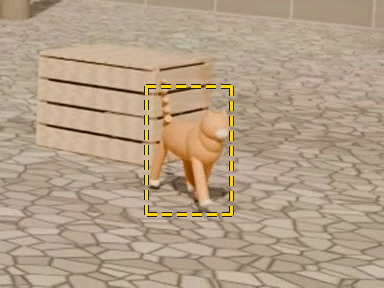}   & \includegraphics[width=0.155\textwidth]{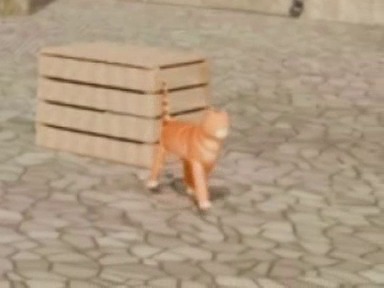}   & \includegraphics[width=0.155\textwidth]{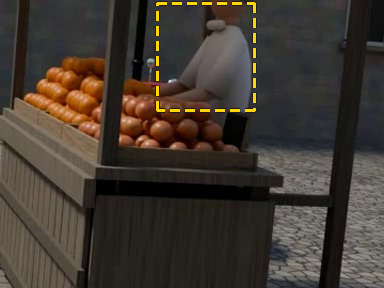}   & \includegraphics[width=0.155\textwidth]{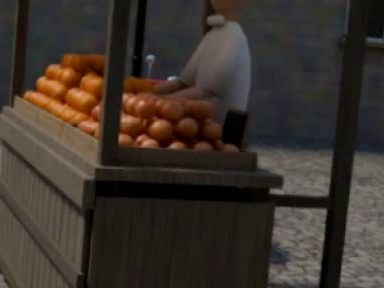}   & \includegraphics[width=0.155\textwidth]{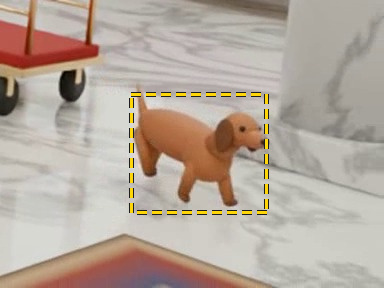}   & \includegraphics[width=0.155\textwidth]{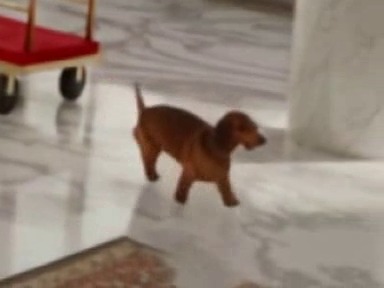} \\
  \end{tabular}
  \caption{\textbf{Qualitative comparison of proxy granularities.} Middle frames from close-up clips of three moving entities (plaza cat, market vendor, and lobby dachshund), showing each input proxy (left) and its Seedance~2.5 edited video (right); dashed outlines highlight the moving entity in the proxy. \emph{None} omits the entity from the proxy, causing the video model to synthesize it solely from text, often with inaccurate placement or scale. \emph{Box} represents each entity as a single mean-colored box (pale gray behind the stall for the vendor). Both \emph{Box} and \emph{Part boxes} yield photorealistic subjects, whereas \emph{Full rig} retains the toy-like and mannequin-like appearance of the procedural meshes.}
  \label{fig:granularity}
\end{figure*}

To determine the optimal level of geometric detail for moving entities in the proxy, we compare four granularities across four front-facing multi-view \benchname scenes---plaza, hotel lobby, harbor, and fruit market (\cref{fig:granularity,tab:granularity}). Overall, representing each moving entity as a single bounding box achieves the best balance between photorealism and spatial-temporal control.

For each scene, all four variants are rendered from the same agent session (an earlier run than \cref{tab:glomo_mv}) so trajectories, timings, headings, and scales remain identical while only the moving-object representation varies:
(i)~\emph{None} omits moving entities from the proxy, relying solely on text;
(ii)~\emph{Box} applies the single-box proxy (\cref{app:box});
(iii)~\emph{Part boxes} replaces each modeled part ($\ge 3.5\,\text{cm}$) with a mean-colored box driven by its keyframes, preserving articulated kinematics without surface geometry (adapting the box prompt to ``figures built of plain colored boxes''); and
(iv)~\emph{Full rig} renders the agent's unmodified procedural geometry and animation under \methodname's standard edit prompt.
Each variant is evaluated via a single 720p Seedance~2.5 generation over the $2{\times}2$ multi-view grid without retries.

\vspace{3pt}\noindent\textbf{Close-up clip extraction.}
Because moving subjects span only 21--137 pixels in height (median 69) in full-frame videos, we extract standardized $4\,\text{s}$ close-up clips ($384{\times}288$, temporally smoothed $2.2{\times}$ bounding-box crops). For each entity--camera pair, we project its bounding box (\cref{app:box}) and measure ray-cast visibility per frame, selecting the $4\,\text{s}$ window maximizing a weighted count of moving and visible frames (requiring $\ge 2\,\text{s}$ of visibility). Across the 8 benchmark moving objects plus the market vendor (treated as a moving entity in this session's proxy), this yields 33 clips (excluding three insufficiently visible pairs), 14 of which contain at least $1.5\,\text{s}$ of motion. Identical spatial--temporal windows are cropped across all four variants to isolate synthesis differences.

\vspace{3pt}\noindent\textbf{Pairwise realism evaluation.}
Because absolute 1--5 VLM ratings collapsed near 2 across all variants in pilot tests, we adopt blind pairwise evaluation. For each clip, a VLM judge views two variants side by side (sampled at $8\,\text{fps}$) with the scene's opening prompt sentence and target entity name, rating visibility, appearance realism, locomotion realism, and overall realism (allowing ties). Across all six pairwise combinations with four position-balanced votes per pair (792 votes total), a variant's \emph{win rate} is the fraction of comparisons won (ties $= 0.5$; 95\% CIs via 2{,}000 clip-level bootstrap resamples). If the subject appears in only one video, that video wins; we also report \emph{Both vis.} (over the 607 mutually visible votes) and \emph{Visible}. A separate single-clip classification check isolates residual box and block artifacts.

\vspace{3pt}\noindent\textbf{Automatic metrics.}
We compute three automatic metrics on the same close-up clips. \emph{Limb-motion copy} measures how closely an edited video reproduces the full rig's articulated kinematics: inside each entity's bounding box ($96{\times}72$), we compute dense optical flow~\cite{farneback2003two}, subtract median flow to remove camera and global translation, and correlate the residual flow frame-by-frame with the full-rig proxy across the 14 moving clips. \emph{CLIP real} is the zero-shot CLIP ViT-L/14~\cite{Radford2021LearningTV} probability of ``a photo of a real $\langle$moving object$\rangle$'' against four synthetic distractors (toy 3D render, cartoon, plain colored box, and colored-block figure), averaged over 16 frames per clip. We also report VBench~\cite{vbench} \emph{aesthetic} (LAION~\cite{Schuhmann2022LAION5BAO}) and \emph{imaging} (MUSIQ~\cite{ke2021musiq}) quality on the same frames.

\vspace{3pt}\noindent\textbf{Realism and the over-/under-constraint trade-off.}
As reported in \cref{tab:granularity}, \emph{Box} leads decisively in pairwise realism (77\% overall win rate \vs 56\% for \emph{Part boxes}, 38\% for \emph{Full rig}, and 29\% for \emph{None}), holding across appearance, locomotion, and both moving (75\% \vs 40\% over \emph{Full rig}) and stationary clips (79\% \vs 36\%). Head-to-head, \emph{Box} defeats \emph{Part boxes} in 71\%, \emph{Full rig} in 79\%, and \emph{None} in 82\% of votes. \emph{CLIP real} mirrors this ordering (38\% for \emph{Box} \vs 17--26\% for the alternatives and 1--5\% for unedited proxies), whereas VBench shows negligible variation across variants (and even rates unedited proxies higher on imaging quality, 0.50--0.51), confirming that generic frame-quality metrics miss subject realism.

\begin{table*}[t]
  \centering
  \caption{\textbf{Ablation of proxy granularity} on four front-facing multi-view scenes (\cref{app:mv}; one Seedance~2.5 generation per scene and level). All values are in \% except Copy (correlation) and VBench (Aesth., Imag.). \emph{Realism} aggregates 792 blind pairwise VLM comparisons across 33 close-up clips: overall win rate (Won, with 95\% clip-level bootstrap CI), appearance (Look), locomotion (Motion), mutually visible win rate (Both vis.), and visibility (Visible). \emph{Automatic} reports residual optical-flow correlation with the full-rig proxy over 14 moving clips (Copy), zero-shot CLIP realism (CLIP real), and VBench aesthetic and imaging quality. \emph{\benchname} follows \cref{tab:glomo_mv} scored by Gemini~3.1 Pro (all variants pass all 16 camera checks).}
  \label{tab:granularity}
  \footnotesize
  \setlength{\tabcolsep}{2.4pt}
  \begin{adjustbox}{max width=\textwidth}
  \begin{tabular}{@{}l|ccccc|cccc|cccccc@{}}
    \toprule
    & \multicolumn{5}{c|}{Realism (pairwise judge)} & \multicolumn{4}{c|}{Automatic} & \multicolumn{6}{c}{\benchname} \\
    Proxy & Won & Look & Motion & Both vis. & Visible & Copy & CLIP real & Aesth. & Imag. & Control & Memory & Overall & Frames & Pairs & Multiview \\
    \midrule
    None       & 29\,{\scriptsize[19,\,41]} & 30 & 29 & 54 & 54 & 0.17 & 17 & 0.37 & 0.34 & 58 & 65 & 62 & 61 & 37 & 75 \\
    Box        & \textbf{77}\,{\scriptsize[70,\,84]} & \textbf{76} & \textbf{75} & \textbf{73} & 100 & 0.21 & \textbf{38} & 0.43 & 0.33 & 74 & 72 & 73 & \textbf{78} & 63 & 84 \\
    Part boxes & 56\,{\scriptsize[49,\,63]} & 57 & 55 & 48 & 100 & 0.33 & 26 & 0.43 & 0.33 & \textbf{81} & \textbf{77} & \textbf{79} & 77 & 61 & 84 \\
    Full rig   & 38\,{\scriptsize[27,\,48]} & 37 & 41 & 26 & 99 & 0.37 & 17 & 0.43 & 0.33 & 79 & \textbf{77} & 78 & 77 & \textbf{67} & \textbf{86} \\
    \bottomrule
  \end{tabular}
  \end{adjustbox}
\end{table*}

These results reflect a clear trade-off between geometric over-constraint and under-constraint. At the over-constrained end, Seedance~2.5 closely copies fine-grained details present in the proxy: \emph{Limb-motion copy} reaches 0.37 for \emph{Full rig} and 0.33 for \emph{Part boxes} (which still carry articulated limb keyframes), compared to 0.21 for \emph{Box} and 0.17 for \emph{None}, where the video model synthesizes natural gaits. Qualitatively (\cref{fig:granularity}), \emph{Full rig} preserves the toy-like appearance of the animals and the mannequin-like vendor (which loses every pairwise comparison), while \emph{Part boxes} falls in between and leaves visible block artifacts in 11\% of single-clip checks (versus 2\% for \emph{Box}). At the under-constrained end, omitting the proxy (\emph{None}) allows Seedance~2.5 to generate realistic subjects when they do appear---\emph{None} wins 54\% of mutually visible comparisons (\emph{Both vis.}), behind \emph{Box} (73\%) but ahead of \emph{Part boxes} (48\%) and \emph{Full rig} (26\%). Without spatial anchoring, however, the target entity is visible in only 54\% of votes, frequently deviates from its planned trajectory, and is omitted altogether for smaller subjects such as the gull and crow.

\vspace{3pt}\noindent\textbf{Control and multi-view fidelity.}
On \benchname metrics (\cref{tab:granularity}, right), omitting the proxy (\emph{None}) markedly degrades control and cross-view agreement (Control 58\%, Overall 62\%, Pairs 37\%, Multiview 75\%). Providing a single-box proxy restores spatial-temporal anchoring, achieving the highest per-frame score (Frames 78\%) and approaching \emph{Full rig} on multi-view consistency (Multiview 84\% \vs 86\%). The 5-point gap in Overall between \emph{Box} (73\%) and \emph{Full rig} (78\%) arises primarily from the harbor scene, where only a gray box and a white box distinguish the cat from the gull; \emph{Part boxes} retains distinct silhouettes to disambiguate them (Overall 79\%), but at a substantial cost in realism (56\% \vs 77\% win rate). \emph{Box} thus provides the strongest overall trade-off.

\vspace{3pt}\noindent\textbf{Limitations of the study.}
Three methodological caveats apply to this ablation: each scene--granularity pair is evaluated with a single generation without retries; realism is scored by a single VLM judge whose correlation with human judgments has not been calibrated; and although prompt variations did not alter copied limb kinematics (\cref{app:box}), surface appearance may still exhibit sensitivity to prompt wording.

\subsection{Ablation Scenes}
\label{app:subset}

The ablations of \cref{sec:exp_ablations} use the 25 STEVO-Bench tasks and 25 single-view \benchname scenes listed in \cref{tab:ablation_scenes}.

\begin{table}[t]
  \centering
  \caption{\textbf{Ablation scenes.} Task identifiers for the 25 STEVO-Bench tasks and 25 single-view \benchname scenes used in \cref{sec:exp_ablations}.}
  \label{tab:ablation_scenes}
  \footnotesize
  \setlength{\tabcolsep}{4pt}
  \begin{adjustbox}{max width=\columnwidth}
  \begin{tabular}{@{}>{\ttfamily}l>{\ttfamily}l@{}}
    \toprule
    \multicolumn{1}{@{}l}{STEVO-Bench} & \multicolumn{1}{l@{}}{\benchname} \\
    \midrule
    ballistic pendulum & atrium vacbot cat \\
    block on ramp & aviary parrot \\
    butter melt & bakery corgi \\
    can condensation & bench halforbit tortoise sparrow \\
    deflating air mattress & corridor trav cat robot \\
    domino falling & courtyard360 cat pigeon \\
    droplet spread & farm hen goat \\
    dry paper on water & flower cat \\
    falling glass & garden360 tortoise sparrow \\
    hourglass accumulation & gardenline rabbit hen \\
    hydraulic press can crush & greenhouse tortoise \\
    paper airplane & harbor seagull \\
    paper towel wicking & kiosk orbit monkey parrot \\
    parachute drop & lobby robot \\
    popcorn in pan & market360 dog crow \\
    rocket launch & nursery piglet \\
    sandcastle wave impact & pier otter gull \\
    seesaw balance & plaza cat dog \\
    skiing & pond duck \\
    spray foam & skatepark bulldog \\
    sprint start gun & station beagle crow \\
    syrup fill & tour bandstand duck rabbit \\
    toytrain & tour garage toycar crow \\
    upipe equilibrium & zoo360 goat peacock rabbit \\
    yoyo drop & zoo goat \\
    \bottomrule
  \end{tabular}
  \end{adjustbox}
\end{table}

%% file: sec/F_robots.tex
\section{Robot Episodes}
\label{app:robots}

\begin{figure*}[t]
  \centering
  \setlength{\tabcolsep}{1.5pt}
  \begin{tabular}{@{}ccc@{}}
    \includegraphics[width=0.329\textwidth]{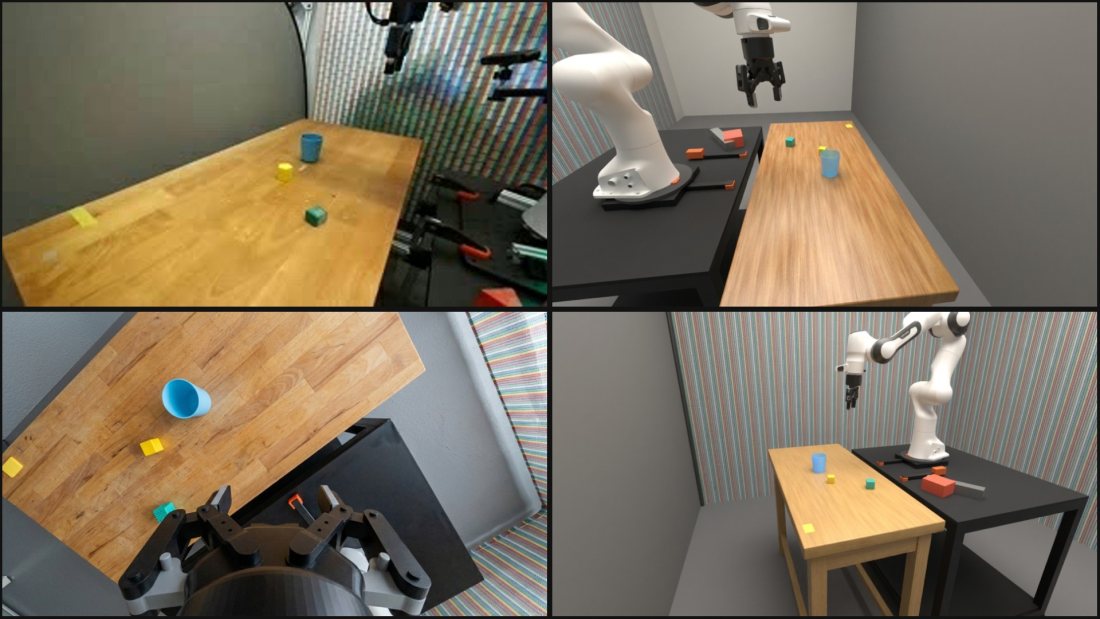} &
    \includegraphics[width=0.329\textwidth]{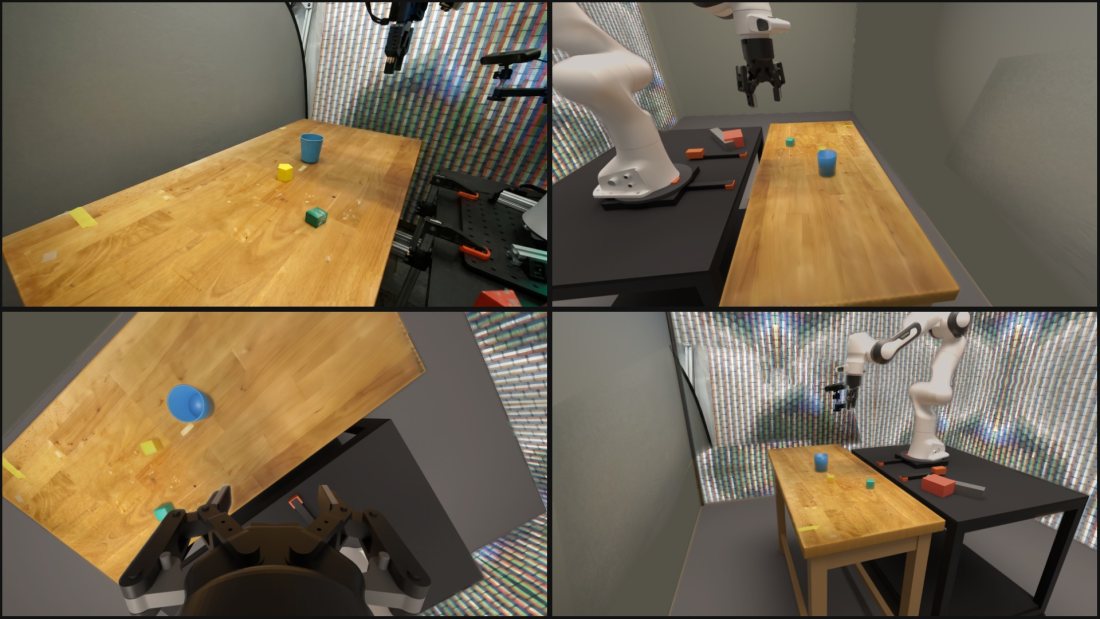} &
    \includegraphics[width=0.329\textwidth]{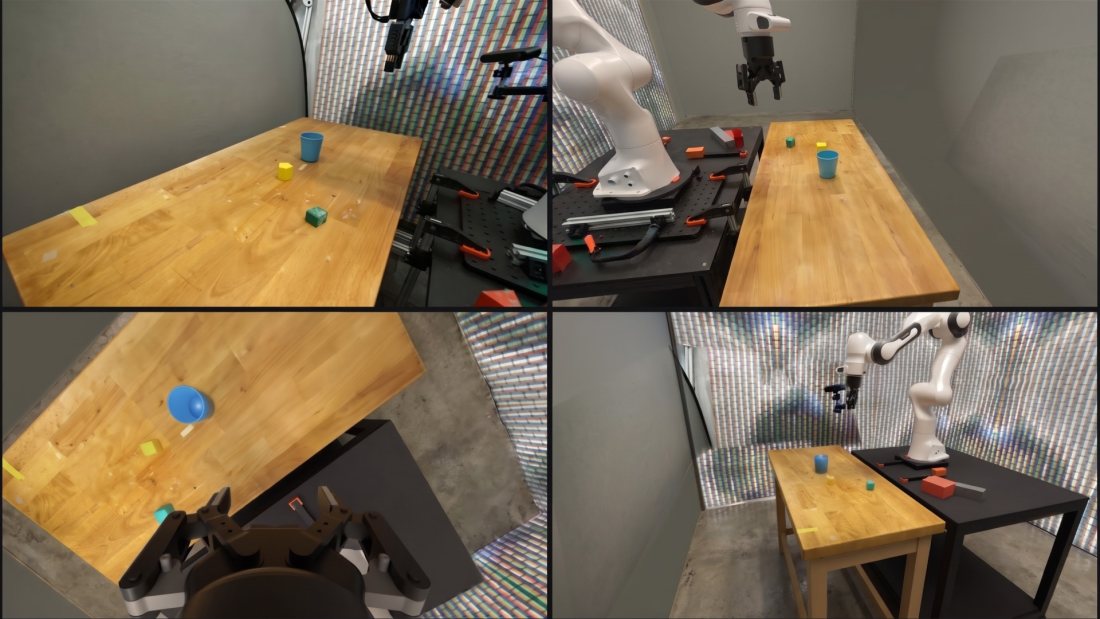} \\
    \includegraphics[width=0.329\textwidth]{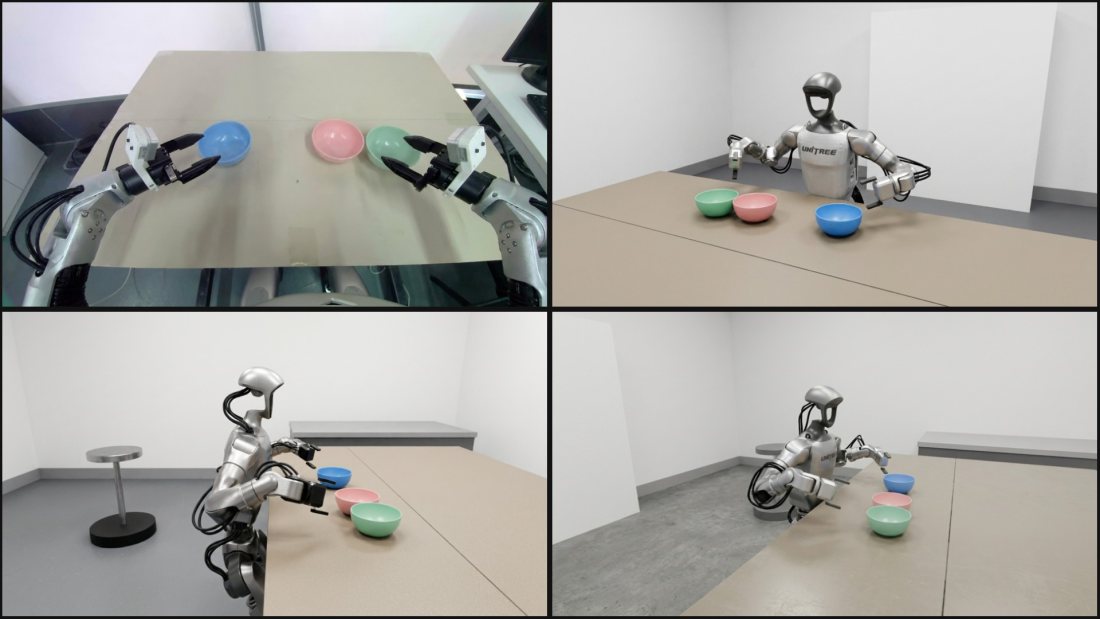} &
    \includegraphics[width=0.329\textwidth]{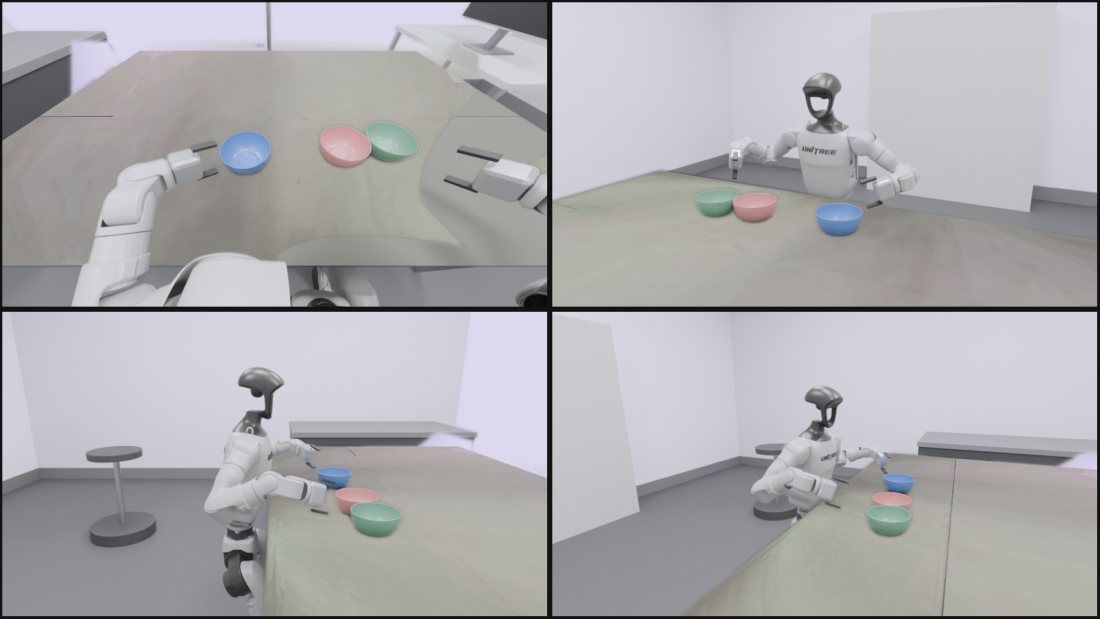} &
    \includegraphics[width=0.329\textwidth]{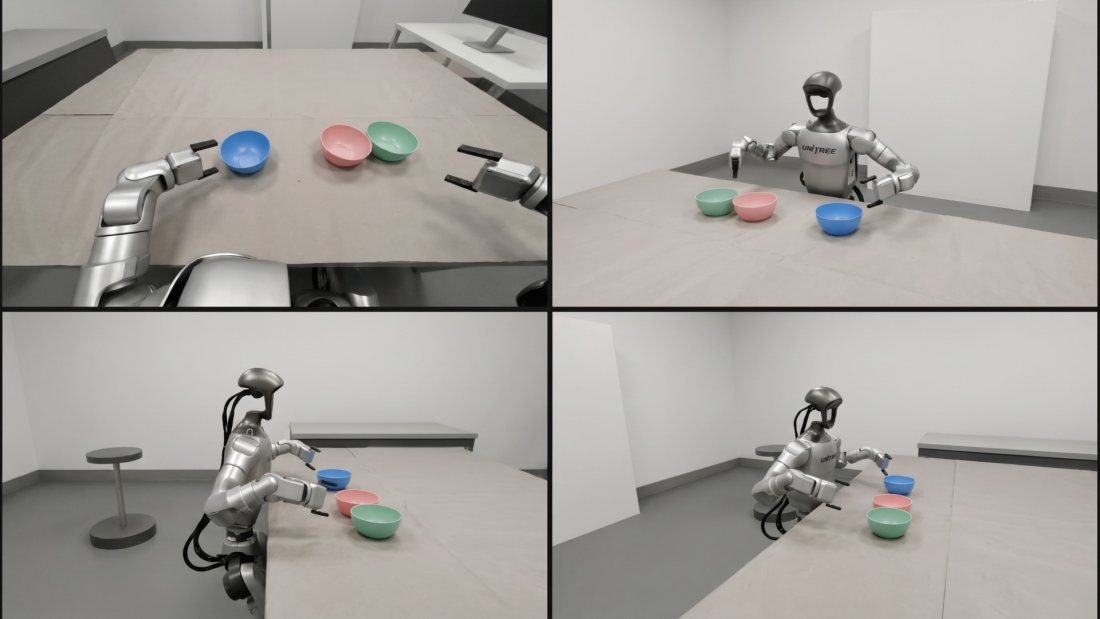} \\
    \small (a) Per-view image editing & \small (b) $I_0$ projected through the scene & \small (c) Joint grid refinement \\
  \end{tabular}
  \caption{\textbf{Consistent first-frame grid synthesis} for two robot episodes: DROID's cube-into-cup (top; top-left view is $I_0$) and Unitree G1 stacking three bowls (bottom; $I_0$ is from the robot's head camera, near the top-left view). (a)~Stylizing each view's render independently with an image model yields inconsistent tables, walls, and lighting. (b)~Visibility-aware projection of $I_0$'s clean plate (dynamic elements removed via inpainting) onto the 3D scene with rectified planar texture extrapolation and color matching for remaining rendered regions. (c)~Jointly refining the entire $2{\times}2$ grid in a single image-model refinement pass produces the final multi-view first frame.}
  \label{fig:robot_first_frame}
\end{figure*}

As a proof-of-concept demonstration toward multi-view data augmentation for robot learning (\cref{sec:related,sec:conclusion}), \methodname can re-film recorded real-world manipulation episodes from multiple synchronized viewpoints. We demonstrate this prototype on five episodes: three from DROID~\cite{khazatsky24droid:} (a Franka Panda with a Robotiq 2F-85 gripper placing a cube into a cup, a marker into a cup, and a lid onto a pot) and two from Unitree G1 datasets~\cite{unitree25datasets} (stacking three bowls with two-finger grippers and pouring from a bottle into a glass with Dex3 hands). Each episode's initial frame serves as $I_0$, from which $\mathcal{B}$ and $\mathcal{S}$ construct the static scene program as usual, while the robot is instantiated from its MuJoCo Menagerie model~\cite{zakka22menagerie}. Four cameras film the scene---the robot's wrist or head camera, two static side cameras, and an orbiting camera---synthesized jointly as a $2{\times}2$ grid (\cref{app:mv}). Relative to standard \methodname, this setting relies on known robot CAD models (MuJoCo Menagerie) and externally recorded joint trajectories, and requires two task-specific adaptations: physically grounded replay with local scene alignment, and consistent first-frame synthesis across cameras that do not share $I_0$ at $t{=}0$.

\vspace{3pt}\noindent\textbf{Physics-based replay and scene alignment.}
Because the robot trajectory is given, $\mathcal{T}$ replays the recorded joint motion in MuJoCo~\cite{todorov12mujoco:} and delegates object motion to contact physics. Arm joints are set kinematically at every step so contacts cannot perturb the recording, while fingers are simulated under force limits (via the 2F-85 linkage actuator or joint servos on the G1 hands) so they halt on contact and apply grip force. Each manipulated object is modeled as a free rigid body decomposed into convex pieces (one per mesh, or per 1\,cm voxel cell for hollow containers like cups) that moves strictly via contact and friction. Where friction alone cannot sustain a grasp, the object is kinematically attached to the gripper from initial contact until recorded release, with release and subsequent motion still simulated. We use this attachment fallback for DROID grasps, where the simulated 2F-85 fingers exhibit unstable contact behavior (either pulling the object into the palm under full grip force or twisting it upon minor rim contact).

\begin{table}[t]
  \centering
  \caption{\textbf{Robot--object interpenetration} across five robot episodes, measured on rendered meshes at every frame. \emph{Keyframed} and \emph{Simulated} report the number of frames with $>1$\,mm robot--object penetration (with maximum penetration depth in mm) for keyframed grasp-to-release transport \vs MuJoCo contact simulation. \emph{Fitted} lists the object translation offset found by scene-alignment search.}
  \label{tab:robot_contacts}
  \footnotesize
  \setlength{\tabcolsep}{2.6pt}
  \begin{adjustbox}{max width=\columnwidth}
  \begin{tabular}{@{}llrccl@{}}
    \toprule
    Episode & Robot & Frames & Keyframed & Simulated & Fitted \\
    \midrule
    Cube into a cup   & Franka, 2F-85 & 159 & 3 (2.8)    & 0 (0.1) & cup 1.1\,cm \\
    Marker into a cup & Franka, 2F-85 & 201 & 10 (3.5)   & 0 (0.3) & cup 3.5\,cm \\
    Lid on a pot      & Franka, 2F-85 & 315 & 0          & 0 (0.1) & -- \\
    Three bowls       & G1, grippers  & 304 & 153 (6.1)   & 0 (0.3) & bowls 2.2, 3.6\,cm \\
    Pouring           & G1, Dex3      & 231 & 205 (11.7) & 0 (0.1) & bottle 2.2\,cm \\
    \bottomrule
  \end{tabular}
  \end{adjustbox}
\end{table}

To reconcile the reconstructed 3D scene with the real workspace in which each episode was recorded, a local position search translates the target object or container by 1.1--3.6\,cm so fingers clear container rims and placements succeed; the marker-into-cup episode additionally requires a $90^\circ$ gripper flange rotation matching the source video. As shown in \cref{tab:robot_contacts}, replacing keyframed object transport with contact simulation reduces maximum robot--object interpenetration from up to 11.7\,mm (across up to 205 frames) to at most 0.3\,mm (zero frames exceeding 1\,mm), and keeps the lid resting flush on the pot rim rather than sinking 4\,mm into it.

\vspace{3pt}\noindent\textbf{Consistent multi-view first-frame synthesis.}
Unlike \benchname's multi-view setting where all cameras start at $I_0$, here only one camera aligns with $I_0$. Because the video model preserves each view's opening appearance throughout the clip, stylizing each view's render independently with an image model~\cite{deepmind25gemini3proimage} yields inconsistent tables, walls, and lighting (\cref{fig:robot_first_frame}a). We therefore transfer $I_0$ into every view through the 3D scene program in three steps. First, the image model sharpens $I_0$ and removes dynamic elements via inpainting (robot hands, manipulated objects, and their shadows) to produce a \emph{clean plate}. Second, visibility-aware ray casting projects the clean plate onto every camera view, transferring pixels visible from $I_0$ (covering 10--49\% of each novel view); for planar surfaces observed in $I_0$ (\eg, tabletop, wall, or floor), rectified textures are extrapolated across unobserved regions while discarding off-surface outlier texels introduced by boundary projection errors (\eg, floor pixels projected past a table edge), raising coverage to 29--89\%. Remaining rendered surfaces are color-matched to $I_0$ (\cref{fig:robot_first_frame}b). Third, a single image-model pass over the entire $2{\times}2$ grid refines all four views jointly with shared materials and lighting; among four samples, we select one preserving rendered edge alignment and task-object colors (\cref{fig:robot_first_frame}c).

On the cube-into-cup episode, passing the rendered grid alone to the image model preserves layout but loses $I_0$'s appearance (yielding a spatial texture correlation of only 0.10 at matching 3D points); supplying $I_0$ as an additional input still causes the model to copy $I_0$'s viewpoint onto other views in 1 of 3 runs. By contrast, projecting $I_0$ through the 3D scene raises texture correlation to 0.70 (0.45 after joint grid refinement) and reduces cross-view table color discrepancy (CIE76 $\Delta E$) from 15.1 to 5.3 in the first frames and from 14.4 to 6.1 in the generated videos.

\vspace{3pt}\noindent\textbf{Multi-view video generation.}
Given the photorealistic first-frame grid, Seedance~2.5 generates each 1080p $2{\times}2$ video in reference mode rather than the default edit mode (\cref{app:box}). It conditions on the first-frame grid and clean plate as image references, and on a matte-gray clay render of the proxy (retaining color only on task objects) as the motion reference, avoiding the synthetic look that persists when editing colored proxies directly even from a photographic first frame. The prompt combines the task description with instructions enforcing a single shared scene under uniform lighting across views. Video generation consumes roughly 97{,}500 output tokens per second for 7--14\,s grids.

\vspace{3pt}\noindent\textbf{Scope and failure case.}
These five episodes serve as a visual and physical-consistency proof of concept: we have not yet evaluated whether the synthesized multi-view videos improve downstream robot policy training (such as visuomotor imitation learning or VLA models). Moreover, not every episode can be aligned by local position search alone. In an additional G1 episode where the robot hangs a mug on a mug tree, the initial reconstruction placed the robot 5\,cm too low and oversized the mug relative to the gripper opening. Even after manually correcting both errors so grasping and transport simulate cleanly, the tight peg geometry leaves no collision-free placement: the gripper either strikes the trunk or the mug falls upon release.

%% file: sec/C_limitations.tex
\section{Limitations}
\label{app:limitations}

We summarize the main limitations of \methodname along three axes: the procedural 4D scene program, proxy-guided video translation, and overall system requirements.

\vspace{3pt}\noindent\textbf{Expressiveness of the 4D scene program.}
Because the coding agent generates the 4D scene procedurally in Blender without external 3D assets or textures, its geometry, materials, and lighting only approximate the input image $I_0$, leaving photorealistic appearance synthesis to the downstream video model. Moreover, scene dynamics are bounded by what the agent can author programmatically through keyframes, constraints, and rigid-body simulation: non-rigid and continuous phenomena---such as capillary wicking, melting, soft-body deformation, and fluid dynamics---are approximated via procedural scripts or shader parameters rather than first-principles continuum physics, and remain difficult to model accurately.

\vspace{3pt}\noindent\textbf{Fidelity of proxy-guided video translation.}
The video editing model does not reproduce the proxy video verbatim. When moving entities are represented as box proxies (\cref{app:box}), delegating appearance and locomotion to the video model can introduce subtle timing drift relative to the underlying motion program (\eg, in the plaza scene of \cref{fig:joint}, the dog arrives slightly later than scripted). Even when full geometric detail is retained in the proxy, fine-grained, rapidly changing visual elements may not transfer accurately---for instance, the fastest-changing trailing digits of the fuel-pump display in \cref{fig:run}d differ from the proxy. Finally, while the critic can trigger targeted code-level revisions for defects in the static scene or motion program, it cannot directly repair synthesized videos; it can only flag discrepancies against the proxy and request regeneration with a new seed (\cref{app:critic}).

\vspace{3pt}\noindent\textbf{Offline operation and computational overhead.}
\methodname is an offline controllable 4D scene-synthesis pipeline rather than an online interactive world model: it requires the task prompt and full camera trajectories in advance to plan spatial extension and scene evolution globally, and cannot respond to streaming user actions in real time as autoregressive world models do. In addition, the current instantiation depends on proprietary foundation models and incurs higher latency and monetary cost than single-pass video generators because each scene requires a dedicated agentic synthesis session.